\documentclass[letterpaper,journal]{IEEEtran}

\usepackage{amsmath,amsfonts}
\usepackage{algorithm}
\usepackage{algpseudocode}
\usepackage{array}
\usepackage[caption=false,font=normalsize,labelfont=sf,textfont=sf]{subfig}
\usepackage{textcomp}
\usepackage{stfloats}
\usepackage{url}
\usepackage{verbatim}
\usepackage{graphicx}
\usepackage{cite}
\usepackage{multirow}
\usepackage{booktabs}
\usepackage{xcolor}
\usepackage{needspace}
\usepackage[hidelinks]{hyperref}
\newcommand{\rev}[1]{\leavevmode{\color{black}#1}}
\AddToHook{env/algorithm/begin}{\color{black}}
\newcommand{\up}{$\uparrow$}
\newcommand{\dn}{$\downarrow$}

\newcommand{\method}{TerraWorld}
\newcommand{\best}[1]{\textbf{#1}}
\newcommand{\second}[1]{\underline{#1}}
\begin{document}
\raggedbottom
\setcounter{topnumber}{3}
\setcounter{bottomnumber}{2}
\setcounter{totalnumber}{5}
\renewcommand{\topfraction}{0.95}
\renewcommand{\bottomfraction}{0.90}
\renewcommand{\textfraction}{0.05}
\renewcommand{\floatpagefraction}{0.80}
\makeatletter
\setlength{\@dblfptop}{0pt}
\setlength{\@dblfpsep}{12pt}
\setlength{\@dblfpbot}{0pt plus 1fil}
\makeatother

\title{TerraWorld: A Conditional Generative Foundation Model \\ for Sparse-to-Continuous Earth Observation}

\author{Yingyan~Hou,
    Xianchi~Dong,
    Fangjie~Tan,
    Boqian~Lin,
    Jinzhao~Zhu,
    Wanxuan~Lu,
    Chao~Ren,~\IEEEmembership{Member, IEEE},
    Yixiao~Wang,
    Hongfeng~Yu,
    Peijin~Wang,
    and Xian~Sun$^*$,~\IEEEmembership{Senior Member, IEEE}%

 }

\markboth{\rev{TerraWorld: Revised Manuscript}}%
{\rev{Hou \MakeLowercase{\textit{et al.}}: TerraWorld}}


\maketitle

\begin{abstract}
Earth observation imagery captures discrete measurements of a continuously evolving Earth system under specific acquisition conditions, leaving substantial gaps in its temporal coverage, spatial detail, and sensor observations. We propose TerraWorld, an observation-state-driven generative foundation model that approaches sparse-to-continuous Earth observation as conditional target observation estimation. TerraWorld formulates diverse EO generation tasks through real reference observations and a specified target observation state. Its Earth observation prior is established through two-stage continual pretraining on 3,002,337 image--text samples. The first stage emphasizes optical remote sensing imagery, while the second introduces SAR and NIR observations. Subsequent adaptation uses 698,582 conditional samples comprising 1,488,619 images to model observation transitions along the temporal, spatial, and sensor-modality axes. Global--local observation retrieval control (GLoR-Control) anchors generation to stable geographical evidence from the reference imagery. Observation-state transition modulation (OSTM) adapts this evidence to the requested target state. During sampling, reference-information residual guidance (RIRG) \rev{incorporates spatially weighted reference information to guide scene reconstruction.} \rev{We evaluate TerraWorld on six EO generation tasks.} Compared with the strongest competing result on each task, TerraWorld reduces FID by 64.77\% for SAR-to-optical generation and by 49.38\% for temporal interpolation. Under $8\times$ super-resolution, it improves peak signal-to-noise ratio by 1.50~dB.
\end{abstract}


\section{Introduction}

\IEEEPARstart{E}{arth} observation (EO) provides essential imagery for environmental monitoring, resource exploration, and disaster response. Each EO image provides a discrete observation of the continuously evolving Earth system under a specific acquisition time, spatial scale, and sensor configuration. Consequently, EO data are inherently incomplete across three dimensions. Limited revisit frequencies leave temporal changes between acquisitions unrecorded; finite spatial resolution and cloud occlusion cause the loss of fine structures or local observations; and different imaging mechanisms make simultaneous optical, infrared, and synthetic aperture radar (SAR) observations difficult to obtain.

Existing studies address these forms of incompleteness through separate tasks. Temporal interpolation and seasonal translation estimate unobserved acquisition states~\cite{huang2022real,danier2024ldmvfi,khanna2024diffusionsat}. Super-resolution and image inpainting restore spatial details or missing regions~\cite{liang2021swinir,li2022mat,ju2024brushnet}. Cross-modal translation estimates a target sensor response from available modalities~\cite{guo2024cmdiffusion,zhang2025any2any}. These tasks share the objective of estimating target observations from geographical evidence contained in real imagery. This common objective motivates a unified formulation of observation-conditioned completion.
\begin{figure}[t]
    \centering
    \includegraphics[width=0.99\columnwidth]{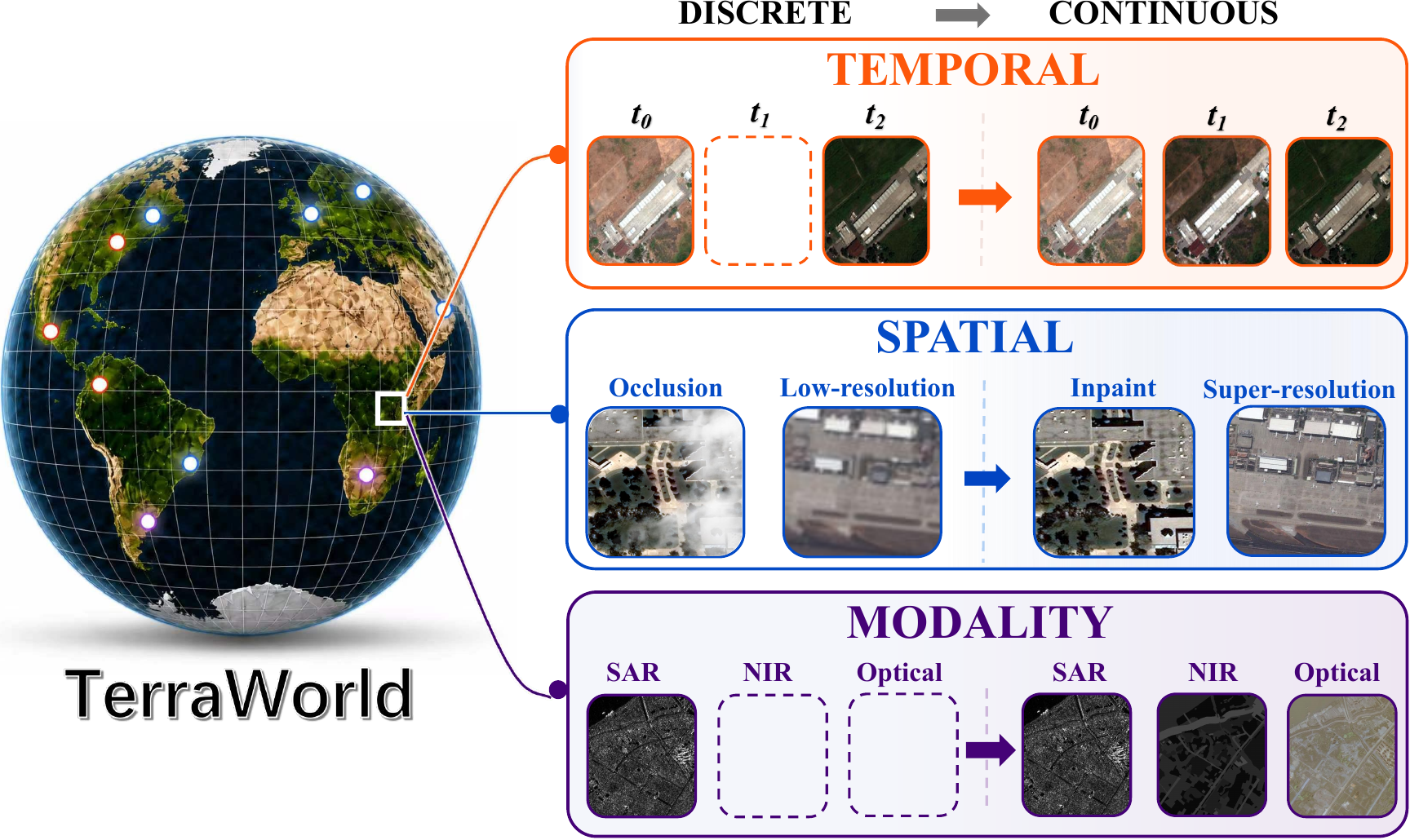}
    \caption{From discrete acquisitions to continuous Earth observation. Missing temporal states, spatial information, and sensor modalities are completed within a unified generation framework.}
    \label{fig:motivation}
\end{figure}
\rev{Many existing methods use task-specific architectures and training pipelines. Unified multimodal generators already share scene representations across sensor mappings, but temporal completion and spatial recovery also require an explicit specification of the requested observation. }

\begin{figure*}[t]
    \centering
    \includegraphics[width=0.98\textwidth]{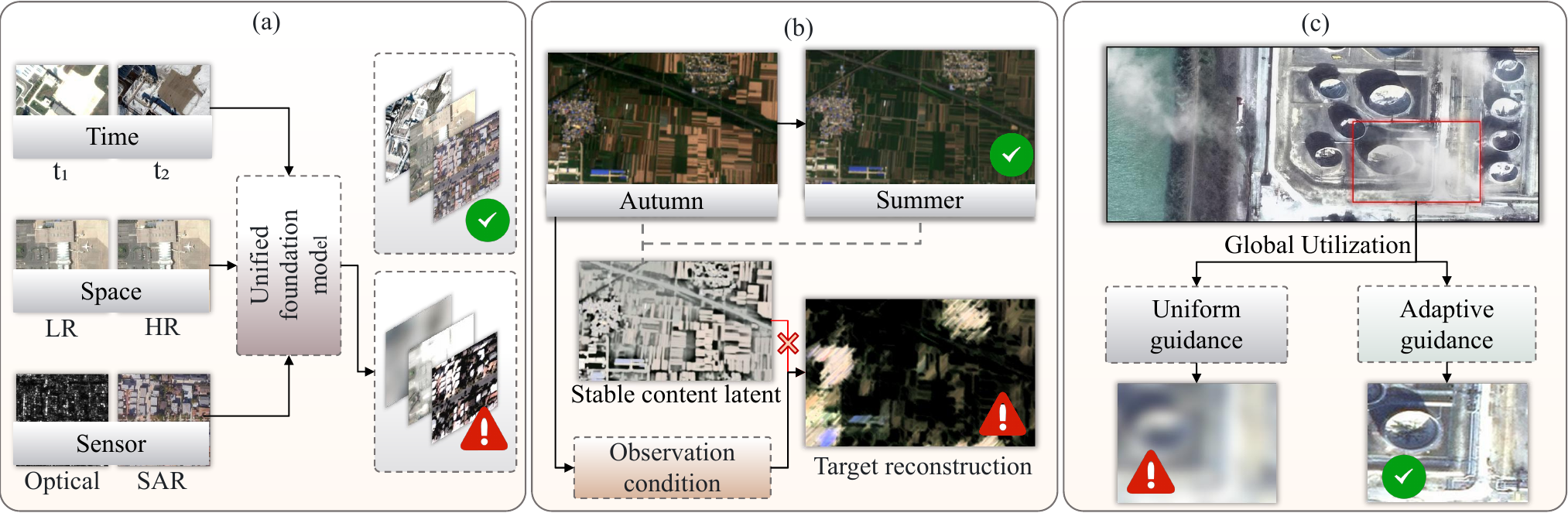}
\caption{Key challenges in unified observation-state-driven Earth observation generation.
(a) Heterogeneous temporal, spatial, and cross-modal tasks require a common representation of reference observations and target states.
(b) Geographical scene evidence must be preserved while the generated appearance responds to changes in observation state.
(c) The contribution of reference information varies with its spatial reliability and the evolving requirements of the sampling process, making fixed and spatially uniform guidance inadequate.}

    \label{fig:challenges}
\end{figure*}

Recent diffusion and flow-matching models provide powerful scene and texture priors for remote sensing generation~\cite{rombach2022high,khanna2024diffusionsat,yu2024metaearth,liu2025text2earth}. Applying these generative priors to EO imagery requires preserving the geographical constraints provided by real reference observations. A unified EO generative model must therefore address the three challenges illustrated in Fig.~\ref{fig:challenges}.

\begin{enumerate}
    \item \textbf{Unified representation of heterogeneous tasks.}
    Temporal generation estimates surface-state changes, spatial generation recovers missing structures, and cross-modal generation transforms sensor responses. These heterogeneous inputs, outputs, and target conditions must be represented through a common generation interface.

    \item \rev{\textbf{Preserving scene evidence under changing observation conditions.}
    Stable geographical layout coexists with appearance that varies with the acquisition conditions. The model needs to use the requested state while retaining relevant reference structure. }

    \item \textbf{Selective utilization of reference information.}
    The reliability of reference information varies across spatial regions and generation stages. Structure-rich regions provide stable spatial constraints, while cloud-covered or degraded regions require reduced reference influence. This motivates spatially selective conditioning that adapts throughout the sampling process.
\end{enumerate}

\rev{To address these challenges, we propose \method{}, an observation-state-driven generative foundation model for sparse-to-continuous Earth observation. Given real reference observations and a target observation state, the model estimates an unobserved image of the same geographical scene. Each reference image is paired with its source acquisition conditions, while the target state specifies the observation to be generated. This formulation accommodates temporal completion and spatial recovery through the same interface used for cross-modal synthesis. The model is initialized from FLUX.1-dev~\cite{flux2024} and continually pretrained on 3,002,337 EO image--text samples, followed by independent adaptation for each of the six main tasks. The downstream data comprise 698,582 conditional instances involving 1,488,619 images.

GLoR-Control implements reference conditioning by using global scene context to guide local retrieval. OSTM adjusts reference matching and feature transfer according to the source--target observation transition. During sampling, RIRG incorporates spatially weighted guidance derived from reference-sensitive velocity predictions. These mechanisms enable sparse EO observations to guide feature interactions and generation according to the requested target state.

The main evaluations reduce FID by 49.38\% for fMoW temporal generation and by 64.77\% for SAR-to-optical generation relative to the strongest evaluated competing scores. At $8\times$ SR, TerraWorld exceeds two additionally AID-adapted baselines by more than 1.4~dB in PSNR, while both baselines perform better at $2\times$.}

\section{Related Work}

\subsection{Generative Models in Remote Sensing}

Generative modeling has received increasing attention in remote sensing for scene simulation, data augmentation, and the synthesis of scarce observations. Early studies primarily employed generative adversarial networks (GANs). For instance, StrucGAN introduced a structure-aware framework for text-to-remote-sensing image synthesis, encouraging generated scenes to preserve plausible spatial configurations of ground objects~\cite{zhao2021text}. Nevertheless, GAN-based approaches often suffer from unstable optimization, limited diversity, and difficulty in modeling complex remote sensing distributions.

The emergence of diffusion models has substantially improved generation quality and controllability. RSDiff combined text-conditioned synthesis with diffusion-based super-resolution to generate detailed satellite imagery, while DiffusionSat incorporated geospatial metadata to support both single-image and temporal generation~\cite{sebaq2024rsdiff,khanna2024diffusionsat}. Building on these advances, CRS-Diff further integrated text, metadata, and visual conditions through multi-scale conditional fusion~\cite{tang2024crs}.

At a larger scale, recent generative foundation models have expanded remote sensing synthesis toward broader spatial coverage and more diverse tasks, alongside advances in multimodal representation learning and vision--language alignment~\cite{xiong2024dofa,xiong2025dofaclip}. MetaEarth introduced resolution-guided self-cascading generation for worldwide, multi-resolution, and spatially unbounded imagery, whereas Text2Earth, trained on the large-scale Git-10M dataset, demonstrated resolution-controllable text-to-image generation, image editing, and cross-modal synthesis~\cite{yu2024metaearth,liu2025text2earth}. In parallel, task-oriented approaches such as SatSynth and AeroGen employ semantic masks or object layouts to synthesize annotated samples for segmentation and detection~\cite{toker2024satsynth,tang2025aerogen}. Beyond global scene generation, Plan, Decouple, Assimilate (PDA) investigates physics-aware object insertion by explicitly separating spatial planning, foreground--background decoupling, and scene-adaptive appearance assimilation~\cite{hou2026plan}. These developments suggest that realistic remote sensing generation requires not only semantic and geometric controllability, but also physical compatibility between synthesized content and its surrounding environment.

\subsection{Temporal Generation Tasks}

Temporal completion of EO imagery aims to model surface dynamics across different temporal scales and is fundamental to the transition from discrete change detection toward continuous land-surface monitoring~\cite{woodcock2020transitioning}. Related efforts have reconstructed spatiotemporally seamless EO variables under cloud contamination by integrating complementary SAR and terrain information~\cite{li2024seamless}. For short observation gaps, this problem is closely related to video frame interpolation. RIFE directly estimates intermediate flows for arbitrary-time interpolation~\cite{huang2022real}. AMT employs all-pairs correlations and multiple flow fields to handle large motions and occlusions~\cite{li2023amt}. EMA-VFI jointly extracts motion and appearance through inter-frame attention~\cite{zhang2023extracting}. LDMVFI formulates interpolation as conditional latent diffusion to improve perceptual reconstruction~\cite{danier2024ldmvfi}. MCVD employs masked conditional video diffusion to unify prediction, generation, and interpolation within a single framework~\cite{voleti2022mcvd}. EO sequences introduce additional challenges associated with sparse temporal sampling and variations in radiometric, atmospheric, and surface conditions.

Over longer temporal intervals, temporal completion is closely related to EO applications such as seasonal image translation, where phenological cycles constitute an important source of time-dependent surface variation~\cite{caparros2021land}. Representative conditional generation methods include Pix2PixHD for paired adversarial image translation, latent diffusion models for learning expressive generative priors, ControlNet for spatially guided generation, InstructPix2Pix for instruction-guided editing, DMT for cross-domain translation, and UniCombine for flexible multi-conditional generation~\cite{wang2018pix2pixhd,rombach2022high,zhang2023controlnet,brooks2023instructpix2pix,xia2024diffusion,wang2025unicombine}. DiffusionSat further incorporates acquisition metadata and temporal observations into a satellite-specific diffusion framework~\cite{khanna2024diffusionsat}. Existing approaches mainly address conventional video interpolation or task-specific image translation, leaving the joint treatment of short-term changes and seasonal variations under sparse EO observations less explored.

\subsection{Spatial Generation Tasks}

Spatial generation aims to reconstruct or synthesize remote sensing images while preserving spatial structures and semantic consistency. Representative tasks include image super-resolution and image inpainting, both of which require recovering missing spatial information from incomplete observations. Existing methods have evolved from convolutional networks to Transformer-based architectures and, more recently, diffusion models.

Early image super-resolution methods were mainly built upon convolutional neural networks, introducing residual learning, efficient sub-pixel convolution, multi-scale feature extraction, dense feature aggregation, and attention mechanisms to progressively improve reconstruction quality~\cite{dong2015image,kim2016accurate,shi2016espcn, lim2017enhanced,tong2017image,zhang2018residual, zhang2018image,li2018msrn}. Transformer-based methods further enhanced long-range dependency modeling through self-attention~\cite{liang2021swinir, chen2023activating}. For remote sensing imagery, recent studies have incorporated task-specific designs to address large-scale scenes, repetitive textures, and complex spatial structures, including hybrid-scale self-similarity exploitation and token-selective modeling strategies~\cite{lei2022hsenet,xiao2024ttst, yao2024single,yan2025mitigating}.

Image inpainting has followed a similar evolution, progressing from convolutional and adversarial learning methods to Transformer-based architectures that better capture long-range contextual dependencies~\cite{zhao2021large,suvorov2022resolution,quan2022image,li2022mat}. More recently, diffusion models have significantly improved image completion quality by leveraging pretrained generative priors~\cite{rombach2022high,podell2024sdxl,ju2024brushnet,xu2025pixelhacker}.

Most existing methods address super-resolution or inpainting with separate architectures and training objectives, limiting parameter sharing and knowledge transfer across the two tasks.

\subsection{Cross-Modal Generation Tasks}

Cross-modal synthesis has progressed from adversarial translation to diffusion-based generation. GANs established the adversarial learning paradigm for image synthesis~\cite{goodfellow2014generative}. Pix2Pix combines conditional adversarial learning with reconstruction objectives, whereas Pix2PixHD extends this framework to high-resolution synthesis~\cite{isola2017image,wang2018pix2pixhd}. CycleGAN enables unpaired translation, BicycleGAN recovers latent codes to improve output diversity, and NICE-GAN reuses its discriminator as an encoder~\cite{zhu2017unpaired,zhu2017bicyclegan,chen2020nicegan}. UNIT and MUNIT learn shared or disentangled representations across domains, while StarGAN unifies mappings among multiple domains~\cite{liu2017unsupervised,huang2018multimodal,choi2018stargan}. More recently, Palette formulates image translation as a denoising process, whereas ControlNet guides diffusion models using spatial conditions~\cite{saharia2022palette,zhang2023controlnet}. BBDM constructs a Brownian bridge between source and target domains~\cite{li2023bbdm}. LBM moves bridge matching into latent space, while DBIM accelerates the corresponding implicit sampling process~\cite{reichlin2025lbm,li2025dbim}.

Within remote sensing, SAR-to-optical translation must suppress speckle while bridging substantial structural and spectral gaps. ICGAN sharpens translated contours using fused features, with a multiscale discriminator further refining texture under chromatic supervision~\cite{yang2022icgan}. S2O-NPDE embeds Taylor-difference operators in Perona--Malik diffusion~\cite{zhang2022s2onpde}. CFRWD-GAN combines cross-fusion reasoning with wavelet decomposition~\cite{wei2023cfrwdgan}. CM-Diffusion adopts color-aware Brownian-bridge diffusion, whereas MT-GAN performs multilayer translation for cloud removal~\cite{guo2024cmdiffusion,MT_GAN_Cloud}.

NIR-to-optical generation presents a different challenge because similar NIR responses may correspond to distinct optical colors. PCSGAN combines perceptual and cyclic-synthesis objectives, whereas Improved DualGAN learns from unpaired observations~\cite{babu2020pcsgan,article}. MobileAR-GAN refines MobileNet features through recurrent attention~\cite{yadav2022mobileargan}. MPFNet transfers knowledge through an intermediate grayscale domain, while DDGAN applies dual-stream attention to dense residual features~\cite{yang2023mpfnet,chen2023ddgan}. ColorMamba further integrates Mamba-based global modeling with color priors for optical image synthesis~\cite{DBLP:conf/acml/ZhaiJ0K24}.

%
\rev{Recent unified EO generation models have demonstrated the potential of shared scene representations for multimodal synthesis. Any2Any aligns modality-specific representations in a latent space for translation through a shared backbone, followed by target-specific residual correction~\cite{zhang2025any2any}. MetaEarth-MM infers a latent scene representation to support paired joint generation and any-to-any translation~\cite{liu2025metaearth}. These approaches establish a foundation for modeling shared scene content across different sensing modalities.}

\rev{TerraWorld explicitly represents reference acquisition conditions and the requested target observation through a source--target observation-state interface. This formulation supports temporal completion, spatial recovery, and cross-modal synthesis within a unified observation-conditioned generation framework.}

\section{Methodology}

\begin{figure*}[t]
    \centering
    \includegraphics[width=\textwidth]{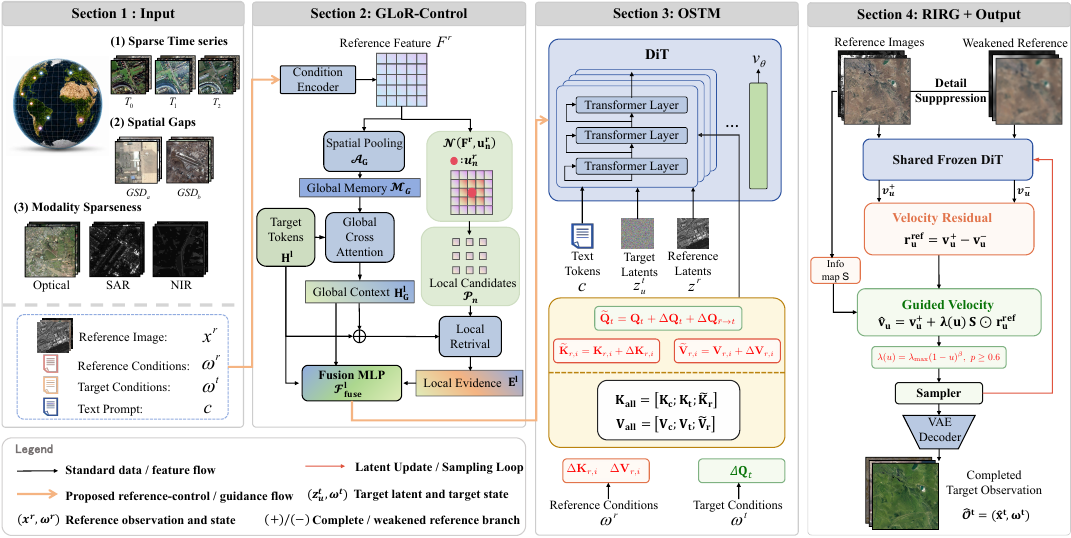}
    \caption{\rev{Overall architecture of TerraWorld. The task models use a common backbone design with independent adaptation. GLoR-Control retrieves global and local reference evidence. OSTM uses a shared target-query offset derived from the target state and aggregated encoded reference states; reference key/value offsets remain reference-specific. RIRG adds spatially weighted reference guidance after 60\% of sampling steps ($p\geq0.6$). Layer/head gates and residual stabilization are omitted from the schematic.}}
    \label{fig:framework}
\end{figure*}

We present \method{}, a unified observation-state-driven framework for conditional Earth observation generation. \method{} represents temporal, spatial, and cross-modal generation through a common formulation conditioned on real reference observations and a specified target observation state. Given these conditions, the model estimates how the same geographical scene would appear at the requested temporal state, spatial configuration, or sensor modality. The overall framework is illustrated in Fig.~\ref{fig:framework}.

\subsection{Problem Formulation}
\label{dingyi}

A remote sensing image records the surface state under a specific observation condition. Let $\tau$ denote the imaging time, $\rho$ the spatial sampling state, $\mu$ the sensor modality, and $\mathbf{m}$ the valid observation region. The observation state of an image is defined as

\begin{equation}
\boldsymbol{\omega}
=
\left(
\tau,\rho,\mu,\mathbf{m}
\right).
\label{eq:observation_state}
\end{equation}

\rev{The observation state represents the acquisition attributes relevant to the EO generation tasks considered in this study. It specifies the temporal state and spatial sampling of an observation, while identifying the sensing modality and valid reference regions. Viewing geometry and illumination conditions are abstracted from this representation, with atmospheric effects captured implicitly through the observed imagery. Detailed sensor response parameters are represented at the modality level. This compact state formulation provides a common interface for specifying heterogeneous EO observation transitions. The unknown-state embedding accommodates missing values within the defined attributes. Control over acquisition factors omitted from the observation state would require suitable metadata and separate validation.}

The spatial sampling state includes scale-related properties such as the ground sampling distance. The valid observation region describes areas affected by cloud occlusion or local data corruption. Given a set of reference observations of the same geographical scene, our objective is to estimate an unobserved image at a specified target observation state. The reference set is written as

\begin{equation}
\mathcal{R}
=
\left\{
\left(
\mathbf{x}_{i}^{r},
\boldsymbol{\omega}_{i}^{r}
\right)
\right\}_{i=1}^{N_r},
\label{eq:reference_set}
\end{equation}
where $\mathbf{x}_{i}^{r}$ is the $i$th reference image, $\boldsymbol{\omega}_{i}^{r}$ is its source observation state, and $N_r$ is the number of available reference images. The target image and its observation state are denoted by $\mathbf{x}^{t}$ and $\boldsymbol{\omega}^{t}$. The unified generation objective is

\begin{equation}
\widehat{\mathbf{x}}^{t}
\sim
p_{\theta}
\left(
\mathbf{x}^{t}
\mid
\mathcal{R},
\boldsymbol{\omega}^{t},
\mathbf{c}
\right),
\label{eq:unified_generation}
\end{equation}
where $\mathbf{c}$ denotes a generation instruction or scene description.
Different tasks are specified by the reference observations and the target
observation state.

%

We learn the conditional distribution in Eq.~\eqref{eq:unified_generation}
using flow matching in the latent space. The target image is first encoded as
\begin{equation}
\mathbf{z}^{t}
=
\mathcal{E}_{\mathrm{VAE}}
\left(
\mathbf{x}^{t}
\right),
\label{eq:target_latent}
\end{equation}
where $\mathcal{E}_{\mathrm{VAE}}$ denotes the VAE encoder.
Given Gaussian noise
$\boldsymbol{\xi}\sim\mathcal{N}(\mathbf{0},\mathbf{I})$
and $u\sim\mathcal{U}(0,1)$, the linear probability path is defined as
\begin{equation}
\mathbf{z}_{u}^{t}
=
(1-u)\mathbf{z}^{t}
+
u\boldsymbol{\xi},
\label{eq:fm_path}
\end{equation}
with the corresponding target velocity
\begin{equation}
\mathbf{v}_{u}^{*}
=
\frac{\partial \mathbf{z}_{u}^{t}}{\partial u}
=
\boldsymbol{\xi}
-
\mathbf{z}^{t}.
\label{eq:fm_velocity}
\end{equation}

\subsection{Generative Prior and Observation-State Modeling}

\subsubsection{Remote Sensing Domain Continued Pretraining}

The generative prior of FLUX.1-dev~\cite{flux2024} is mainly learned from natural images, whereas remote sensing images exhibit distinct properties in viewing geometry, spatial organization, and sensor response. We therefore adopt a two-stage continued pretraining strategy to adapt the model to the EO image distribution. The first stage uses large-scale optical remote sensing data to learn land-cover structures, spatial relations, and scale-dependent textures under overhead views. The second stage introduces infrared and SAR data to extend the prior to heterogeneous sensor characteristics.

This progressive strategy first establishes a reusable remote sensing scene prior from optical imagery and then expands its modality coverage with heterogeneous sensor data. The resulting parameters initialize subsequent observation-conditioned training. This initialization allows the model to learn target observation mappings across temporal, spatial, and modality dimensions on top of established remote sensing structure and appearance priors.

\subsubsection{Unified Observation-Condition Modeling}

Continued pretraining provides TerraWorld with an EO-specific generative prior. We then formulate temporal, spatial, and cross-modal generation as target-image estimation constrained by real reference observations. Following the formulation in Section~\ref{dingyi}, the model takes $\mathcal{R}$, $\boldsymbol{\omega}^{t}$, and $\mathbf{c}$ as conditions and generates an image that conforms to the target observation state.

A unified condition must describe both the target observation state and the transition from each reference state to the target state. We define the transition condition for the $i$th reference observation as

{\color{black}
\begin{equation}
\begin{aligned}
\boldsymbol\delta_i^{r\to t}
&=\mathcal T_\omega(\boldsymbol\omega_i^r,\boldsymbol\omega^t)\\
&=\bigl[\mathcal T_\tau(\tau_i^r,\tau^t),\mathcal T_\rho(\rho_i^r,\rho^t),\\
&\qquad\mathcal T_\mu(\mu_i^r,\mu^t),\mathcal T_m(\mathbf m_i^r,\mathbf m^t)\bigr].
\end{aligned}
\label{eq:unified_conditioning}
\end{equation}
}

The functions $\mathcal{T}_{\tau}$, $\mathcal{T}_{\rho}$, $\mathcal{T}_{\mu}$, and $\mathcal{T}_{m}$ encode transitions in imaging time, spatial sampling, sensor modality, and valid observation region. Only the components relevant to the current observation process change for a given task. The remaining components retain their original states. Temporal, spatial, and cross-modal tasks can therefore be represented through the same observation-state transition interface.

The main challenge is to preserve geographical content while adapting image appearance to the target state. Reference images contain reusable scene information such as road layouts and building structures. They also contain source-specific appearance characteristics and sensor noise. Weak use of the reference observations can cause scene deviation, whereas direct transfer of all reference features can propagate source-specific appearance into the target image. TerraWorld addresses this problem with three complementary components. GLoR-Control retrieves global semantics and local structures from $\mathcal{R}$. OSTM uses $\boldsymbol{\delta}_{i}^{r\rightarrow t}$ to adapt reference interactions to the target observation state. RIRG selectively strengthens reference structures and details that support target recovery.

\subsection{Global--Local Observation Retrieval Control}

Real reference images provide observation evidence at two spatial levels. Land-cover composition and global layout define the geographical context, while object boundaries and local textures provide position-specific details. Effective conditioning requires broad-context modeling while retaining local correspondence between reference and target positions.

GLoR-Control organizes reference observations into a global scene memory and local evidence candidates. Global scene information modulates the queries used for local retrieval. The two information levels therefore form a conditional dependency in which scene context guides the selection of local evidence.

\subsubsection{Reference Observation Encoding}

For the $i$th image in the reference set, a shared reference encoder $\mathcal{E}_{r}$ extracts a two-dimensional observation feature

\begin{equation}
\mathbf{F}_{i}^{r}
=
\mathcal{E}_{r}
\left(
\mathbf{x}_{i}^{r}
\right),
\qquad
\mathbf{F}_{i}^{r}
\in
\mathbb{R}^{H_i\times W_i\times d_r}.
\label{eq:reference_encoding}
\end{equation}

The reference encoder processes observations from different times, spatial scales, and sensor modalities, with its parameters maintained separately for different generation tasks. The valid region and observation state are retained as auxiliary information for each visual token. Multiple reference images are encoded independently rather than averaged at the pixel level, preserving differences in acquisition time, spatial scale, and sensor modality for subsequent target-dependent retrieval.

\subsubsection{Global Observation Memory}

The spatial aggregation operator $\mathcal{A}_{G}$ converts $\mathbf{F}_{i}^{r}$ into a set of global observation tokens

\begin{equation}
\mathbf{M}_{i}^{G}
=
\mathcal{A}_{G}
\left(
\mathbf{F}_{i}^{r}
\right).
\label{eq:single_global_memory}
\end{equation}

The tokens from all reference images are concatenated to form the global observation memory

\begin{equation}
\mathbf{M}^{G}
=
\left[
\mathbf{M}_{1}^{G};
\mathbf{M}_{2}^{G};
\cdots;
\mathbf{M}_{N_r}^{G}
\right].
\label{eq:global_memory}
\end{equation}

Using multiple tokens instead of a single vector preserves coarse regional information from each reference image and makes global cues from different observations jointly accessible to the target tokens.
Let $\mathbf{H}^{l}$ denote the target hidden state at Transformer layer $l$. The target tokens read global context from $\mathbf{M}^{G}$ through cross-attention

\begin{equation}
\mathbf{H}_{G}^{l}
=
\operatorname{Attn}
\left(
\mathbf{H}^{l}\mathbf{W}_{Q}^{G},
\mathbf{M}^{G}\mathbf{W}_{K}^{G},
\mathbf{M}^{G}\mathbf{W}_{V}^{G}
\right).
\label{eq:global_context}
\end{equation}

The output $\mathbf{H}_{G}^{l}$ is aligned with the target tokens. Each target position can therefore select global observation tokens according to its current latent state.

\subsubsection{Local Observation Candidates}

Let $\mathbf{u}_{n}^{t}$ be the normalized spatial coordinate of target token $n$ on the latent grid. Its corresponding coordinate on the $i$th reference feature map is

\begin{equation}
\mathbf{u}_{n,i}^{r}
=
\Pi
\left(
\mathbf{u}_{n}^{t};
\boldsymbol{\omega}_{i}^{r},
\boldsymbol{\omega}^{t}
\right),
\label{eq:spatial_mapping}
\end{equation}
where $\Pi$ is a normalized spatial mapping between the target and reference grids. 
\rev{GLoR-Control assumes that reference and target observations cover a common scene footprint with approximate spatial correspondence. The normalized mapping $\Pi$ establishes the reference-grid position associated with each target location according to relative spatial sampling. Local attention retrieves evidence from a neighborhood around this position, allowing the selection of corresponding features under small residual displacements. The effective displacement range depends on the candidate window. Observations defined on different geographic grids require prior alignment before applying local reference retrieval.} A valid local neighborhood is extracted around $\mathbf{u}_{n,i}^{r}$ as

\begin{equation}
\mathcal{P}_{n,i}
=
\mathcal{N}
\left(
\mathbf{F}_{i}^{r},
\mathbf{u}_{n,i}^{r};
\mathbf{m}_{i}^{r}
\right),
\label{eq:single_local_neighborhood}
\end{equation}
where $\mathbf{m}_{i}^{r}$ excludes invalid observation regions. Local tokens from all references are concatenated into the candidate sequence for target position $n$

\begin{equation}
\mathcal{P}_{n}
=
\operatorname{Concat}_{i=1}^{N_r}
\left(
\mathcal{P}_{n,i}
\right)
=
\left\{
\mathbf{p}_{n,j}
\right\}_{j=1}^{K_n},
\label{eq:local_candidates}
\end{equation}
where $K_n$ is the number of valid candidate tokens. Candidates from different acquisition times and sensor modalities remain separate in $\mathcal{P}_{n}$. Their contributions are determined dynamically by the target feature.

\subsubsection{Global-Guided Local Retrieval}

The global scene context first updates the local retrieval state of the target tokens

\begin{equation}
\overline{\mathbf{H}}^{l}
=
\mathbf{H}^{l}
+
\mathbf{H}_{G}^{l}.
\label{eq:global_conditioned_hidden}
\end{equation}

For target token $n$, the retrieval weight of candidate $j$ is

\begin{equation}
a_{n,j}^{l}
=
\frac{
\exp\left(s_{n,j}^{l}\right)
}{
\displaystyle
\sum_{j'=1}^{K_n}
\exp\left(s_{n,j'}^{l}\right)
},
\label{eq:retrieval_softmax}
\end{equation}
where the similarity score is

\begin{equation}
s_{n,j}^{l}
=
\frac{
\left(
\overline{\mathbf{h}}_{n}^{l}
\mathbf{W}_{Q}^{R}
\right)
\left(
\mathbf{p}_{n,j}
\mathbf{W}_{K}^{R}
\right)^{\mathsf{T}}
}{
\sqrt{d}
}.
\label{eq:retrieval_similarity}
\end{equation}

The retrieved local evidence for target position $n$ is

\begin{equation}
\mathbf{e}_{n}^{l}
=
\sum_{j=1}^{K_n}
a_{n,j}^{l}
\mathbf{p}_{n,j}
\mathbf{W}_{V}^{R}.
\label{eq:retrieved_evidence}
\end{equation}

The query $\overline{\mathbf{h}}_{n}^{l}$ contains global scene context. Candidate weights therefore depend on both local feature correspondence and global scene semantics.

The local evidence from all target positions is assembled into $\mathbf{E}^{l}$. The current target state, global context, and local evidence are fused into a control residual

\begin{equation}
\Delta\mathbf{H}^{l}
=
\mathcal{F}_{\mathrm{fuse}}^{l}
\left(
\left[
\mathbf{H}^{l};
\mathbf{H}_{G}^{l};
\mathbf{E}^{l}
\right]
\right).
\label{eq:glor_residual}
\end{equation}

The residual is injected into the target branch through a gated connection

\begin{equation}
\widetilde{\mathbf{H}}^{l}
=
\mathbf{H}^{l}
+
\alpha_l
\Delta\mathbf{H}^{l},
\label{eq:glor_injection}
\end{equation}
where $\alpha_l$ is a learnable gate initialized near zero. The weak initial control preserves the pretrained behavior at the beginning of training and allows each layer to gradually adapt to reference observations.

GLoR-Control converts reference images into target-relevant scene evidence. Global memory maintains scene-level consistency, while local retrieval establishes fine-grained links between target positions and real observations. The retrieved evidence still carries source-specific appearance associated with its acquisition time, spatial scale, and sensor modality. OSTM models how this evidence should adapt to the target state.

\subsection{Observation-State Transition Modulation}

\rev{OSTM performs observation-state-conditioned modulation of attention interactions. A shared target query receives offsets derived from the target-state embedding and a shared transition embedding constructed from aggregated encoded reference states. Reference-specific keys and values are modulated using their corresponding source-state embeddings. Learned gates regulate these interactions across attention layers and heads. The resulting shared query also influences attention involving other permitted tokens, including text and target features. Through this mechanism, OSTM adapts reference matching and feature transfer to the requested observation state.}

\rev{Let $\mathbf e_i^r=\mathcal M_r(\boldsymbol\omega_i^r)$ and $\mathbf e^t=\mathcal M_t(\boldsymbol\omega^t)$ denote the encoded reference and target states. Discrete attributes use learnable embeddings. Continuous attributes are normalized using training-set statistics, and periodic attributes use sinusoidal encoding. Missing values of the defined attributes use an unknown-state embedding with a validity indicator. For multiple references, the encoded states are mean-pooled as $\bar{\mathbf e}^{r}=N_r^{-1}\sum_i\mathbf e_i^r$. A shared transition embedding is constructed as}
{\color{black}
\[
\begin{aligned}
\mathbf e^\Delta=\mathcal M_\Delta\bigl([&\mathbf e^t;\bar{\mathbf e}^{r};
\mathbf e^t-\bar{\mathbf e}^{r};\\[-1pt]
&\mathbf e^t\odot\bar{\mathbf e}^{r}]\bigr).
\end{aligned}
\]
}
\rev{In Eq.~\eqref{eq:unified_conditioning}, the per-reference transitions specify the task conditions. OSTM pools encoded reference-state embeddings to construct the shared query contribution while retaining individual reference embeddings for key and value modulation.}

\subsubsection{State-Modulated QKV Interaction}

Let $\mathbf{Q}_{X}^{l,h}$ denote the target query at Transformer layer $l$ and attention head $h$. Let $\mathbf{K}_{C,i}^{l,h}$ and $\mathbf{V}_{C,i}^{l,h}$ denote the key and value associated with reference observation $i$. OSTM maps the state embeddings to layer- and head-specific QKV offsets without adding tokens to the multimodal sequence:
{\color{black}
\begin{equation}
\begin{aligned}
\widetilde{\mathbf Q}_{X}^{l,h}
&=\mathbf Q_X^{l,h}+g_{tq}^{l,h}[\Delta Q_t(\mathbf e^t)]^h\\
&\quad+g_{\Delta q}^{l,h}[\Delta Q_\Delta(\mathbf e^\Delta)]^h,\\
\widetilde{\mathbf K}_{C,i}^{l,h}
&=\mathbf K_{C,i}^{l,h}+g_{rk}^{l,h}[\Delta K_r(\mathbf e_i^r)]^h,\\
\widetilde{\mathbf V}_{C,i}^{l,h}
&=\mathbf V_{C,i}^{l,h}+g_{rv}^{l,h}[\Delta V_r(\mathbf e_i^r)]^h.
\end{aligned}
\label{eq:ostm_qkv_modulation}
\end{equation}
}
\rev{The state-offset projections are shared across layers, and their outputs are partitioned across attention heads. The gates $g^{l,h}$ are learned separately for each layer and head. Figure~\ref{fig:framework} uses compact offsets that absorb these gates.}

\rev{The offsets are injected before query/key normalization and rotary positional embedding. The modulated target query attends to all tokens permitted by the attention mask. No state offset is directly added to text QKV or to target keys and values. The shared query can nevertheless change target-to-text and target-internal attention scores.}

The shared target query uses the target state and the shared transition embedding, while each reference key and value uses its own state embedding $\mathbf e_i^r$. 

The overall training procedure of TerraWorld, including remote-sensing
continual pretraining and observation-conditioned adaptation, is summarized
in Algorithm~\ref{alg:terraworld_training}.
\begin{algorithm}[t]
\caption{Training Procedure of TerraWorld}
\label{alg:terraworld_training}
\begin{algorithmic}[1]

\Require FLUX.1-dev parameters $\theta_{0}$,
optical image--text pairs $(\mathbf{x},\mathbf{c})$,
SAR/NIR image--text pairs $(\mathbf{x},\mathbf{c})$,
and conditional observations
$(\mathcal{R},\mathbf{x}^{t},\boldsymbol{\omega}^{t},\mathbf{c})$

\Ensure EO-pretrained parameters $\theta_{\mathrm{EO}}$
and task-adapted parameters $\theta$

\State $\theta \gets \theta_{0}$
\Statex \textit{Stage I: Optical Continual Pretraining}
\For{each optical pair $(\mathbf{x},\mathbf{c})$}
    \State $\mathbf{z}\gets\mathcal{E}_{\mathrm{VAE}}(\mathbf{x})$,
    $\boldsymbol{\xi}\sim\mathcal{N}(\mathbf{0},\mathbf{I})$,
    $u\sim\mathcal{U}(0,1)$
    \State $\mathbf{z}_{u}\gets(1-u)\mathbf{z}+u\boldsymbol{\xi}$
    \State $\mathbf{v}_{u}^{*}\gets\boldsymbol{\xi}-\mathbf{z}$
    \State $\mathcal{L}_{\mathrm{FM}}
    \gets
    \left\|
    \mathbf{v}_{\theta}(\mathbf{z}_{u},u\mid\mathbf{c})
    -
    \mathbf{v}_{u}^{*}
    \right\|_{2}^{2}$
    \State Update $\theta$ by minimizing $\mathcal{L}_{\mathrm{FM}}$
\EndFor

\Statex \textit{Stage II: Heterogeneous-Sensor Continual Pretraining}
\For{each SAR/NIR pair $(\mathbf{x},\mathbf{c})$}
    \State $\mathbf{z}\gets\mathcal{E}_{\mathrm{VAE}}(\mathbf{x})$,
    $\boldsymbol{\xi}\sim\mathcal{N}(\mathbf{0},\mathbf{I})$,
    $u\sim\mathcal{U}(0,1)$
    \State $\mathbf{z}_{u}\gets(1-u)\mathbf{z}+u\boldsymbol{\xi}$
    \State $\mathbf{v}_{u}^{*}\gets\boldsymbol{\xi}-\mathbf{z}$
    \State $\mathcal{L}_{\mathrm{FM}}
    \gets
    \left\|
    \mathbf{v}_{\theta}(\mathbf{z}_{u},u\mid\mathbf{c})
    -
    \mathbf{v}_{u}^{*}
    \right\|_{2}^{2}$
    \State Update $\theta$ by minimizing $\mathcal{L}_{\mathrm{FM}}$
\EndFor

\State $\theta_{\mathrm{EO}}\gets\theta$

\Statex \textit{Stage III: Observation-Conditioned Adaptation}
\For{each conditional generation task}
    \State $\theta\gets\theta_{\mathrm{EO}}$

    \For{each $(\mathcal{R},\mathbf{x}^{t},
    \boldsymbol{\omega}^{t},\mathbf{c})$}

        \State $\mathcal{R}
        =
        \{(\mathbf{x}_{i}^{r},
        \boldsymbol{\omega}_{i}^{r})\}_{i=1}^{N_r}$

        \State $\boldsymbol{\delta}_{i}^{r\rightarrow t}
        \gets
        \mathcal{T}_{\omega}
        (\boldsymbol{\omega}_{i}^{r},
        \boldsymbol{\omega}^{t})$

        \State $\mathbf{F}_{i}^{r}
        \gets
        E_{r}(\mathbf{x}_{i}^{r})$

        \State Compute
        $\mathbf{H}_{G}^{l}$,
        $\mathbf{E}^{l}$, and
        $\Delta\mathbf{H}^{l}$
        with GLoR-Control

        \State Compute
        \rev{$\widetilde{\mathbf{Q}}_{X}^{l,h}$},
        $\widetilde{\mathbf{K}}_{C,i}^{l,h}$, and
        $\widetilde{\mathbf{V}}_{C,i}^{l,h}$
        with OSTM

        \State $\mathbf{z}^{t}
        \gets
        \mathcal{E}_{\mathrm{VAE}}(\mathbf{x}^{t})$,
        $\boldsymbol{\xi}\sim\mathcal{N}(\mathbf{0},\mathbf{I})$,
        $u\sim\mathcal{U}(0,1)$

        \State $\mathbf{z}_{u}^{t}
        \gets
        (1-u)\mathbf{z}^{t}
        +u\boldsymbol{\xi}$

        \State $\mathbf{v}_{u}^{*}
        \gets
        \boldsymbol{\xi}-\mathbf{z}^{t}$
        by Eq.~\eqref{eq:fm_velocity}

        \State $\mathcal{L}_{\mathrm{FM}}
        \gets
        \left\|
        \mathbf{v}_{\theta}
        (\mathbf{z}_{u}^{t},u
        \mid
        \mathcal{R},
        \boldsymbol{\omega}^{t},
        \mathbf{c})
        -
        \mathbf{v}_{u}^{*}
        \right\|_{2}^{2}$

        \State Update $\theta$ by minimizing
        $\mathcal{L}_{\mathrm{FM}}$

    \EndFor
\EndFor

\end{algorithmic}
\end{algorithm}

\subsection{Reference-Information Residual Guidance}

RIRG estimates the incremental contribution of reference evidence by comparing model responses to complete and information-weakened references. It weights the resulting residual according to spatial information content and activates guidance in the later sampling stages. The training-free sampling procedure is summarized in Algorithm~\ref{alg:terraworld_sampling}.

\begin{algorithm}[t]
\caption{TerraWorld Sampling with RIRG}
\label{alg:terraworld_sampling}
\begin{algorithmic}[1]

\Require Reference set $\mathcal{R}$, target state $\boldsymbol{\omega}^{t}$,
semantic condition $\mathbf{c}$, weakening strength $\kappa$,
guidance scale $\lambda_{\max}$, time exponent $\beta$,
residual ratio $\rho$, sampling schedule $\{u_k\}_{k=0}^{K}$

\Ensure Generated target image $\widehat{\mathbf{x}}^{t}$

\State Construct weakened reference set
$\widetilde{\mathcal{R}} \gets \mathcal{W}_{\kappa}(\mathcal{R})$

\State Construct spatial information map
$\mathbf{S} \gets \operatorname{InfoMap}(\mathcal{R})$

\State Initialize target latent $\mathbf{z}_{u_0}^{t}$

\For{$k=0$ to $K-1$}

    \State $p_k \gets k/(K-1)$

    \State $\mathbf{v}_{k}^{+} \gets
    \mathbf{v}_{\theta}
    \left(
    \mathbf{z}_{u_k}^{t},
    u_k
    \mid
    \mathcal{R},
    \boldsymbol{\omega}^{t},
    \mathbf{c}
    \right)$

    \If{$p_k < 0.6$}

        \State $\widehat{\mathbf{v}}_{k}
        \gets
        \mathbf{v}_{k}^{+}$

    \Else

        \State $\mathbf{v}_{k}^{-} \gets
        \mathbf{v}_{\theta}
        \left(
        \mathbf{z}_{u_k}^{t},
        u_k
        \mid
        \widetilde{\mathcal{R}},
        \boldsymbol{\omega}^{t},
        \mathbf{c}
        \right)$

        \State $\mathbf{r}_{k}^{\mathrm{ref}}
        \gets
        \mathbf{v}_{k}^{+}
        -
        \mathbf{v}_{k}^{-}$

        \State $\mathbf{r}_{k}^{\mathrm{ref}}
        \gets
        \mathbf{r}_{k}^{\mathrm{ref}}
        \min
        \left(
        1,
        \rho
        \frac{
        \left\|\mathbf{v}_{k}^{+}\right\|
        }{
        \left\|\mathbf{r}_{k}^{\mathrm{ref}}\right\|
        +
        \epsilon
        }
        \right)$

        \State $\lambda_k
        \gets
        \lambda_{\max}
        (1-u_k)^{\beta}$

        \State $\widehat{\mathbf{v}}_{k}
        \gets
        \mathbf{v}_{k}^{+}
        +
        \lambda_k
        \mathbf{S}
        \odot
        \mathbf{r}_{k}^{\mathrm{ref}}$

    \EndIf

    \State $\mathbf{z}_{u_{k+1}}^{t}
    \gets
    \operatorname{ODEStep}
    \left(
    \mathbf{z}_{u_k}^{t},
    \widehat{\mathbf{v}}_{k},
    u_k,
    u_{k+1}
    \right)$

\EndFor

\State $\widehat{\mathbf{x}}^{t}
\gets
\operatorname{Decode}
\left(
\mathbf{z}_{u_K}^{t}
\right)$

\end{algorithmic}
\end{algorithm}

\subsubsection{Reference-Information Residual Estimation}

Given the reference set $\mathcal{R}$, the information-weakening operator $\mathcal{W}_{\kappa}$ suppresses fine structures and local details while preserving spatial coverage, observation state, and coarse scene composition:
\begin{equation}
\mathcal{R}^{-}
=
\left\{
\left(
\mathcal{W}_{\kappa}
\left(
\mathbf{x}_{i}^{r}
\right),
\boldsymbol{\omega}_{i}^{r}
\right)
\right\}_{i=1}^{N_r},
\label{eq:weakened_reference}
\end{equation}
where $\kappa$ controls the weakening strength.

The complete-reference and weakened-reference branches share the same target latent $\mathbf{z}_{u}^{t}$, sampling time $u$, target observation state $\boldsymbol{\omega}^{t}$, and semantic condition $\mathbf{c}$. Their velocity predictions are denoted by $\mathbf{v}_{u}^{+}$ and $\mathbf{v}_{u}^{-}$, respectively. The reference-information residual is defined as
\begin{equation}
\mathbf{r}_{u}^{\mathrm{ref}}
=
\mathbf{v}_{u}^{+}
-
\mathbf{v}_{u}^{-}.
\label{eq:reference_residual}
\end{equation}

Both branches use GLoR-Control to retrieve scene evidence and OSTM to map the evidence to the same target state. The generative prior, text semantics, and observation-state condition are shared. \rev{Their difference measures the model response to reference weakening. It can include sensor noise or changes induced by the weakening operation that do not correspond to useful scene structure.}

The residual $\mathbf{r}_{u}^{\mathrm{ref}}$ has the same spatial structure as the predicted velocity field and therefore preserves position-dependent reference contributions. To distinguish informative structures from unreliable local variations, RIRG further employs a spatial information map $\mathbf{S} \in [0,1]^{H_z \times W_z}$ computed from the reference observation and resized to the target latent resolution. Its raw response combines local gradient magnitude $G$, structure coherence $C$, and smoothed local variance $V$:
\begin{equation}
\mathbf{S}_{\mathrm{raw}}
=
0.5\,\operatorname{Norm}(G)C
+
0.3\,\operatorname{Norm}(V)
+
0.2\,C.
\label{eq:rirg_information_raw}
\end{equation}
The information map is then normalized using sample-wise quantiles:
\begin{equation}
\mathbf{S}
=
\operatorname{Clamp}
\left(
\frac{
\mathbf{S}_{\mathrm{raw}}-q_{0.40}
}{
q_{0.95}-q_{0.40}+\epsilon
},
0,1
\right).
\label{eq:rirg_information_map}
\end{equation}
Here, $q_{0.40}$ and $q_{0.95}$ denote the $40$th and $95$th percentiles of $\mathbf{S}_{\mathrm{raw}}$, respectively. \rev{The map favors locally organized responses. Gradient and variance terms can also respond to SAR speckle, and coherence weighting does not guarantee its removal. This is a heuristic spatial weight rather than a calibrated probability of geographic reliability. The coefficients are empirical.}

To prevent the reference residual from overwhelming the original model prediction, its magnitude is further constrained as
\begin{equation}
\mathbf{r}_{u}^{\mathrm{ref}}
\leftarrow
\mathbf{r}_{u}^{\mathrm{ref}}
\min
\left(
1,
\rho
\frac{
\left\|
\mathbf{v}_{u}^{+}
\right\|
}{
\left\|
\mathbf{r}_{u}^{\mathrm{ref}}
\right\|
+
\epsilon
}
\right),
\label{eq:rirg_residual_clamp}
\end{equation}
where $\rho$ controls the maximum residual-to-prediction norm ratio.

\begin{figure*}[htbp]
    \centering
    \includegraphics[width=\textwidth]{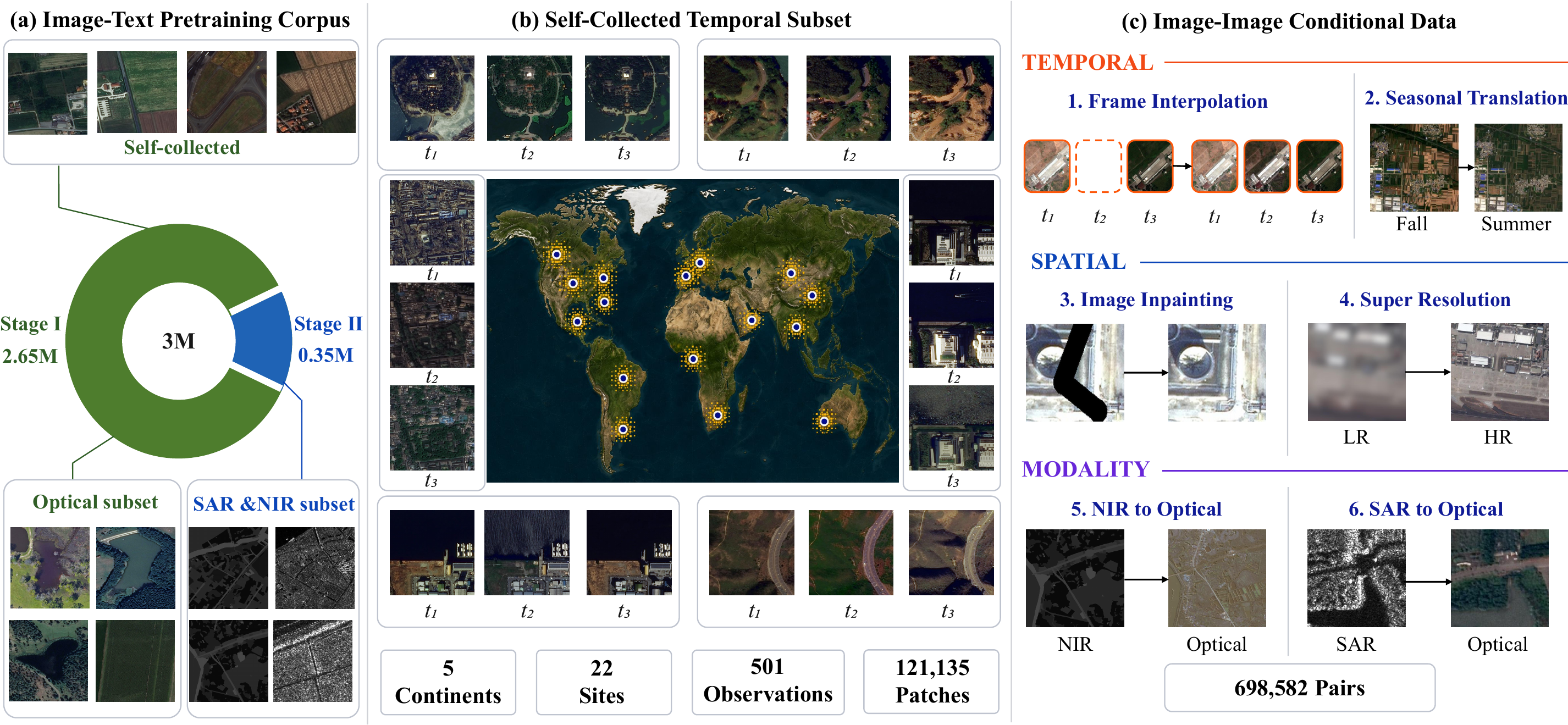}
    \caption{Overview of the data used for continual pretraining and conditional generation.
    (a) Composition and training order of the remote sensing pretraining corpus.
    (b) Geographic coverage and multitemporal content of the self-collected Jilin-1 optical subset, where each framed group shows observations of the same site acquired at different dates.
    (c) Representative construction of the conditional data for the six tasks in the temporal, spatial, and modality dimensions.}
    \label{fig:data_overview}
\end{figure*}
\subsubsection{Generation-Progress-Aware Residual Guidance}

Reference information serves different roles during generation. Early sampling primarily establishes scene semantics and global layout, whereas stronger reference constraints become more useful during later generation stages for recovering reference-consistent structures and spatial details. RIRG therefore activates residual guidance only after a predefined fraction of the sampling trajectory.

\rev{Let $p\in[0,1]$ denote normalized sampling-step progress, whereas $u$ is the flow-matching time variable. The threshold $p\geq0.6$ in Fig.~\ref{fig:framework} specifies when guidance is activated; it does not set $u$ to 0.6. We activate RIRG after 60\% of sampling steps:}
\begin{equation}
p_{\mathrm{start}} = 0.6.
\label{eq:rirg_start_progress}
\end{equation}
For $p < p_{\mathrm{start}}$, the original complete-reference prediction is retained:
\begin{equation}
\widehat{\mathbf{v}}_{u}
=
\mathbf{v}_{u}^{+}.
\label{eq:rirg_prediction_early}
\end{equation}

For $p \geq p_{\mathrm{start}}$, the guidance strength is defined as
\begin{equation}
\lambda(u)
=
\lambda_{\max}
(1-u)^{\beta},
\label{eq:rirg_schedule}
\end{equation}
where $\lambda_{\max}$ controls the maximum guidance strength and $\beta$ determines how rapidly the residual contribution increases toward the end of sampling. The guided velocity is then
\begin{equation}
\widehat{\mathbf{v}}_{u}
=
\mathbf{v}_{u}^{+}
+
\lambda(u)
\mathbf{S}
\odot
\mathbf{r}_{u}^{\mathrm{ref}}.
\label{eq:rirg_prediction}
\end{equation}

In our implementation, we set $\lambda_{\max}=0.25$, $\beta=2$, and $\rho=0.5$. Thus, the first $60\%$ of the sampling trajectory follows the original complete-reference prediction, while the remaining $40\%$ progressively strengthens spatially selected reference residuals. This late-stage strategy allows the generative prior to establish the coarse scene before reinforcing reference-consistent structures and details.

RIRG operates exclusively during sampling, leaving the conditional flow-matching training objective unchanged. The complete-reference and weakened-reference predictions can be evaluated sequentially or jointly along the batch dimension.

\subsection{Unified Observation Generation}

TerraWorld applies the unified objective in Eq.~\eqref{eq:unified_generation} across temporal, spatial, and cross-modal tasks by specifying reference observations and their transitions $\{\boldsymbol{\delta}_{i}^{r\rightarrow t}\}_{i=1}^{N_r}$ to the target observation state. The tasks use a common generative architecture and observation-conditioning interface. 

\rev{Building upon latent flow matching, TerraWorld implements observation-aware reference conditioning through GLoR-Control, which combines global scene context with localized reference retrieval. OSTM further modulates target--reference attention according to the observation states. A shared target query incorporates the target state and an aggregated source--target transition, while reference-specific keys and values retain their corresponding source-state information. During sampling, RIRG incorporates reference-sensitive velocity corrections through spatial weighting and norm stabilization. These mechanisms enable the generator to retrieve and incorporate sparse observation evidence according to the requested target state.}

\section{Experiments}

\subsection{Pretraining Corpus and Downstream Datasets}
\label{sec:data}

Fig.~\ref{fig:data_overview} presents the composition of the pretraining corpus, the geographic distribution of the self-collected multitemporal subset, and representative conditional samples for the six downstream tasks.

\textbf{Pretraining corpus.}
The continual pretraining corpus contains 3,002,337 remote sensing samples and is organized into two stages. The first stage establishes an optical remote sensing prior using Git-10M~\cite{liu2025text2earth} and a self-collected Jilin-1 multitemporal subset. Training within this stage follows a progressive resolution schedule.

We first select 2,000,288 image-text pairs from the $256\times256$ subset of Git-10M. The selected samples have an \texttt{img\_quality\_score} of at least 4.515 and contain valid spatial resolution and geographic location metadata. The quality score is provided with the original dataset and is used directly for sample selection. All selected images are upsampled to $512\times512$ pixels before training. The model is subsequently trained on 530,914 Git-10M image-text pairs whose native image size is $512\times512$ pixels. This sequential organization allows pretraining to progress from the larger low-resolution subset to imagery acquired at the target training resolution.

Following the Git-10M training, we introduce 121,135 optical patches collected from the Jilin-1 satellite constellation. The self-collected subset is derived from 501 original acquisitions with a ground sampling distance of approximately 0.5~m. It covers 22 sites across five continents, including airports, ports, bridges, urban landmarks, and representative natural landscapes. The detailed geographic composition is reported in Table~\ref{tab:self_collected_statistics}. The original scenes are spatially divided into RGB patches of $512\times512$ pixels. Multiple acquisition dates are retained for each site, providing repeated observations of stable geographic structures under varying temporal, surface, and imaging conditions.

\begin{table*}[t]
\small
\caption{Statistics of the self-collected Jilin-1 multitemporal optical subset.
Acq. denotes the number of original acquisitions at each site.}
\label{tab:self_collected_statistics}

\setlength{\tabcolsep}{3pt}
\renewcommand{\arraystretch}{1.08}

\begin{tabular*}{\textwidth}{
    @{\extracolsep{\fill}}
    lrrr
    @{\hspace{6pt}\vrule width 0.3pt\hspace{6pt}}
    lrrr
}
\toprule
Site
& Acq.
& Patches/Acq.
& Patches
& Site
& Acq.
& Patches/Acq.
& Patches \\
\midrule

Dubai
& 25 & 210 & 5,250
& Giza Pyramids
& 15 & 224 & 3,360 \\

Port of Tokyo
& 25 & 238 & 5,950
& Charles de Gaulle Airport
& 25 & 294 & 7,350 \\

Shanghai Pudong
& 20 & 224 & 4,480
& Los Angeles International Airport
& 25 & 238 & 5,950 \\

Port of Singapore
& 20 & 196 & 3,920
& Aswan High Dam
& 23 & 224 & 5,152 \\

Forbidden City
& 25 & 252 & 6,300
& Leaning Tower of Pisa
& 23 & 266 & 6,118 \\

Dammam Airport
& 25 & 224 & 5,600
& Pentagon
& 21 & 252 & 5,292 \\

Changbai Mountain Tianchi
& 25 & 266 & 6,650
& Hassan II Mosque
& 25 & 238 & 5,950 \\

San Diego
& 25 & 238 & 5,950
& Santiago International Airport
& 20 & 238 & 4,760 \\

Golden Gate Bridge
& 25 & 252 & 6,300
& Sydney Kingsford Smith Airport
& 25 & 238 & 5,950 \\

Diego Garcia
& 25 & 196 & 4,900
& Allianz Arena
& 13 & 294 & 3,822 \\

Sydney Opera House
& 23 & 238/525 & 6,335
& Estadio da Luz
& 23 & 252 & 5,796 \\

\bottomrule
\end{tabular*}
\end{table*}

The second pretraining stage extends the learned observation distribution beyond optical imagery. It contains 200,000 SAR image-text pairs selected from SARLANG-1M~\cite{wei2026sarlang} and 150,000 near-infrared image-text pairs derived from SSL4EO-S12-v1.1~\cite{wang2023ssl4eo}. The near-infrared samples use the Sentinel-2 B8 band centered at $842\,\mathrm{nm}$. The resulting corpus contains 2,652,337 optical samples in the first stage and 350,000 SAR and near-infrared samples in the second stage.

\textbf{Downstream datasets.}
The six conditional generation tasks contain 698,582 samples in total, corresponding to 1,488,619 image instances when each position in an image pair or triplet is counted separately. The latter statistic represents the image instances involved in conditional generation rather than the number of unique raw scenes. Table~\ref{tab:task_statistics} summarizes the data scale of each task. Representative reference and target observations are shown in Fig.~\ref{fig:data_overview}(c).

\begin{table}[t]
\small
\caption{Dataset statistics for the six conditional generation tasks.}
\label{tab:task_statistics}
\setlength{\tabcolsep}{3.5pt}
\renewcommand{\arraystretch}{1.06}
\begin{tabular*}{\columnwidth}{@{\extracolsep{\fill}}llr}
\toprule
Dimension & Task & Number of samples \\
\midrule
\multirow{2}{*}{Temporal}
& Frame interpolation & 91,455 triplets \\
& Seasonal translation & 288,431 pairs \\
\midrule
\multirow{2}{*}{Spatial}
& Image inpainting & 281,696 pairs \\
& Super-resolution & 10,000 pairs \\
\midrule
\multirow{2}{*}{Modality}
& NIR to optical & 7,000 pairs \\
& SAR to optical & 20,000 pairs \\
\bottomrule
\end{tabular*}
\end{table}

For temporal frame interpolation, we use the Functional Map of the World dataset~\cite{christie2018functional}. After consistent preprocessing, multitemporal observations are organized according to geographic location and acquisition date. The resulting data contain 274,365 images from 62 land-use categories, from which 91,455 three-frame sequences are constructed. We use 89,955 sequences for training and reserve 1,500 geographically disjoint sequences for testing. All images are processed at $512\times512$ pixels.

\begin{table}[t]
\small
\caption{Component configurations used in the ablation studies. RS-PT denotes continual pretraining on remote sensing data.}
\label{tab:component_configurations}
\setlength{\tabcolsep}{4pt}
\renewcommand{\arraystretch}{1.05}
\begin{tabular*}{\columnwidth}{@{\extracolsep{\fill}}ccccc}
\toprule
Configuration & RS-PT & GLoR & OSTM & RIRG \\
\midrule
(a) &  &  &  &  \\
(b) & $\checkmark$ &  &  &  \\
(c) & $\checkmark$ & $\checkmark$ &  &  \\
(d) & $\checkmark$ &  & $\checkmark$ &  \\
(e) & $\checkmark$ & $\checkmark$ & $\checkmark$ &  \\
(f) & $\checkmark$ &  &  & $\checkmark$ \\
(g) & $\checkmark$ & $\checkmark$ & $\checkmark$ & $\checkmark$ \\
\bottomrule
\end{tabular*}
\end{table}
\rev{\textbf{Downstream dataset preparation.}}
Seasonal translation is conducted on SSL4EO-S12~\cite{wang2023ssl4eo}, which provides observations of the same geographic locations across four seasons. The original collection contains 243,968 four-frame sequences. We use 197,643 sequences to construct 286,431 training pairs involving 572,862 source and target image instances. The test set contains 2,000 geographically separated sequences, from which one source-target pair is selected per sequence. The resulting dataset contains 288,431 seasonal translation pairs.

For image inpainting, we use 274,365 functional Map of the World (fMoW) images for training and 7,331 images for testing, resulting in 281,696 conditional samples~\cite{christie2018functional}. A masked observation and its corresponding unoccluded image constitute each conditional pair. The mask generation protocol is described in the task-specific experimental setting.

The super-resolution experiments use the aerial image dataset~\cite{xia2017aid}. AID contains 10,000 images acquired under diverse geographic, seasonal, and imaging conditions, with spatial resolutions ranging from 0.5 to 8~m. Its 30 scene categories include airports, bare land, baseball fields, beaches, bridges, residential areas, and transportation facilities. We divide the dataset into training and test subsets with a ratio of four to one. The construction of paired low-resolution and high-resolution observations is described in the corresponding task setting.

For SAR-to-optical generation, we use QXS-SAROPT~\cite{huang2021qxs}. The dataset contains 20,000 \rev{SAR and optical image pairs with approximate spatial alignment} covering Qingdao, Shanghai, and San Diego. Each pair consists of two $256\times256$ patches with a spatial resolution of 1~m. The SAR observations are acquired by Gaofen-3, while the optical images are obtained from Google Earth. The dataset is divided into training and test subsets with a ratio of four to one.

Near-infrared-to-optical generation is conducted on WHU-OPT-SAR~\cite{li2022mcanet}. The original dataset contains 100 geometrically aligned scenes of $5556\times3704$ pixels. The optical and near-infrared observations are acquired by Gaofen-1, while the corresponding SAR observations are acquired by Gaofen-3. The aligned products have a spatial resolution of 5~m. We retain the near-infrared and optical observations and follow the patch preparation strategy used in MMM-RS~\cite{luo2024mmmrs}. The original scenes are cropped and resized into 7,000 paired patches of $512\times512$ pixels. The resulting pairs are divided into training and test subsets with a ratio of nine to one.

The pretraining corpus supports remote sensing domain adaptation, while the conditional datasets provide reference--target observations for evaluating temporal, spatial, and cross-modal generation.

\begin{figure*}[t]
    \centering
    \includegraphics[width=0.99\linewidth]{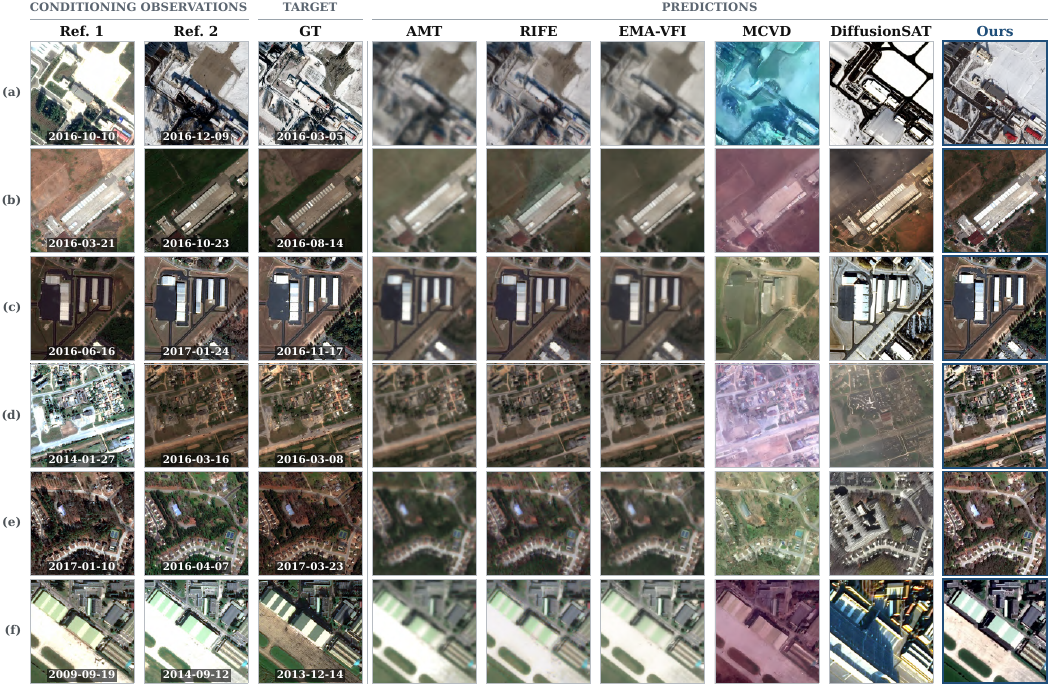}
    \caption{Qualitative comparison on the temporal interpolation task. Ref.~1 and Ref.~2 denote the conditioning observations, and GT denotes the ground truth image at the target date. Rows (a) and (e) show extrapolation beyond the temporal range of the conditioning observations. The remaining rows show interpolation between observed dates. The acquisition date of each image is provided at the bottom. The acquisition dates are inherited from the original fMoW archive.} 
    \label{fig:temporal_interpolation}
\end{figure*}

\subsection{Evaluation Tasks and Implementation Details}

\textbf{Evaluation tasks.}
We evaluate the proposed framework on six conditional generation tasks organized along the temporal, spatial, and sensor-modality dimensions of incomplete Earth observation. Temporal generation includes frame interpolation and seasonal translation, which examine the recovery of unobserved acquisition times and season-dependent surface states. Spatial generation includes image inpainting and super-resolution, focusing on missing-region completion and fine-structure reconstruction. Cross-modality generation includes NIR-to-optical and SAR-to-optical synthesis, which evaluate whether geographic structures can be preserved while reconstructing the radiometric appearance of a target sensor modality. The datasets and sample statistics are described in Section~\ref{sec:data}.

\textbf{Common model configuration.}
All task adaptations start from the same checkpoint obtained through two-stage continual pretraining on remote sensing data. The six tasks use the same generative backbone, observation-state representation, reference-observation interface, and condition injection strategy. The formulations of GLoR-Control, OSTM, and RIRG remain unchanged, without introducing task-specific generative backbones or output heads. 
\rev{Each task is adapted independently, producing a separate final checkpoint. The evaluated super-resolution scales also use independently adapted checkpoints.}

\begin{table}[!t]
\color{black}\centering
\caption{\color{black}Training resources. Batch is global; GPU-h is GPU count times elapsed hours. SR time totals the three scales.}
\label{tab:training-cost}
\begingroup\footnotesize
\setlength{\tabcolsep}{2pt}
\begin{tabular*}{\columnwidth}{@{\extracolsep{\fill}}lrrrr@{}}
\toprule
Stage / task & GPUs & Batch & Hours & GPU-h\\
\midrule
Pretraining I & 8 & 128 & 56 & 448\\
Pretraining II & 8 & 128 & 48 & 384\\
\midrule
SAR to optical & 2 & 16 & 22 & 44\\
NIR to optical & 4 & 16 & 20.5 & 82\\
fMoW temporal & 8 & 16 & 20.3 & 162.4\\
Inpainting & 4 & 32 & 40 & 160\\
Seasonal translation & 4 & 64 & 21.5 & 86\\
SR (three scales) & 3 & 12 & 44 & 132\\
\bottomrule
\end{tabular*}
\endgroup
\end{table}

\textbf{Implementation details.}
\rev{Task adaptation generally uses AdamW with momentum coefficients $(0.9,0.999)$ and $\epsilon=10^{-8}$. The initial learning rate is $10^{-4}$ unless otherwise stated. Adaptation uses 30,000 updates, except for the 20,000-update SR setting described below. Inference uses 28 sampling steps. Weight decay is $10^{-2}$ and is adjusted to $10^{-4}$ for inpainting. Resource allocation and global batch size are task-specific.

TerraWorld is trained on NVIDIA A100 GPUs, with resource allocations specified separately for pretraining and downstream adaptation. Stage~I and Stage~II each use eight GPUs with a global batch size of 128. Stage~I takes 56 hours, followed by 48 hours for Stage~II, resulting in a total pretraining cost of 832 A100 GPU-hours.

Downstream task adaptation uses two to eight A100 GPUs, with global batch sizes ranging from 12 to 64. The three independently trained super-resolution scales require a combined 44 hours on three GPUs. The remaining task-adaptation times range from 20.3 to 40 hours. Table~\ref{tab:training-cost} provides the detailed resource allocation and corresponding GPU-hours for each configuration.}

Table~\ref{tab:component_configurations} defines the component configurations used in the ablation studies. RS-PT denotes the two-stage continual pretraining on remote sensing data. Configuration (a) uses the original general-domain initialization, while configuration (b) introduces the remote sensing generative prior. Configurations (c), (d), and (f) evaluate the individual contributions of GLoR-Control, OSTM, and RIRG, respectively. Configuration (e) examines the complementary effects of observation retrieval and state transition modeling. Configuration (g) denotes the complete model. GLoR-Control and OSTM operate within the conditional feature interaction process, whereas RIRG is activated during inference. The ablation studies follow the data split, training protocol, and evaluation settings of the complete model. Each task reports the component configurations evaluated for that task.

\subsection{Temporal Generation Tasks}
\begin{table*}[t]
\small
\caption{Quantitative comparison on the temporal interpolation task. The best and second-best results are highlighted in bold and underlined, respectively.}
\label{tab:interpolation_comparison}
\setlength{\tabcolsep}{4pt}
\renewcommand{\arraystretch}{1.05}
\begin{tabular*}{\textwidth}{@{\extracolsep{\fill}}lcccccc}
\toprule
Method
& FID$\downarrow$
& LPIPS$\downarrow$
& KID$\downarrow$
& A-DISTS$\downarrow$
& TOPIQ-FR$\uparrow$
& TOPIQ-PIPAL$\uparrow$ \\
\midrule
RIFE~\cite{huang2022real}
& 64.4972
& 0.5968
& 0.021929
& \second{0.4384}
& \second{0.2909}
& 0.2042 \\
AMT~\cite{li2023amt}
& 112.4905
& 0.7939
& 0.059971
& 0.4986
& 0.2708
& 0.1465 \\
EMA-VFI~\cite{zhang2023extracting}
& 74.9678
& 0.6636
& 0.029898
& 0.4577
& 0.2858
& 0.1841 \\
MCVD~\cite{voleti2022mcvd}
& 104.4776
& 0.6306
& 0.064218
& 0.4594
& 0.2450
& 0.1729 \\
DiffusionSat~\cite{khanna2024diffusionsat}
& \second{63.7993}
& \second{0.5767}
& \second{0.020395}
& 0.4826
& 0.2580
& \second{0.2232} \\
\method{} (Ours)
& \best{32.2943}
& \best{0.3824}
& \best{0.004811}
& \best{0.3674}
& \best{0.3270}
& \best{0.3119} \\
\bottomrule
\end{tabular*}
\end{table*}

\begin{table}[!t]
\footnotesize
\caption{Component contribution analysis on the temporal interpolation task. The component configurations are defined in Table~\ref{tab:component_configurations}. The best and second-best results are highlighted in bold and underlined, respectively.}
\label{tab:interpolation_ablation}
\setlength{\tabcolsep}{1.5pt}
\renewcommand{\arraystretch}{1.05}
\begin{tabular*}{\columnwidth}{@{\extracolsep{\fill}}ccccccc}
\toprule
Configuration
& FID$\downarrow$
& LPIPS$\downarrow$
& KID$\downarrow$
& A-DISTS$\downarrow$
& \shortstack{TOPIQ-\\FR$\uparrow$}
& \shortstack{TOPIQ-\\PIPAL$\uparrow$} \\
\midrule
(a)
& 40.4831
& 0.4739
& 0.007580
& 0.4061
& 0.2934
& 0.2542 \\
(b)
& 36.9236
& 0.4256
& 0.006812
& 0.3898
& 0.2995
& 0.2773 \\
(c)
& 34.3474
& 0.4232
& 0.005777
& 0.3850
& 0.3090
& 0.2762 \\
(d)
& 34.4584
& 0.4317
& 0.005423
& 0.3878
& 0.3035
& 0.2734 \\
(e)
& \second{32.7857}
& \second{0.3827}
& \second{0.005226}
& \best{0.3671}
& \best{0.3273}
& \second{0.3110} \\
(f)
& 36.3849
& 0.4256
& 0.006719
& 0.3901
& 0.2982
& 0.2770 \\
(g)
& \best{32.2943}
& \best{0.3824}
& \best{0.004811}
& \second{0.3674}
& \second{0.3270}
& \best{0.3119} \\
\bottomrule
\end{tabular*}
\end{table}
\subsubsection{Temporal Interpolation}
\mbox{}\par
\textbf{Experimental setup.}
We use the fMoW temporal split described in Section~\ref{sec:data}, comprising 89,955 training sequences and 1,500 geographically disjoint test sequences. Each sequence consists of two conditioning observations and one target observation. The test set evaluates two forms of temporal completion. Among the 1,500 sequences, 910 correspond to interpolation, where the target date lies between the two conditioning observations. The remaining 590 correspond to extrapolation, where the target date lies outside the temporal range of the conditioning observations. Unless otherwise specified, the reported results are computed over the complete test set and therefore reflect performance under both temporal settings.

For a fair comparison, all competing methods are trained or fine-tuned using the same fMoW training split and evaluated with identical conditioning observations, target images, and test partitions. Detailed implementation settings of the competing methods are provided in Appendix~\ref{app:temporal_interpolation_impl}.

Temporal completion requires the generated observation to agree with the target distribution while preserving geographic structures, radiometric appearance, and perceptually important details. We therefore employ FID, KID, LPIPS, A-DISTS, TOPIQ-FR, and TOPIQ-PIPAL for evaluation~\cite{heusel2017gans,binkowski2018demystifying,zhang2018unreasonable,ding2021locally,chen2024topiq}. FID and KID measure the distributional discrepancy between generated and real target images, with KID providing an unbiased estimate for a finite number of samples. LPIPS evaluates perceptual differences in a deep feature space. A-DISTS jointly measures structural and textural similarity at the local level. TOPIQ-FR provides a semantics-aware full-reference assessment of perceptual quality, while TOPIQ-PIPAL is more sensitive to the complex distortions commonly introduced by image restoration and generative reconstruction.

\textbf{Comparison with existing methods.}
We compare \method{} with five representative approaches. RIFE~\cite{huang2022real}, AMT~\cite{li2023amt}, and EMA-VFI~\cite{zhang2023extracting} perform frame interpolation through motion estimation and interframe feature interaction. MCVD~\cite{voleti2022mcvd} formulates video prediction and interpolation as conditional diffusion. DiffusionSat~\cite{khanna2024diffusionsat} incorporates spatiotemporal metadata into satellite image generation.

Table~\ref{tab:interpolation_comparison} reports the quantitative results. The proposed method achieves the best performance across all six metrics. Compared with the strongest competing result for each metric, \method{} reduces FID from 63.7993 to 32.2943 and KID from 0.020395 to 0.004811, corresponding to reductions of 49.38\% and 76.41\%, respectively. It also reduces LPIPS by 33.69\% relative to DiffusionSat and A-DISTS by 16.19\% relative to RIFE. These improvements indicate that the generated observations more closely match the target images in deep perceptual representations, local structures, and textural characteristics. TOPIQ-FR improves by 12.41\% over RIFE, while TOPIQ-PIPAL improves by 39.73\% over DiffusionSat. The results demonstrate that \method{} not only captures the distribution of the target temporal state but also preserves geographic layouts and local spatial structures from the conditioning observations.

\rev{\textbf{Interpolation and extrapolation.}}

\rev{To further evaluate temporal generation capability, we separately assess 910 interpolation cases and 590 extrapolation cases. Interpolation targets lie between the reference dates, while extrapolation targets are located outside the observed temporal interval.}

\rev{Table~\ref{tab:temporal-subsets} reports the subset results. TerraWorld consistently outperforms the five compared baselines across all six metrics in both settings. For interpolation, it achieves an FID of 44.33 and an LPIPS of 0.3889. For extrapolation, the corresponding values are 64.06 and 0.3722, with the next-best FID reaching 95.9731.}

\begin{table*}[!t]
\color{black}\centering
\caption{\color{black}Temporal generation evaluated separately on interpolation and extrapolation. Each group uses its own reference and target images. Best values within each group are bold.}
\label{tab:temporal-subsets}
\begingroup\fontsize{9}{10}\selectfont
\setlength{\tabcolsep}{5pt}
\begin{tabular*}{\textwidth}{@{\extracolsep{\fill}}l r r r r r r@{}}
\toprule
\multicolumn{7}{c}{Interpolation ($n=910$)}\\
Method & FID \dn & LPIPS \dn & KID \dn & A-DISTS \dn & TOPIQ-FR \up & TOPIQ-PIPAL \up\\
\midrule
RIFE & 70.5650 & 0.5797 & 0.019696 & 0.4126 & 0.3051 & 0.2284\\
AMT & 117.0129 & 0.7907 & 0.061327 & 0.4742 & 0.2770 & 0.1537\\
EMA-VFI & 99.9395 & 0.6744 & 0.040968 & 0.4505 & 0.2909 & 0.1842\\
MCVD & 125.0883 & 0.6349 & 0.071406 & 0.4615 & 0.2437 & 0.1712\\
DiffusionSat & 79.5664 & 0.5715 & 0.020619 & 0.4805 & 0.2585 & 0.2252\\
TerraWorld & \textbf{44.33} & \textbf{0.3889} & \textbf{0.004661} & \textbf{0.3719} & \textbf{0.3240} & \textbf{0.3061}\\
\bottomrule
\end{tabular*}
\par\vspace{0.6em}
\begin{tabular*}{\textwidth}{@{\extracolsep{\fill}}l r r r r r r@{}}
\toprule
\multicolumn{7}{c}{Extrapolation ($n=590$)}\\
Method & FID \dn & LPIPS \dn & KID \dn & A-DISTS \dn & TOPIQ-FR \up & TOPIQ-PIPAL \up\\
\midrule
RIFE & 131.7536 & 0.6231 & 0.042941 & 0.4782 & 0.2690 & 0.1668\\
AMT & 170.9907 & 0.7990 & 0.077195 & 0.5364 & 0.2611 & 0.1353\\
EMA-VFI & 114.7354 & 0.6471 & 0.033481 & 0.4687 & 0.2779 & 0.1839\\
MCVD & 127.1184 & 0.6239 & 0.054085 & 0.4562 & 0.2469 & 0.1757\\
DiffusionSat & 95.9731 & 0.5847 & 0.019697 & 0.4859 & 0.2573 & 0.2202\\
TerraWorld & \textbf{64.06} & \textbf{0.3722} & \textbf{0.004232} & \textbf{0.3604} & \textbf{0.3315} & \textbf{0.3207}\\
\bottomrule
\end{tabular*}
\endgroup
\end{table*}

Fig.~\ref{fig:temporal_interpolation} presents representative qualitative results. Conventional frame interpolation methods tend to produce blurred boundaries, degraded road structures, and oversmoothed textures when the conditioning observations are separated by a large temporal interval. MCVD exhibits noticeable color and radiometric shifts. Some results produced by DiffusionSat contain structural reconstruction errors or appearance variations that are inconsistent with the target date. In comparison, \method{} more reliably preserves road geometry, building contours, and spatial relationships among ground objects while producing colors and local textures consistent with the target observation. The advantage is particularly evident in airports, industrial facilities, and densely built areas, where \method{} retains regular geometric structures without introducing excessive smoothing.

\textbf{Component contribution analysis.}
Table~\ref{tab:interpolation_ablation} analyzes the contribution of each component. The corresponding configurations are defined in Table~\ref{tab:component_configurations}. Introducing remote sensing continual pretraining in configuration (b) reduces FID from 40.4831 to 36.9236 and consistently improves the remaining metrics. This result confirms that remote sensing pretraining provides more reliable scene and texture priors for recovering missing temporal observations.

\rev{GLoR-Control is particularly valuable when reference observations exhibit substantial variations in appearance or observation conditions. In temporal generation, differences between acquisition dates increase the complexity of identifying relevant reference evidence. By incorporating global scene context into local feature retrieval, GLoR-Control enables more selective use of reference information. In Table~\ref{tab:interpolation_ablation}, introducing GLoR-Control into the EO-pretrained configuration reduces FID from 36.9236 to 34.3474.}

Adding either GLoR-Control or OSTM further improves the overall performance. Their joint use in configuration (e) reduces FID to 32.7857 and achieves the best A-DISTS and TOPIQ-FR scores. These results demonstrate the complementary effects of retrieving scene evidence and modeling observation state transitions. RIRG alone provides only limited gains over configuration (b). When combined with GLoR-Control and OSTM, the complete configuration achieves the best FID, LPIPS, KID, and TOPIQ-PIPAL scores. This result suggests that reference residual guidance is more effective when supported by reliable scene retrieval and observation state transition modeling, allowing the sampling process to emphasize structures and details relevant to the target temporal state.

\subsubsection{Seasonal Translation}
\mbox{}\par

\begin{figure*}[t]
    \centering
    \includegraphics[width=0.99\linewidth]{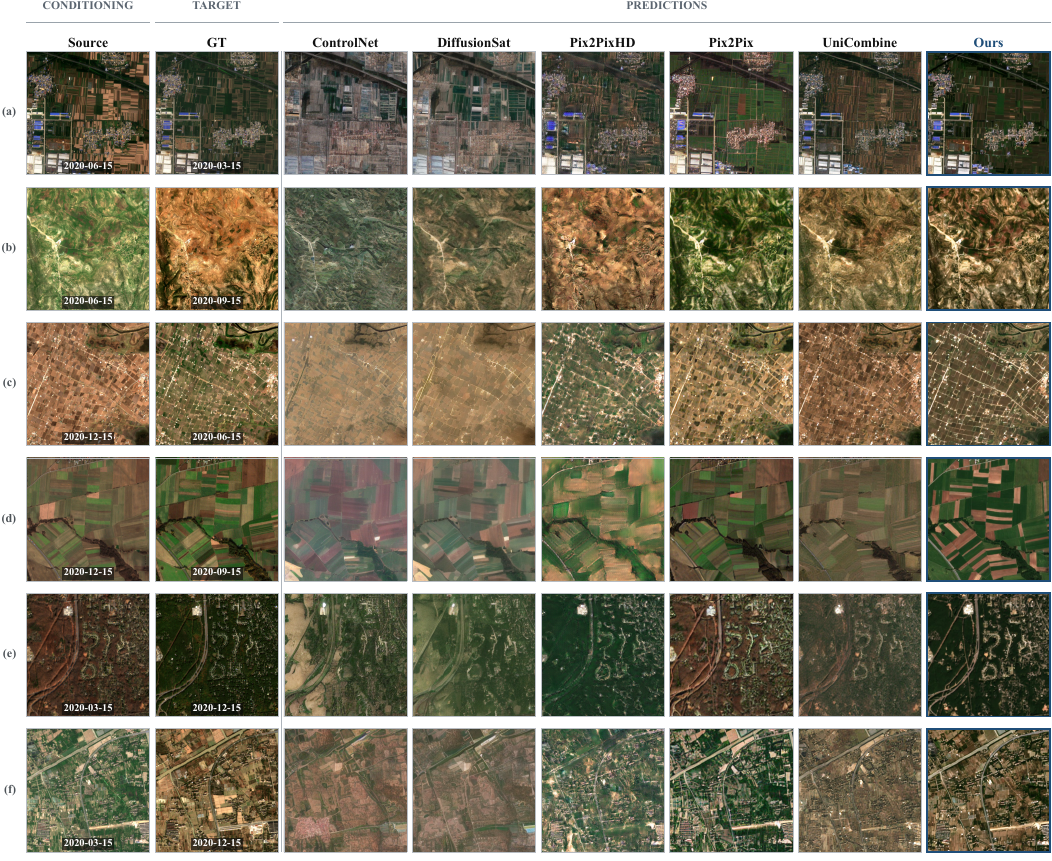}
    \caption{Qualitative comparison on the seasonal image generation task. Ref. denotes the conditioning observation from the source season, and GT denotes the ground-truth image under the target seasonal state.}
    \label{fig:seasonal_generation}
\end{figure*}

\begin{table*}[t]
\small
\caption{Quantitative comparison on the seasonal image generation task. The best and second-best results are highlighted in bold and underlined, respectively.}
\label{tab:season_comparison}
\setlength{\tabcolsep}{4pt}
\renewcommand{\arraystretch}{1.05}
\begin{tabular*}{\textwidth}{@{\extracolsep{\fill}}lcccccc}
\toprule
Method
& FID$\downarrow$
& LPIPS$\downarrow$
& KID$\downarrow$
& A-DISTS$\downarrow$
& TOPIQ-FR$\uparrow$
& TOPIQ-PIPAL$\uparrow$ \\
\midrule
ControlNet~\cite{zhang2023controlnet}
& 48.1827
& 0.5068
& 0.015120
& 0.4453
& 0.3093
& 0.2095 \\
DiffusionSat~\cite{khanna2024diffusionsat}
& 42.6366
& 0.4177
& 0.074547
& 0.5031
& 0.2771
& 0.1944 \\
Pix2PixHD~\cite{wang2018pix2pixhd}
& 49.7464
& \second{0.3226}
& 0.018180
& \second{0.3716}
& 0.3988
& \second{0.3278} \\
UniCombine~\cite{wang2025unicombine}
& 41.1811
& 0.3667
& 0.015179
& 0.3795
& \second{0.4048}
& 0.2951 \\
InstructPix2Pix~\cite{brooks2023instructpix2pix}
& \second{34.8232}
& 0.3490
& \second{0.007569}
& 0.3920
& 0.3869
& 0.3075 \\
\method{} (Ours)
& \best{29.7877}
& \best{0.2983}
& \best{0.003441}
& \best{0.3501}
& \best{0.4448}
& \best{0.3807} \\
\bottomrule
\end{tabular*}
\end{table*}

\begin{table}[!t]
\footnotesize
\caption{Component contribution analysis on the seasonal image generation task. The component configurations are defined in Table~\ref{tab:component_configurations}. The best and second-best reported results are highlighted in bold and underlined, respectively.}
\label{tab:season_ablation}
\setlength{\tabcolsep}{1.5pt}
\renewcommand{\arraystretch}{1.05}
\begin{tabular*}{\columnwidth}{@{\extracolsep{\fill}}ccccccc}
\toprule
Configuration
& FID$\downarrow$
& LPIPS$\downarrow$
& KID$\downarrow$
& A-DISTS$\downarrow$
& \shortstack{TOPIQ-\\FR$\uparrow$}
& \shortstack{TOPIQ-\\PIPAL$\uparrow$} \\
\midrule
(a)
& 35.2270
& 0.3375
& 0.008770
& 0.3669
& 0.4025
& 0.3496 \\
(b)
& 34.9140
& 0.3308
& 0.009000
& 0.3651
& 0.4095
& 0.3597 \\
(c)
& 32.2320
& 0.3312
& 0.006620
& 0.3647
& 0.4129
& 0.3580 \\
(d)
& 32.7010
& 0.3308
& 0.006950
& 0.3650
& 0.4131
& 0.3601 \\
(e)
& \second{30.8954}
& \second{0.3156}
& \second{0.006103}
& \second{0.3600}
& \second{0.4278}
& \second{0.3656} \\
(f)
& 34.1420
& 0.3312
& 0.008570
& 0.3645
& 0.4096
& 0.3577 \\
(g)
& \best{29.7877}
& \best{0.2983}
& \best{0.003441}
& \best{0.3501}
& \best{0.4448}
& \best{0.3807} \\
\bottomrule
\end{tabular*}
\end{table}
\textbf{Experimental setup.}
We use the SSL4EO-S12 seasonal split described in Section~\ref{sec:data}, comprising 286,431 training pairs and 2,000 test pairs. Given an optical observation and a target season condition, the model generates an observation of the same geographic scene in the specified seasonal state. The evaluation covers all 12 ordered transitions among spring, summer, autumn, and winter. The test set is balanced across transition directions, with 166 or 167 samples assigned to each direction.

We adopt the same six metrics used for temporal interpolation, including FID, KID, LPIPS, A-DISTS, TOPIQ-FR, and TOPIQ-PIPAL. These metrics jointly evaluate distributional consistency, perceptual similarity, structural fidelity, and restoration quality.

For a fair comparison, all competing methods are trained or fine-tuned using the same seasonal training pairs and evaluated on the identical test set. Detailed implementation settings are provided in Appendix~\ref{app:seasonal_translation_impl}.

\textbf{Comparison with existing methods.}
We compare \method{} with five representative approaches. ControlNet and InstructPix2Pix represent general conditional diffusion and instruction-guided editing methods, respectively. DiffusionSat is designed for satellite image generation, Pix2PixHD performs adversarial image translation, and UniCombine provides multi-conditional generation through a diffusion transformer~\cite{zhang2023controlnet,khanna2024diffusionsat,wang2018pix2pixhd,wang2025unicombine,brooks2023instructpix2pix}.

Table~\ref{tab:season_comparison} reports the quantitative results. \method{} achieves the best performance across all six metrics. Compared with the strongest competing result for each metric, it reduces FID, LPIPS, KID, and A-DISTS by 14.46\%, 7.53\%, 54.54\%, and 5.79\%, respectively, while improving TOPIQ-FR and TOPIQ-PIPAL by 9.88\% and 16.14\%. The quantitative gains are accompanied by improved scene preservation in the qualitative examples shown in Fig.~\ref{fig:seasonal_generation}.

Fig.~\ref{fig:seasonal_generation} presents representative qualitative results. Some competing methods retain source-season appearance or disturb local structures during translation. In comparison, \method{} better preserves the scene layout while adapting vegetation appearance to the target season.

\textbf{Component contribution analysis.}
Table~\ref{tab:season_ablation} analyzes the contribution of each component. Remote sensing continual pretraining in configuration (b) improves five of the six metrics over configuration (a), providing more suitable scene and texture priors for seasonal generation. Adding either GLoR-Control or OSTM further improves the overall performance. \rev{Their joint use in configuration (e) improves on either module alone and gives the second-best values on all six metrics, behind the complete model.}

RIRG alone provides limited gains over configuration (b). When combined with GLoR-Control and OSTM, the complete configuration (g) achieves the best performance across all six metrics, reducing FID from 30.8954 to 29.7877 relative to configuration (e). This result indicates that reference residual guidance becomes more effective after reliable scene correspondence and seasonal state transitions have been established, allowing the sampling process to emphasize transferable structures and season-dependent details.

\begin{table*}[t]
\small
\caption{Quantitative comparison on the AID super-resolution task. MSCT results are reported from the corresponding benchmark study~\cite{yao2024single}. The best and second-best results at each scale factor are highlighted in bold and underlined, respectively.}
\label{tab:sr_comparison}
\setlength{\tabcolsep}{4pt}
\renewcommand{\arraystretch}{1.05}
\begin{tabular*}{\textwidth}{@{\extracolsep{\fill}}lcccccc}
\toprule
& \multicolumn{2}{c}{$2\times$}
& \multicolumn{2}{c}{$4\times$}
& \multicolumn{2}{c}{$8\times$} \\
\cmidrule(lr){2-3}
\cmidrule(lr){4-5}
\cmidrule(lr){6-7}
Method
& PSNR$\uparrow$
& SSIM$\uparrow$
& PSNR$\uparrow$
& SSIM$\uparrow$
& PSNR$\uparrow$
& SSIM$\uparrow$ \\
\midrule
Bicubic
& 32.6890 & 0.8972
& 27.3597 & 0.7083
& 24.3431 & 0.5591 \\
ESPCN~\cite{shi2016espcn}
& 34.3319 & 0.9256
& 28.2047 & 0.7474
& 24.7998 & 0.5797 \\
VDSR~\cite{kim2016accurate}
& 35.2394 & 0.9360
& 29.0174 & 0.7784
& 25.3129 & 0.6088 \\
EDSR~\cite{lim2017enhanced}
& 35.4436 & 0.9381
& 29.1931 & 0.7843
& 25.4589 & 0.6171 \\
MSRN~\cite{li2018msrn}
& 35.4768 & 0.9384
& 29.2094 & 0.7848
& 25.4580 & 0.6175 \\
RDN~\cite{zhang2018residual}
& 35.4108 & 0.9377
& 29.1580 & 0.7831
& 25.4349 & 0.6158 \\
HAT~\cite{chen2023activating}
& \second{35.5702}
& \second{0.9394}
& 29.3443
& 0.7891
& 25.5711
& \second{0.6232} \\
HSENet~\cite{lei2022hsenet}
& 35.5395
& 0.9391
& 29.2593
& 0.7862
& 25.4851
& 0.6181 \\
MSCT~\cite{yao2024single}
& \best{35.6326}
& \best{0.9401}
& \second{29.3654}
& \second{0.7898}
& \second{25.5750}
& 0.6228 \\
\method{} (Ours)
& 35.2288
& 0.9268
& \best{29.4586}
& \best{0.7944}
& \best{27.0755}
& \best{0.6688} \\
\bottomrule
\end{tabular*}
\end{table*}

\begin{figure}[t]
    \centering
    \includegraphics[width=0.98\columnwidth]{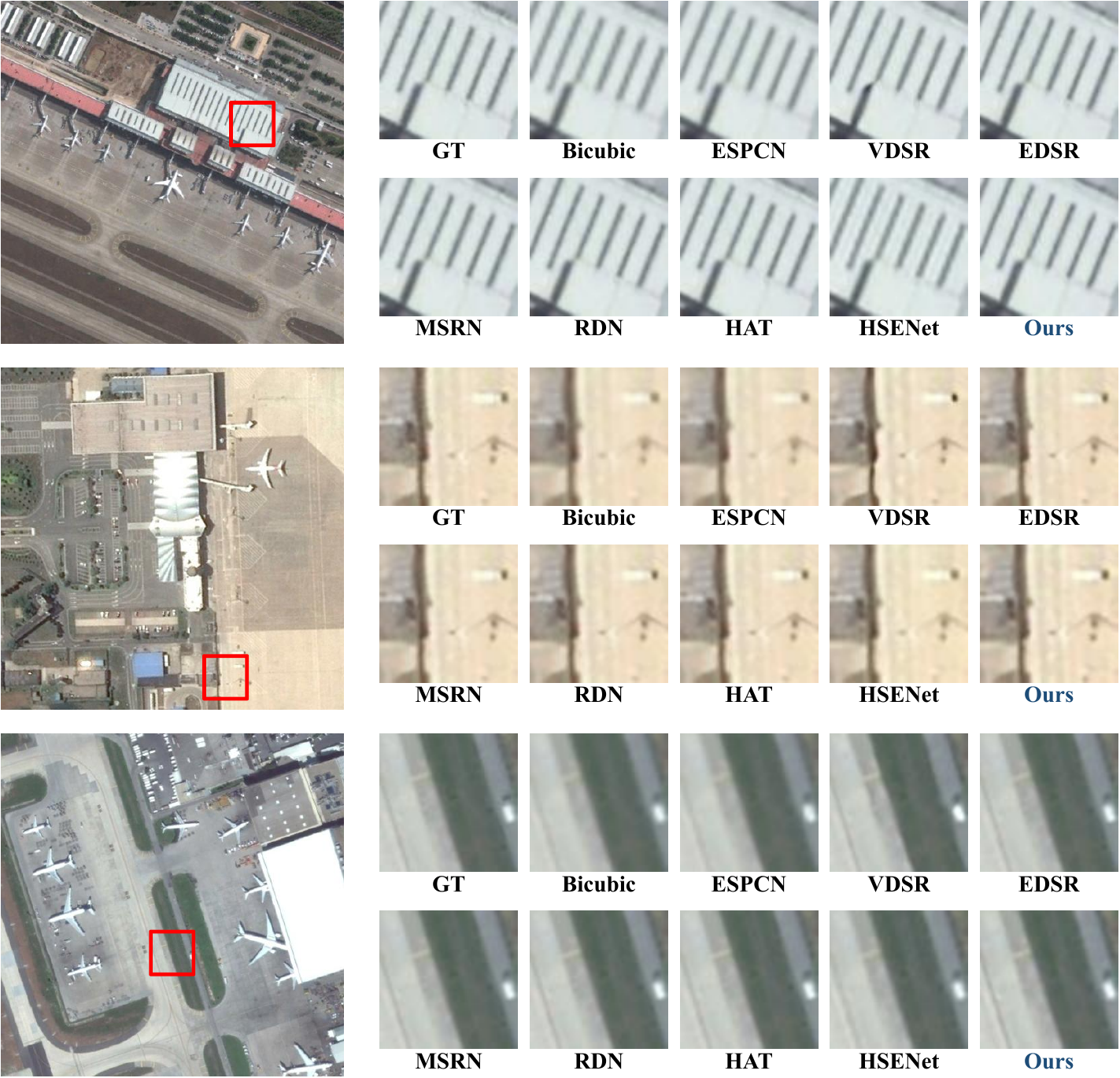}
    \caption{Qualitative comparison on AID at the $2\times$ scale factor. The left column shows the complete target images, where the red boxes indicate the regions enlarged on the right. GT denotes the ground-truth high-resolution observation.}
    \label{fig:sr_x2}
\end{figure}

\subsection{Spatial Generation Tasks}

\subsubsection{Super-Resolution}
\mbox{}\par
\textbf{Experimental setup.}
We use the AID split described in Section~\ref{sec:data}, comprising 8,000 training images and 2,000 test images. For each high-resolution target, the corresponding low-resolution observation is generated through bicubic downsampling at scale factors of $2\times$, $4\times$, and $8\times$. We report PSNR for pixel-level reconstruction fidelity and SSIM for structural similarity.

\rev{TerraWorld employs the same architecture and adaptation configuration across the evaluated super-resolution scales, with separate checkpoints independently trained for $2\times$, $4\times$, and $8\times$ reconstruction.}

\rev{The low-resolution reference is obtained by bicubic downsampling of the high-resolution target, preserving the scene footprint while changing the spatial sampling state. The normalized mapping $\Pi$ in Eq.~\eqref{eq:spatial_mapping} associates each target position with a local neighborhood on the reference feature grid. GLoR-Control uses global scene context to select relevant reference features within this neighborhood, providing spatially conditioned evidence for high-resolution reconstruction.} The model is optimized for 20,000 steps using an initial learning rate of $2\times10^{-5}$, which is reduced to $5\times10^{-7}$ following a cosine schedule.

\rev{The super-resolution evaluation distinguishes publicly released checkpoints from methods adapted using the AID training split. In addition to the original comparisons, we independently adapt EDSR and HSENet at each upscaling factor using the same AID training data as TerraWorld. Checkpoint sources and adaptation details are given in Appendix~\ref{app:super_resolution_impl}.}


\begin{figure}[t]
    \centering
    \includegraphics[width=0.98\columnwidth]{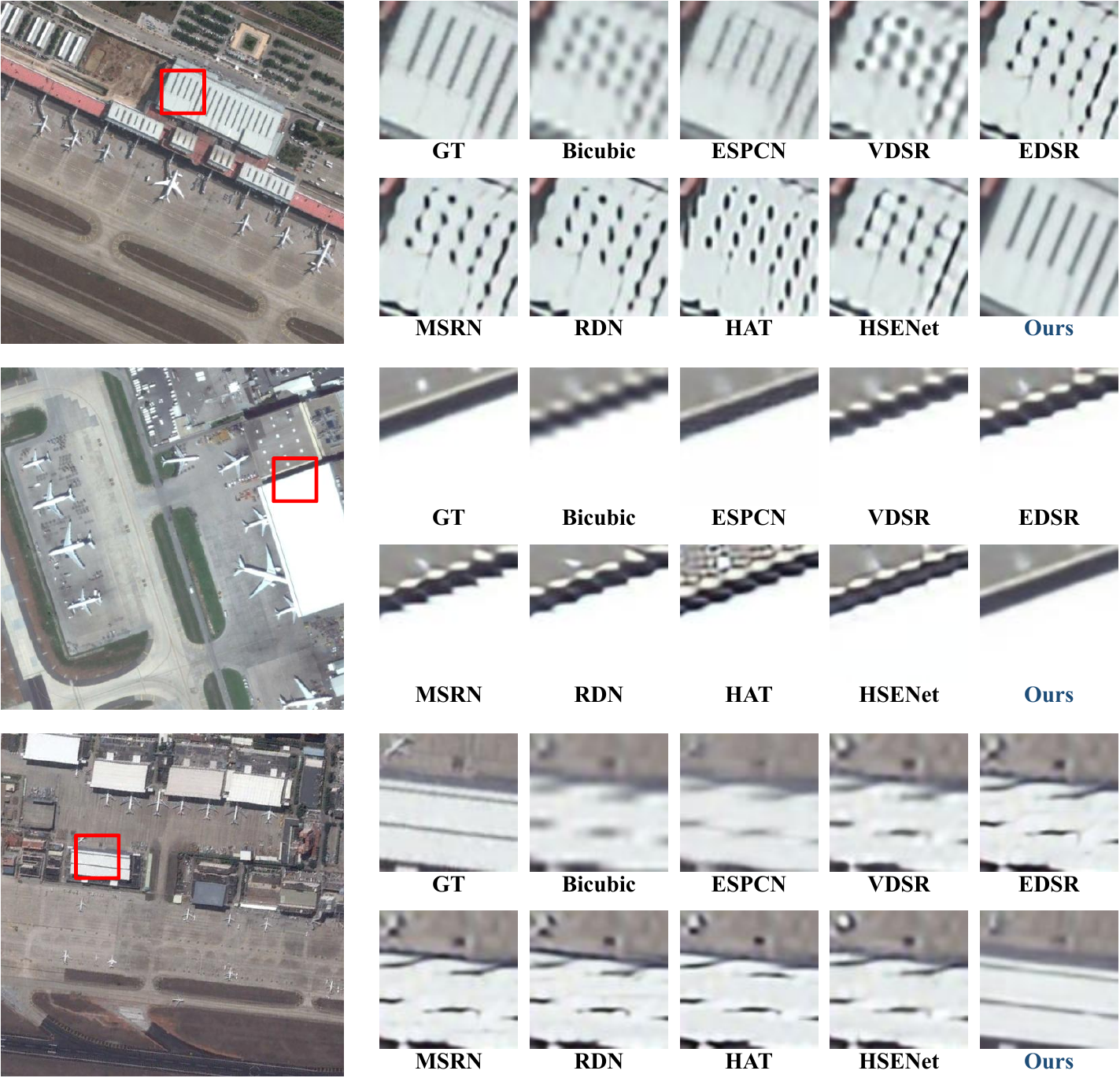}
    \caption{Qualitative comparison on AID at the $4\times$ scale factor. The left column shows the complete target images, where the red boxes indicate the regions enlarged on the right. GT denotes the ground-truth high-resolution observation.}
    \label{fig:sr_x4}
\end{figure}

\textbf{Comparison with existing methods.}
We compare \method{} with representative interpolation-based, convolutional,
Transformer-based, and remote-sensing-specific super-resolution methods,
including Bicubic, ESPCN~\cite{shi2016espcn}, VDSR~\cite{kim2016accurate},
EDSR~\cite{lim2017enhanced}, MSRN~\cite{li2018msrn},
RDN~\cite{zhang2018residual}, HAT~\cite{chen2023activating},
HSENet~\cite{lei2022hsenet}, and MSCT~\cite{yao2024single}.


\begin{table}[t]
\centering
\small
\caption{Effect of GLoR-Control on the AID super-resolution task. The best result at each scale factor is highlighted in bold.}
\label{tab:sr_glor_analysis}
\setlength{\tabcolsep}{6pt}
\renewcommand{\arraystretch}{1.05}
\begin{tabular*}{\columnwidth}{@{\extracolsep{\fill}}ccccc}
\toprule
&
\multicolumn{2}{c}{without GLoR-Control}
&
\multicolumn{2}{c}{with GLoR-Control} \\
\cmidrule(lr){2-3}
\cmidrule(lr){4-5}
Scale
& PSNR$\uparrow$
& SSIM$\uparrow$
& PSNR$\uparrow$
& SSIM$\uparrow$ \\
\midrule
$2\times$
& 35.2131
& 0.9266
& \best{35.2288}
& \best{0.9268} \\
$4\times$
& 29.4531
& 0.7943
& \best{29.4586}
& \best{0.7944} \\
$8\times$
& 27.0436
& 0.6672
& \best{27.0755}
& \best{0.6688} \\
\bottomrule
\end{tabular*}
\end{table}

Table~\ref{tab:sr_comparison} reports the quantitative results. At $2\times$, \method{} obtains a PSNR of 35.2288~dB and an SSIM of 0.9268, below several specialized super-resolution baselines.

At $4\times$, \method{} achieves the best PSNR and SSIM scores of 29.4586~dB and 0.7944. It improves upon MSCT by 0.0932~dB in PSNR and 0.0046 in SSIM. The advantage becomes substantially larger at $8\times$. \method{} obtains a PSNR of 27.0755~dB and an SSIM of 0.6688, exceeding the strongest competing results by 1.5005~dB and 0.0456, respectively.

\rev{\textbf{AID-adapted baselines.} Table~\ref{tab:sr-adaptation} reports the additional comparisons.}

\rev{At $8\times$, TerraWorld achieves 27.0755~dB PSNR and 0.6688 SSIM. The corresponding AID-adapted EDSR results are 25.6652~dB and 0.6216, while HSENet achieves 25.6438~dB and 0.6213. TerraWorld maintains a clear advantage over these adapted baselines under high-factor super-resolution.}

\rev{At $4\times$, TerraWorld also achieves higher PSNR and SSIM than both adapted baselines. At $2\times$, the adapted methods obtain better reconstruction scores, indicating scale-dependent differences in performance. These additional comparisons provide a more direct assessment of super-resolution quality under matched target-dataset adaptation. The higher SSIM indicates stronger average structural correspondence with the high-resolution target.}

\begin{table*}[!t]
\color{black}
\centering
\caption{\color{black}AID super-resolution comparison before and after adapting EDSR and HSENet on the same split as TerraWorld. ``Released'' denotes the original public checkpoint evaluation; ``AID adapted'' denotes adaptation on the target training split. PSNR is in dB; higher PSNR and SSIM are better.}
\label{tab:sr-adaptation}
\begingroup\fontsize{9}{11}\selectfont
\setlength{\tabcolsep}{5pt}
\begin{tabular*}{\textwidth}{@{\extracolsep{\fill}}l rr rr rr@{}}
\toprule
& \multicolumn{2}{c}{$2\times$} & \multicolumn{2}{c}{$4\times$} & \multicolumn{2}{c}{$8\times$}\\
\cmidrule(lr){2-3}\cmidrule(lr){4-5}\cmidrule(lr){6-7}
Method and protocol & PSNR & SSIM & PSNR & SSIM & PSNR & SSIM\\
\midrule
EDSR, released & 35.4436 & 0.9381 & 29.1931 & 0.7843 & 25.4589 & 0.6171\\
EDSR, AID adapted & 35.7157 & 0.9388 & 29.3608 & 0.7854 & 25.6652 & 0.6216\\
HSENet, released & 35.5395 & 0.9391 & 29.2593 & 0.7862 & 25.4851 & 0.6181\\
HSENet, AID adapted & 36.8962 & 0.9419 & 29.3310 & 0.7851 & 25.6438 & 0.6213\\
TerraWorld, AID adapted & 35.2288 & 0.9268 & 29.4586 & 0.7944 & 27.0755 & 0.6688\\
\bottomrule
\end{tabular*}
\endgroup
\end{table*}

Fig.~\ref{fig:sr_x2} and Fig.~\ref{fig:sr_x4} provide qualitative comparisons at the $2\times$ and $4\times$ scale factors. At $2\times$, the differences are mainly reflected in thin linear structures and local boundaries. \method{} preserves the parallel roof patterns and elongated runway structures while avoiding prominent ringing artifacts. The distinction becomes clearer at $4\times$, where Bicubic and several learned baselines either oversmooth the target structures or produce discontinuous and repetitive artifacts. In comparison, \method{} reconstructs more coherent linear patterns and cleaner object boundaries. The qualitative results are consistent with the increasing quantitative advantage observed under stronger spatial degradation.

\textbf{Component contribution analysis.}
We further isolate the contribution of GLoR-Control using the complete AID test set at each scale factor.

\rev{Table~\ref{tab:sr_glor_analysis} shows modest gains from GLoR-Control at all three scales. The largest gain occurs at $8\times$, with a PSNR improvement of 0.0319~dB and an SSIM improvement of 0.0016. The low-resolution input is obtained by bicubic downsampling of the high-resolution target, preserving spatial correspondence and much of the scene structure. }

\Needspace{5\baselineskip}
\subsubsection{Image Inpainting}
\mbox{}\par
\textbf{Experimental setup.}
We use the fMoW inpainting split described in Section~\ref{sec:data}, comprising 274,365 training images and 7,331 test images. Each input consists of a masked RGB observation and the corresponding binary mask, while the original unoccluded image serves as the reconstruction target. During training, masks are randomly sampled from four families. Irregular brush masks account for approximately 41.2\% of the samples. Rectangular or polygonal masks and smooth cloud masks each account for approximately 23.5\%, while stripe and scan-line masks account for the remaining 11.8\%. These mask families simulate free-form occlusion, compact missing regions, cloud-like obstruction, and sensor-related data loss.


For a fair comparison, all competing methods are trained or fine-tuned
using the same fMoW training images and evaluated with identical masked
observations, binary masks, and reconstruction targets. Detailed training
and optimization settings are provided in
Appendix~\ref{app:inpainting_impl}.

We use the same six metrics as temporal interpolation: FID, KID, LPIPS,
A-DISTS, TOPIQ-FR, and TOPIQ-PIPAL.

\begin{table*}[t]
\small
\caption{Quantitative comparison on the image inpainting task. The best and second-best results are highlighted in bold and underlined, respectively.}
\label{tab:inpainting_comparison}
\setlength{\tabcolsep}{4pt}
\renewcommand{\arraystretch}{1.05}
\begin{tabular*}{\textwidth}{@{\extracolsep{\fill}}lcccccc}
\toprule
Method
& FID$\downarrow$
& LPIPS$\downarrow$
& KID$\downarrow$
& A-DISTS$\downarrow$
& TOPIQ-FR$\uparrow$
& TOPIQ-PIPAL$\uparrow$ \\
\midrule
MAT~\cite{li2022mat}
& 17.2150
& 0.13764
& 0.010908
& 0.17385
& 0.4750
& 0.4446 \\
LGNet~\cite{quan2022image}
& 15.4974
& 0.12289
& 0.010804
& 0.14221
& 0.5460
& 0.4835 \\
SDXL Inpainting~\cite{podell2024sdxl}
& 27.9142
& 0.17471
& 0.018693
& 0.21171
& 0.4450
& 0.4556 \\
SD1.5 Inpainting~\cite{rombach2022high}
& \second{3.1959}
& \second{0.09255}
& \second{0.000228}
& 0.12961
& \second{0.5845}
& 0.5007 \\
BrushNet~\cite{ju2024brushnet}
& 8.7674
& 0.12522
& 0.001300
& 0.15947
& 0.5317
& 0.4747 \\
PixelHacker~\cite{xu2025pixelhacker}
& 3.8438
& 0.09621
& 0.000725
& \second{0.12688}
& 0.5794
& \second{0.5058} \\
\method{} (Ours)
& \best{2.7836}
& \best{0.08419}
& \best{0.000098}
& \best{0.11810}
& \best{0.6073}
& \best{0.5211} \\
\bottomrule
\end{tabular*}
\end{table*}

\begin{figure}[t]
    \centering
    \includegraphics[width=\columnwidth]{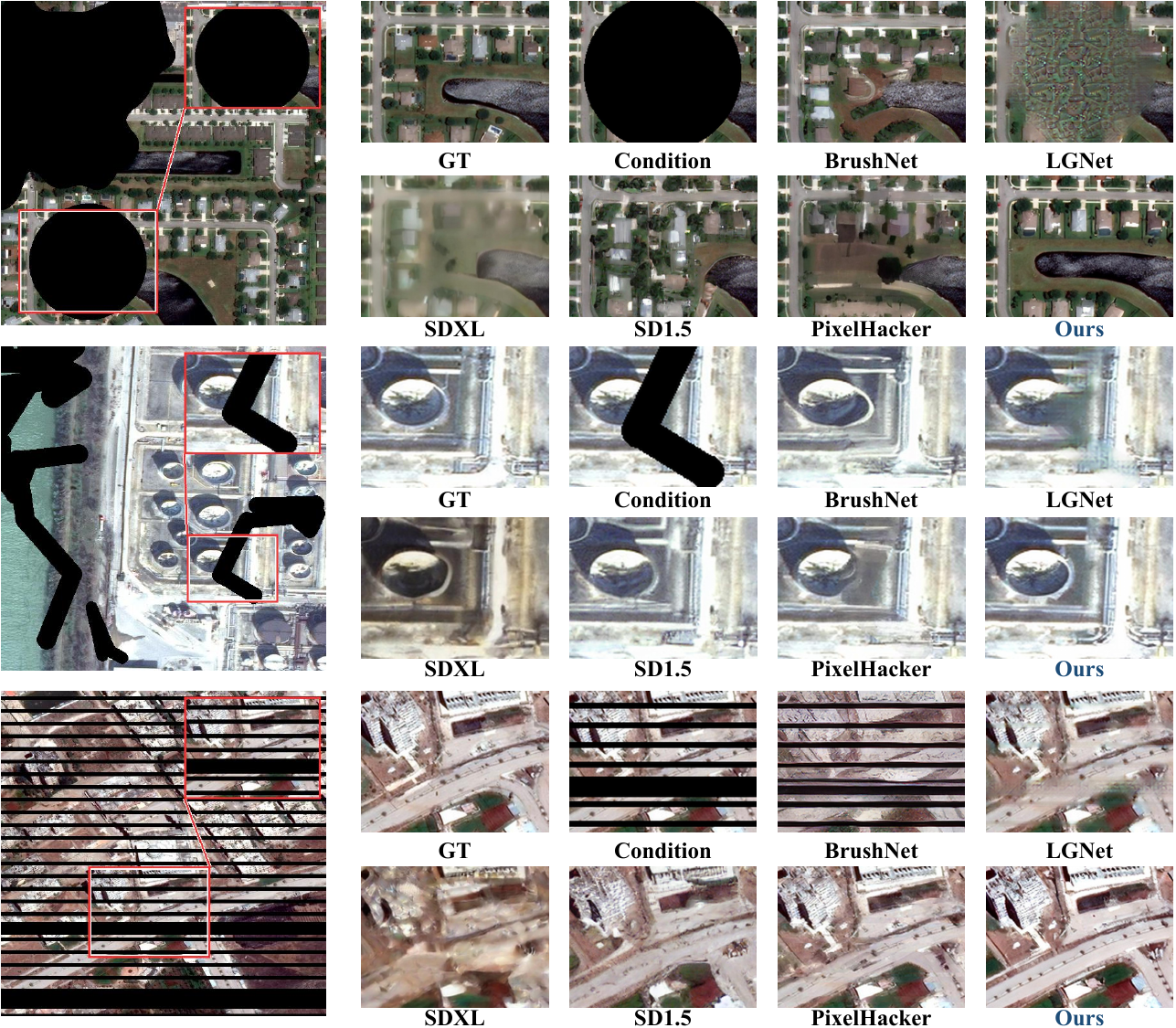}
    \caption{Qualitative comparison on the image inpainting task. The left column shows the complete masked observations, where the red boxes indicate the regions enlarged on the right. Black regions denote missing observations. GT and Condition denote the ground-truth image and masked input, respectively.}
    \label{fig:inpainting_comparison}
\end{figure}

\textbf{Comparison with existing methods.}
We compare \method{} with representative convolutional,
Transformer-based, and diffusion-based inpainting methods, including
LGNet~\cite{quan2022image}, MAT~\cite{li2022mat},
SD1.5 Inpainting~\cite{rombach2022high},
SDXL Inpainting~\cite{podell2024sdxl},
BrushNet~\cite{ju2024brushnet}, and
PixelHacker~\cite{xu2025pixelhacker}.

Table~\ref{tab:inpainting_comparison} reports the quantitative results. \method{} achieves the best performance across all six metrics. Compared with the strongest competing result for each metric, it reduces FID from 3.1959 to 2.7836 and KID from 0.000228 to 0.000098, corresponding to reductions of 12.90\% and 57.02\%, respectively. The lower FID and KID indicate that the completed observations more closely match the distributional statistics of real remote sensing imagery.

\method{} also reduces LPIPS from 0.09255 to 0.08419 and A-DISTS from 0.12688 to 0.11810. These improvements show that its predictions are more consistent with the target images in deep perceptual representations, local structures, and textural characteristics. TOPIQ-FR increases from 0.5845 to 0.6073, while TOPIQ-PIPAL increases from 0.5058 to 0.5211. The consistent improvements across distributional and full-reference metrics indicate that the method balances generative realism with structural fidelity to the target observation.

Compared with SD1.5 and SDXL Inpainting, \method{} obtains lower distributional and perceptual errors on the fMoW test set. This result is consistent with the benefits of remote sensing pretraining and observation conditioning observed in the component analysis.

Fig.~\ref{fig:inpainting_comparison} presents qualitative results under large free-form, compact, and stripe-like missing regions. BrushNet and LGNet recover portions of the global scene but introduce structural distortions or residual artifacts within the completed regions. SDXL often produces blurred content with weak geometric correspondence. SD1.5 and PixelHacker preserve more visible context but may alter object layouts or produce discontinuities near mask boundaries. In comparison, \method{} reconstructs more coherent residential patterns, circular industrial structures, roads, and building boundaries. It also removes stripe-like corruption more completely while maintaining continuity with the surrounding visible observations.

\textbf{Component contribution analysis.}
Table~\ref{tab:inpainting_ablation} analyzes the contribution of each component. The corresponding configurations are defined in Table~\ref{tab:component_configurations}.

\begin{table}[!t]
\footnotesize
\caption{Component contribution analysis on the image inpainting task. The component configurations are defined in Table~\ref{tab:component_configurations}. The best and second-best results are highlighted in bold and underlined, respectively.}
\label{tab:inpainting_ablation}
\setlength{\tabcolsep}{1.5pt}
\renewcommand{\arraystretch}{1.05}
\begin{tabular*}{\columnwidth}{@{\extracolsep{\fill}}ccccccc}
\toprule
Configuration
& FID$\downarrow$
& LPIPS$\downarrow$
& KID$\downarrow$
& A-DISTS$\downarrow$
& \shortstack{TOPIQ-\\FR$\uparrow$}
& \shortstack{TOPIQ-\\PIPAL$\uparrow$} \\
\midrule
(a)
& 3.0576
& 0.08572
& 0.0002578
& 0.1256
& 0.5899
& 0.5205 \\
(b)
& 3.0583
& 0.08535
& 0.0002326
& 0.1258
& 0.5888
& \second{0.5224} \\
(c)
& 2.9097
& 0.08585
& 0.0001508
& \second{0.1224}
& \second{0.5985}
& 0.5205 \\
(d)
& 2.9867
& 0.08484
& 0.0002519
& 0.1244
& 0.5933
& \best{0.5229} \\
(e)
& \second{2.8872}
& \best{0.08412}
& \second{0.0001193}
& 0.1228
& 0.5947
& 0.5218 \\
(f)
& 3.0313
& 0.08531
& 0.0001710
& 0.1251
& 0.5897
& 0.5212 \\
(g)
& \best{2.7836}
& \second{0.08419}
& \best{0.000098}
& \best{0.1181}
& \best{0.6073}
& 0.5211 \\
\bottomrule
\end{tabular*}
\end{table}

Configurations (a) and (b) yield similar overall performance. Incorporating GLoR-Control in configuration (c) reduces FID from 3.0583 to 2.9097 and improves KID, A-DISTS, and TOPIQ-FR. These gains demonstrate the value of retrieving local spatial evidence under global scene constraints for spatial completion.

OSTM in configuration (d) reduces LPIPS to 0.08484 and achieves the best TOPIQ-PIPAL score. Its combination with GLoR-Control in configuration (e) further reduces FID to 2.8872 and achieves the best LPIPS among all configurations. These results show that observation evidence retrieval and state-aware feature modulation provide complementary constraints for spatial completion.

RIRG alone produces only modest improvements over configuration (b). When combined with GLoR-Control and OSTM, the complete configuration achieves the best FID, KID, A-DISTS, and TOPIQ-FR scores, together with the second-best LPIPS. The improvements suggest that residual guidance is most effective after reliable scene evidence has been retrieved and aligned with the target observation state. Under this condition, RIRG can further emphasize boundaries and textures relevant to the missing regions during sampling.

\subsection{Cross-Modal Generation Tasks}
\subsubsection{SAR-to-Optical Generation}
\mbox{}\par

\textbf{Experimental setup.}
We use the QXS-SAROPT split described in Section~\ref{sec:data}, comprising 16,000 training pairs and 4,000 test pairs. 
\rev{Each sample pairs SAR and optical observations of the same geographic scene with approximate spatial alignment. GLoR-Control uses this correspondence to retrieve local reference features, while residual geometric differences may remain between the paired observations.} Given the SAR observation, the model generates an optical image of the same geographic scene. The substantial difference between microwave scattering and optical reflectance requires the model to preserve scene geometry while reconstructing plausible color and texture distributions.


For a fair comparison, all competing methods are trained using the same
QXS-SAROPT training pairs and evaluated on the identical test set.
Detailed training and inference settings are provided in
Appendix~\ref{app:sar_to_optical_impl}.

We evaluate the generated optical observations using PSNR, SSIM, FID,
KID, and MSE~\cite{heusel2017gans,binkowski2018demystifying}.


\textbf{Comparison with existing methods.}
We compare \method{} with representative adversarial and diffusion-based
translation methods, including Pix2Pix~\cite{isola2017image},
Pix2PixHD~\cite{wang2018pix2pixhd},
CycleGAN~\cite{zhu2017unpaired},
BicycleGAN~\cite{zhu2017bicyclegan},
NICE-GAN~\cite{chen2020nicegan},
MT-GAN~\cite{MT_GAN_Cloud},
Palette~\cite{saharia2022palette}, and
ControlNet~\cite{zhang2023controlnet}.

\begin{figure*}[t]
    \centering
    \includegraphics[width=\linewidth]{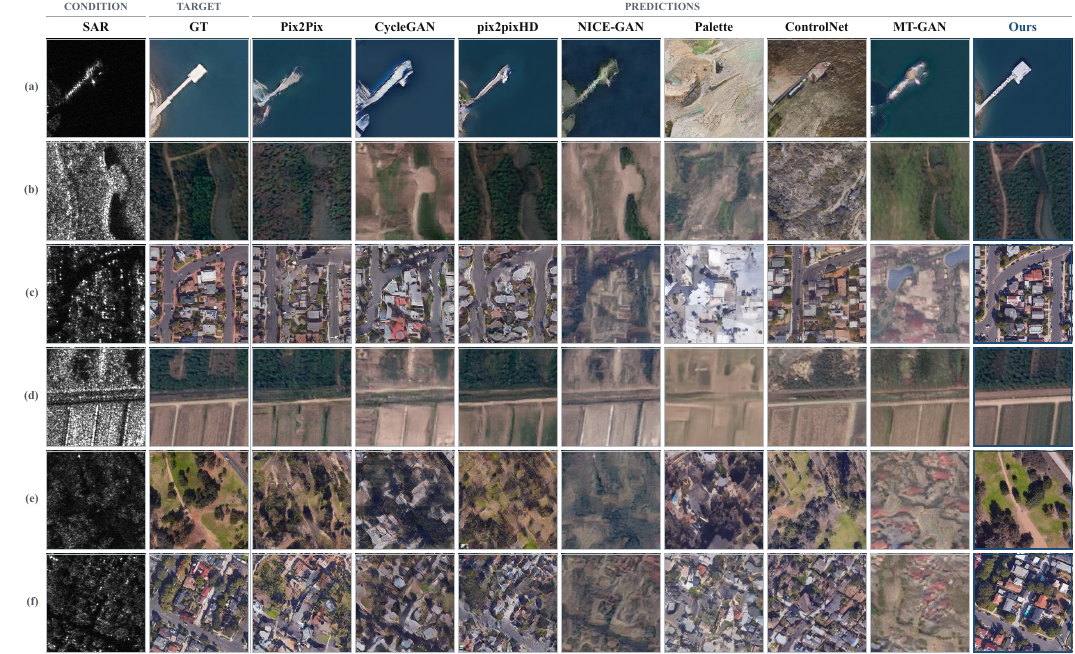}
    \caption{Qualitative comparison on the SAR-to-optical generation task. SAR denotes the conditioning observation, and GT denotes the \rev{approximately aligned optical target}. The remaining columns present the optical images generated by the competing methods and \method{}.}
    \label{fig:sar_to_optical}
\end{figure*}

\begin{table*}[t]
\small
\caption{Quantitative comparison on the QXS-SAROPT SAR-to-optical generation task. The best and second-best results are highlighted in bold and underlined, respectively.}
\label{tab:sar_comparison}
\setlength{\tabcolsep}{5pt}
\renewcommand{\arraystretch}{1.05}
\begin{tabular*}{\textwidth}{@{\extracolsep{\fill}}lccccc}
\toprule
Method
& PSNR$\uparrow$
& SSIM$\uparrow$
& FID$\downarrow$
& KID$\downarrow$
& MSE$\downarrow$ \\
\midrule
Pix2Pix~\cite{isola2017image}
& 13.1425
& \second{0.2774}
& 157.1067
& 0.0358
& 0.0622 \\
Pix2PixHD~\cite{wang2018pix2pixhd}
& 13.7559
& 0.2941
& 151.7747
& 0.1044
& 0.0421 \\
CycleGAN~\cite{zhu2017unpaired}
& 10.9494
& 0.2308
& 269.7602
& 0.2407
& 0.0804 \\
BicycleGAN~\cite{zhu2017bicyclegan}
& 12.9624
& 0.1687
& 253.3870
& 0.2585
& 0.0506 \\
NICE-GAN~\cite{chen2020nicegan}
& 10.9688
& 0.0879
& 293.5286
& 0.2961
& 0.0800 \\
MT-GAN~\cite{MT_GAN_Cloud}
& 13.4430
& 0.2682
& 107.7428
& \second{0.0228}
& \second{0.0453} \\
Palette~\cite{saharia2022palette}
& 10.2999
& 0.2546
& 91.8100
& 0.0537
& 0.0933 \\
ControlNet~\cite{zhang2023controlnet}
& \second{13.8321}
& 0.2742
& \second{72.5302}
& 0.0307
& 0.0593 \\
\method{} (Ours)
& \best{14.7600}
& \best{0.3356}
& \best{25.5500}
& \best{0.006485}
& \best{0.03981} \\
\bottomrule
\end{tabular*}
\end{table*}


Table~\ref{tab:sar_comparison} reports the quantitative results. \method{} achieves the best performance across all five metrics. It improves PSNR from 13.8321 to 14.7600~dB and SSIM from 0.2774 to 0.3356 relative to the strongest competing result for each metric. The corresponding improvements indicate more accurate reconstruction of the spatial structures shared by the SAR and optical observations.

The distributional advantage is more substantial. \method{} reduces FID from 72.5302 to 25.5500 and KID from 0.0228 to 0.006485, corresponding to reductions of 64.77\% and 71.56\%, respectively. It also obtains the lowest MSE of 0.03981. These results indicate that the improvement in optical realism is achieved while retaining stronger correspondence with the registered target image.

Fig.~\ref{fig:sar_to_optical} presents representative qualitative results. Adversarial translation methods frequently exhibit unstable colors, distorted local structures, or oversmoothed textures. Palette and ControlNet improve the overall plausibility of the optical appearance but may alter field boundaries, roads, or building layouts inherited from the SAR observation. MT-GAN produces more consistent scene content but still exhibits local color and texture deviations. In comparison, \method{} more reliably preserves the arrangement of buildings, roads, vegetation boundaries, and cultivated fields while producing a more coherent optical appearance.

\rev{Additional examples illustrating approximate spatial correspondence in the SAR-to-optical task are provided in Fig.~\ref{fig:sar-registration} (Appendix~\ref{app:registration}).}

\textbf{Component contribution analysis.}
Table~\ref{tab:sar_ablation} reports the component analysis for SAR-to-optical generation. Continual pretraining improves PSNR from 13.6800 to 14.3000 and SSIM from 0.25980 to 0.33027, while reducing FID from 40.3500 to 27.4403. These improvements confirm that the remote sensing generative prior provides a more suitable initialization for reconstructing optical observations from SAR inputs.

Introducing GLoR-Control further improves structural preservation and produces the highest SSIM of 0.33613. RIRG substantially improves distributional quality, reducing FID and KID to 25.5600 and 0.006497, respectively. When all components are combined, the complete configuration achieves the best PSNR, LPIPS, FID, KID, and MSE, together with the second-best SSIM.

\begin{table}[!t]
\footnotesize
\caption{Component contribution analysis for SAR-to-optical generation. The component configurations are provided in Table~\ref{tab:component_configurations}. The best and second-best results are highlighted in bold and underlined, respectively.}
\label{tab:sar_ablation}
\setlength{\tabcolsep}{1.5pt}
\renewcommand{\arraystretch}{1.05}
\begin{tabular*}{\columnwidth}{@{\extracolsep{\fill}}ccccccc}
\toprule
Configuration
& PSNR$\uparrow$
& SSIM$\uparrow$
& LPIPS$\downarrow$
& FID$\downarrow$
& KID$\downarrow$
& MSE$\downarrow$ \\
\midrule
(a)
& 13.6800
& 0.25980
& 0.54390
& 40.3500
& 0.018257
& 0.04922 \\
(b)
& 14.3000
& 0.33027
& 0.49689
& 27.4403
& 0.009004
& 0.04439 \\
(c)
& 14.5100
& \best{0.33613}
& \second{0.48355}
& 26.7651
& 0.008167
& 0.04322 \\
(f)
& \second{14.5500}
& 0.33050
& 0.48890
& \second{25.5600}
& \second{0.006497}
& \second{0.04213} \\

(g)
& \best{14.7600}
& \second{0.33560}
& \best{0.47000}
& \best{25.5500}
& \best{0.006485}
& \best{0.03981} \\
\bottomrule
\end{tabular*}
\end{table}

\subsubsection{NIR-to-Optical Generation}
\mbox{}\par
\textbf{Experimental setup.}
We use the WHU-OPT-SAR split described in Section~\ref{sec:data}, comprising 6,300 training pairs and 700 test pairs. Each sample contains a near-infrared observation and its geometrically registered optical counterpart. Given the NIR observation, the model generates an optical image of the same geographic scene. Since similar NIR responses may correspond to different visible-spectrum colors, the task requires the model to preserve the spatial structures of the source observation while reconstructing plausible optical colors and textures.

For a fair comparison, all competing methods are trained or fine-tuned
using the same 6,300 training pairs and evaluated on the identical test
set. Detailed training and inference settings are provided in
Appendix~\ref{app:nir_to_optical_impl}.

We evaluate the generated optical observations using PSNR, SSIM, LPIPS,
FID, and MSE~\cite{zhang2018unreasonable,heusel2017gans}.

\textbf{Comparison with existing methods.}
We compare \method{} with representative adversarial, diffusion-based,
and bridge-based cross-modal translation methods, including
Pix2Pix~\cite{isola2017image},
Pix2PixHD~\cite{wang2018pix2pixhd},
CycleGAN~\cite{zhu2017unpaired},
BBDM~\cite{li2023bbdm},
LBM~\cite{reichlin2025lbm},
DBIM~\cite{li2025dbim},
ControlNet~\cite{zhang2023controlnet}, and
ColorMamba~\cite{DBLP:conf/acml/ZhaiJ0K24}.

\begin{figure*}[t]
    \centering
    \includegraphics[width=\linewidth]{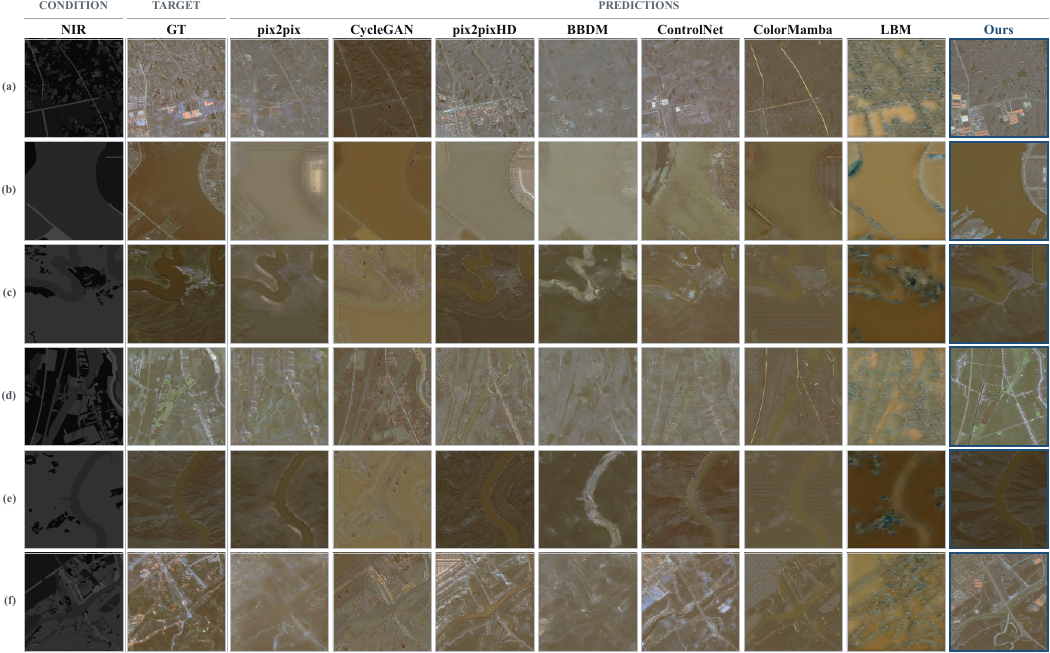}
    \caption{Qualitative comparison on the NIR-to-optical generation task. NIR denotes the conditioning observation, and GT denotes the registered optical target. The remaining columns present the optical images generated by the competing methods and \method{}.}
    \label{fig:nir_to_optical}
\end{figure*}

\begin{table*}[t]
\small
\caption{Quantitative comparison on the WHU-OPT-SAR NIR-to-optical generation task. The best and second-best results are highlighted in bold and underlined, respectively.}
\label{tab:nir_comparison}
\setlength{\tabcolsep}{5pt}
\renewcommand{\arraystretch}{1.05}
\begin{tabular*}{\textwidth}{@{\extracolsep{\fill}}lccccc}
\toprule
Method
& PSNR$\uparrow$
& SSIM$\uparrow$
& LPIPS$\downarrow$
& FID$\downarrow$
& MSE$\downarrow$ \\
\midrule
Pix2Pix~\cite{isola2017image}
& \best{22.8415}
& 0.4226
& 0.4833
& 138.10
& \best{0.005198} \\
Pix2PixHD~\cite{wang2018pix2pixhd}
& \second{22.8245}
& 0.4314
& \second{0.4735}
& 120.11
& \second{0.005219} \\
CycleGAN~\cite{zhu2017unpaired}
& 15.0832
& 0.3771
& 0.6120
& 169.03
& 0.031023 \\
BBDM~\cite{li2023bbdm}
& 15.1120
& 0.4606
& 0.7580
& 300.48
& 0.030818 \\
ControlNet~\cite{zhang2023controlnet}
& 19.5323
& 0.3494
& 0.5289
& \second{76.37}
& 0.011137 \\
LBM~\cite{reichlin2025lbm}
& 21.6257
& 0.4592
& 0.6967
& 271.55
& 0.007877 \\
DBIM~\cite{li2025dbim}
& 17.3708
& \second{0.4776}
& 0.6903
& 243.71
& 0.018320 \\
ColorMamba~\cite{DBLP:conf/acml/ZhaiJ0K24}
& 20.2292
& 0.4474
& 0.5112
& 199.57
& 0.009486 \\
\method{} (Ours)
& 22.3200
& \best{0.4868}
& \best{0.4615}
& \best{66.30}
& 0.007074 \\
\bottomrule
\end{tabular*}
\end{table*}

Table~\ref{tab:nir_comparison} reports the quantitative results. \method{} achieves the best SSIM, LPIPS, and FID scores of 0.4868, 0.4615, and 66.30, respectively. Compared with the strongest competing result for each metric, it improves SSIM from 0.4776 to 0.4868 and reduces LPIPS from 0.4735 to 0.4615. These improvements indicate stronger preservation of geographic structures and greater perceptual similarity to the registered optical target.

The FID of \method{} is 13.19\% lower than that of ControlNet, which obtains the second-best score of 76.37. This result indicates that the generated images more closely match the distribution of real optical observations. Pix2Pix and Pix2PixHD retain an advantage in PSNR and MSE, reflecting the tendency of reconstruction-oriented adversarial objectives to favor conservative pixel-level predictions. In contrast, \method{} provides a more favorable balance between structural correspondence, perceptual similarity, and optical distribution realism.

Fig.~\ref{fig:nir_to_optical} presents representative qualitative results. Pix2Pix, CycleGAN, and Pix2PixHD generally preserve the coarse scene layout but may produce muted colors or locally inconsistent textures. BBDM and LBM exhibit more noticeable color shifts and loss of fine geographic structures. ControlNet improves the overall visual plausibility but may weaken roads, field boundaries, or shoreline geometry. ColorMamba produces more explicit color variations, although local radiometric artifacts remain visible in some regions. In comparison, \method{} maintains clearer spatial layouts while generating more coherent optical colors and textures across urban, agricultural, coastal, and natural scenes.

\textbf{Component contribution analysis.}
Table~\ref{tab:nir_ablation} presents the component analysis for NIR-to-optical generation. Continual pretraining improves PSNR and SSIM while reducing FID from 101.84 to 95.76, indicating that the EO-specific prior facilitates the reconstruction of optical appearance. GLoR-Control produces a more substantial improvement by increasing SSIM to 0.4790 and reducing FID to 75.67. This result shows that stable spatial evidence in the NIR observation can effectively constrain the geometry of the generated optical image.

RIRG further improves LPIPS and SSIM relative to the pretrained baseline, showing that selective reference enhancement benefits perceptual and structural recovery. When all components are combined, the complete model achieves the best result on every metric. It improves PSNR to 22.3200 and SSIM to 0.4868, while reducing LPIPS, FID, KID, and MSE to 0.4615, 66.30, 0.01253, and 0.007074, respectively. 

\begin{table}[!t]
\footnotesize
\caption{Component contribution analysis for NIR-to-optical generation. The component configurations are provided in Table~\ref{tab:component_configurations}. The best and second-best results are highlighted in bold and underlined, respectively.}
\label{tab:nir_ablation}
\setlength{\tabcolsep}{1.5pt}
\renewcommand{\arraystretch}{1.05}
\begin{tabular*}{\columnwidth}{@{\extracolsep{\fill}}ccccccc}
\toprule
Configuration
& PSNR$\uparrow$
& SSIM$\uparrow$
& LPIPS$\downarrow$
& FID$\downarrow$
& KID$\downarrow$
& MSE$\downarrow$ \\
\midrule
(a)
& 20.8309
& 0.4432
& 0.4902
& 101.84
& 0.04178
& 0.009574 \\
(b)
& 21.5114
& 0.4590
& 0.4960
& 95.76
& 0.03817
& 0.009037 \\
(c)
& 21.8292
& 0.4790
& 0.4741
& \second{75.67}
& \second{0.02114}
& \second{0.007596} \\
(f)
& \second{21.8461}
& \second{0.4823}
& \second{0.4716}
& 88.08
& 0.02527
& 0.007703 \\
(g)
& \best{22.3200}
& \best{0.4868}
& \best{0.4615}
& \best{66.30}
& \best{0.01253}
& \best{0.007074} \\
\bottomrule
\end{tabular*}
\end{table}

\Needspace{7\baselineskip}
\section{\rev{Limitations and Future Directions}}
\rev{All main evaluations use independent task adaptation from the same EO-pretrained initialization, with separate checkpoints for the three SR scales. Joint adaptation performs worse in the evaluated three-task setting with matched cumulative sample exposure per task, and a single checkpoint for all six tasks has not been established.}

\rev{The observation state covers the attributes specified by the evaluated tasks and omits several acquisition factors. Conditional flow matching does not enforce physical disentanglement, and the information map in RIRG is a heuristic weight. Noise responses and incorrect generated details may remain. Local retrieval assumes approximate reference--target correspondence; it does not register independently located images or guarantee invariance to displacement.}

\rev{Separate interpolation and extrapolation results do not characterize reliability at arbitrary dates. Temporal distance and the span between reference acquisitions have not been evaluated independently. The SR comparisons also depend on adaptation protocol and scale, with only two additionally AID-adapted baselines evaluated under the matched adaptation protocol. Severe downsampling leaves fine structures ambiguous, and average fidelity metrics do not establish exact recovery of individual objects.}

\rev{Broader sensor coverage and longer observation sequences would permit a stronger assessment of generalization. Uncertainty estimation could distinguish well-constrained regions from those dominated by the generative prior. Sensor-formation constraints and downstream EO evaluations would provide complementary evidence beyond reconstruction and perceptual scores.}

\section{Conclusion}
\label{sec:conclusion}

This work presented \method{}, an observation-state-driven generative foundation model for sparse-to-continuous Earth observation. \method{} formulates temporal completion, spatial information recovery, and cross-modal synthesis as target observation estimation constrained by real reference imagery. Two-stage continual pretraining on 3,002,337 optical, SAR, and NIR image--text samples establishes an Earth-observation-specific generative prior, while six conditional datasets comprising 698,582 paired and triplet instances support observation transition modeling. \rev{GLoR-Control retrieves scene evidence under global context. OSTM adjusts reference interactions using the target observation state. RIRG spatially weights bounded reference-sensitive prediction differences during sampling.}

\rev{Experiments on six tasks demonstrate the applicability of the shared formulation with independent adaptation. TerraWorld reduces FID by 49.38\% on fMoW temporal generation and by 64.77\% on SAR-to-optical generation relative to the strongest evaluated competing scores. At $8\times$ SR, its PSNR exceeds the two additionally AID-adapted baselines by more than 1.4~dB, while both outperform it at $2\times$. Together, these results demonstrate the applicability of a common observation-state formulation and backbone design across diverse EO generation tasks through task-specific adaptation.}

\section*{\rev{Code and Model Availability}}

\rev{The implementation of TerraWorld is publicly available at
\url{https://github.com/lisheyu972/terraworld}.
The EO-pretrained weights and selected task-adaptation
LoRA weights will be released through the same repository
upon publication, together with the corresponding
configurations and dataset preparation instructions.}

\section*{Acknowledgments}
This work was supported by the National Natural Science Foundation of China under Grant 62425115.

\appendices
\section{Implementation Details of Comparison Methods}
\label{app:baseline_details}

\subsection{Temporal Interpolation}
\label{app:temporal_interpolation_impl}

All competing methods are trained or fine-tuned using the same fMoW
training split as \method{} and evaluated with identical conditioning
observations, target images, and test partitions.

RIFE~\cite{huang2022real}, AMT~\cite{li2023amt}, and
EMA-VFI~\cite{zhang2023extracting} are initialized from their officially
released pretrained weights and optimized using their original objectives.
DiffusionSat~\cite{khanna2024diffusionsat} retains its pretrained
generative backbone, while its ControlNet branch is optimized on the
fMoW training split. MCVD~\cite{voleti2022mcvd} is trained from scratch
because no official checkpoint is available for the present setting.
For each method, the batch size is adjusted according to the memory
requirements of the corresponding architecture, while the optimization
schedule follows its official implementation. Training is continued until
the validation performance converges.

\subsection{Seasonal Translation}
\label{app:seasonal_translation_impl}

All competing methods are trained or fine-tuned using the same seasonal
training pairs and evaluated on the identical test set. Where applicable,
the models are optimized for 30,000 steps using AdamW with a global batch
size of 64 and an initial learning rate of $2\times10^{-5}$.
Pix2PixHD~\cite{wang2018pix2pixhd} retains its original adversarial
objective and follows its recommended optimization protocol.

\subsection{Super-Resolution}
\label{app:super_resolution_impl}

For methods with compatible public checkpoints, we directly evaluate
the released models on the same AID test images without additional
fine-tuning. EDSR~\cite{lim2017enhanced}, MSRN~\cite{li2018msrn},
and RDN~\cite{zhang2018residual} use their DIV2K-pretrained weights.
VDSR~\cite{kim2016accurate} uses the TB291-pretrained model,
HSENet~\cite{lei2022hsenet} uses the checkpoint trained on UCMerced,
and ESPCN~\cite{shi2016espcn} uses its official TensorFlow checkpoint.
HAT~\cite{chen2023activating} is evaluated using its officially released
pretrained model. All learned baselines perform deterministic inference
on individual RGB images with a batch size of one and FP32 precision,
while Bicubic contains no learnable parameters. MSCT results are taken
from the corresponding AID benchmark study~\cite{yao2024single}.
Table~\ref{tab:sr_comparison} reports the original comparison; \rev{Table~\ref{tab:sr-adaptation} separately reports the released-checkpoint and AID-adapted results for EDSR and HSENet.}

\rev{For the additional AID-adapted comparison in Table~\ref{tab:sr-adaptation}, EDSR and HSENet each use a separate model for every scale and 20,000 updates per model. Both use an L1 loss with Adam and a cosine learning-rate schedule from $10^{-4}$ to $10^{-6}$. Augmentation consists of random horizontal and vertical flips with rotations by multiples of $90^{\circ}$. EDSR uses batch size 16 at $2\times$ and $4\times$, and 64 at $8\times$. HSENet uses batch size 2 at the lower scales and 8 at $8\times$. These comparisons match the adaptation split, while pretraining and optimization still differ from TerraWorld.}

\subsection{Image Inpainting}
\label{app:inpainting_impl}

All competing methods are retrained or fine-tuned using the same fMoW
training images and evaluated with identical masked observations, binary
masks, and reconstruction targets. During baseline training, horizontal
and vertical flips are independently applied with a probability of 0.5.
For methods that accept textual and image conditions, the corresponding
conditions are randomly dropped with probabilities of 0.10 and 0.05,
respectively.

Where compatible with the original model formulation, the competing
methods are optimized for 30,000 steps using bf16 mixed precision and
a global batch size of 32. We use AdamW with a constant learning rate
of $1\times10^{-4}$, momentum parameters of $(0.9,0.999)$, a weight
decay of $1\times10^{-4}$, and an epsilon of $10^{-8}$. The gradient
norm is clipped at 1.0. Methods whose original formulations rely on
adversarial learning retain their corresponding adversarial objectives
and architecture-specific optimization procedures.

\subsection{SAR-to-Optical Generation}
\label{app:sar_to_optical_impl}

All competing methods are trained on NVIDIA A100 GPUs using the same
QXS-SAROPT training pairs and evaluated on the identical test set.

The adversarial baselines, including Pix2Pix~\cite{isola2017image},
CycleGAN~\cite{zhu2017unpaired},
Pix2PixHD~\cite{wang2018pix2pixhd},
BicycleGAN~\cite{zhu2017bicyclegan},
NICE-GAN~\cite{chen2020nicegan}, and
MT-GAN~\cite{MT_GAN_Cloud}, use Adam with momentum parameters of
$(0.5,0.999)$ and an initial learning rate of $2\times10^{-4}$.
Their reconstruction, cycle-consistency, identity, feature-matching,
and latent-regularization objectives follow the corresponding official
implementations.

Palette~\cite{saharia2022palette} uses AdamW with an initial learning
rate of $1\times10^{-4}$ and a 1,000-step forward diffusion process.
It is trained using the noise-prediction objective and sampled with
20 reverse steps.

ControlNet~\cite{zhang2023controlnet} is initialized from Stable
Diffusion 1.5. Its VAE, text encoder, and base U-Net remain frozen,
while the ControlNet branch is optimized using AdamW with an initial
learning rate of $1\times10^{-4}$. Inference is performed using
20 DDIM steps.

\subsection{NIR-to-Optical Generation}
\label{app:nir_to_optical_impl}

All competing methods are trained or fine-tuned using the same
6,300 WHU-OPT-SAR training pairs and evaluated on the identical test
set. We follow the official implementations and recommended training
objectives of each method. Publicly available pretrained components are
retained where applicable, while the remaining parameters are optimized
on the WHU-OPT-SAR training split.

The diffusion- and bridge-based methods preserve their original
pixel-space or latent-space formulations and corresponding sampling
schedules. No test-time adaptation is performed.

\section{\rev{Supplementary Experiments}}
\label{app:supplementary}
\label{sec:additional-analyses}

\begin{figure*}[!t]
\color{black}
\centering
\includegraphics[width=0.88\textwidth]{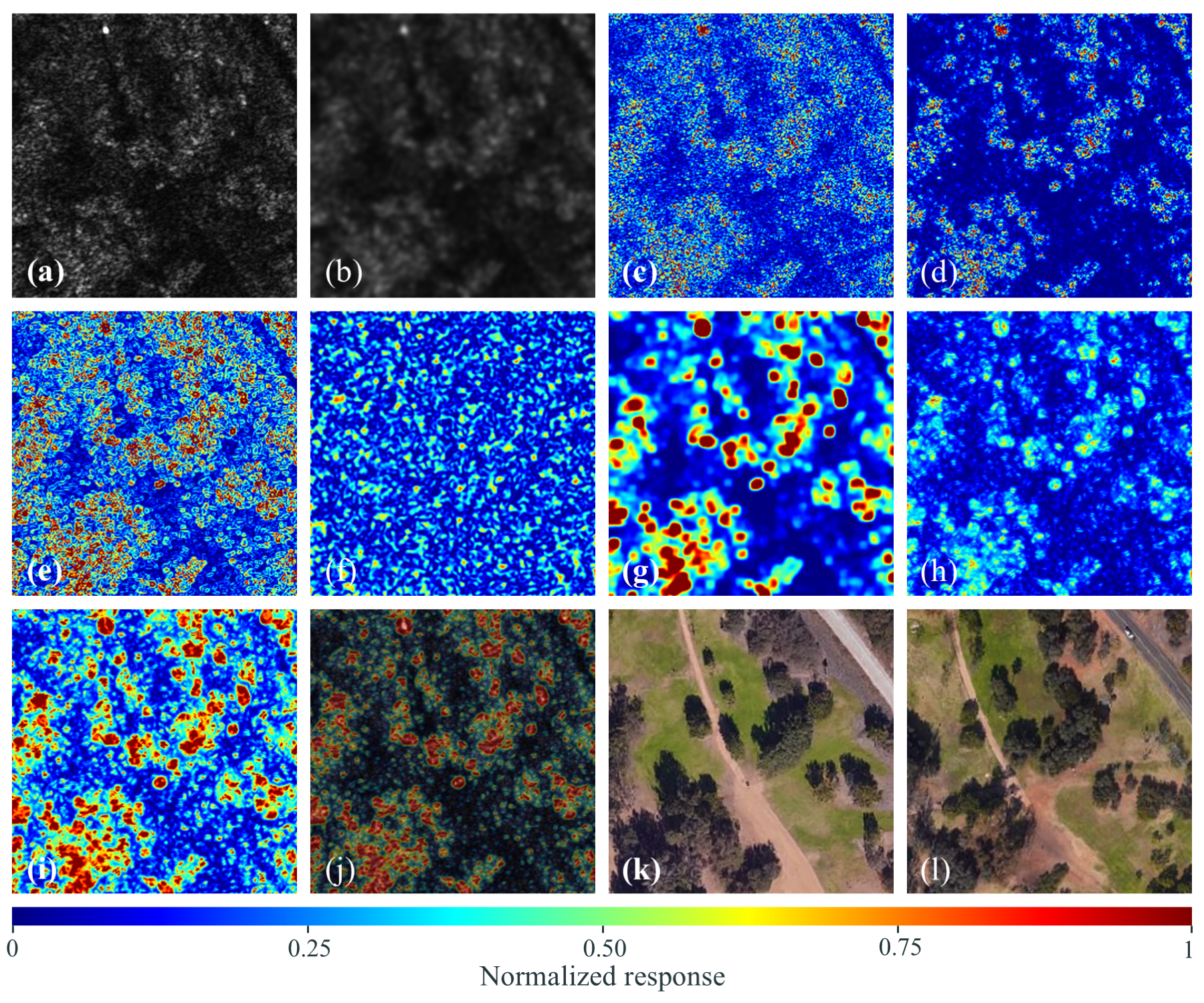}
\caption{\color{black}Reference weakening and spatial weighting in RIRG for a SAR example. (a) SAR reference; (b) Gaussian-blurred reference; (c) normalized image-domain difference between (a) and (b); (d) spatially weighted image-domain difference; (e) normalized gradient magnitude $G$; (f) structure coherence $C$; (g) local variance $V$; (h) raw spatial map $S_{\mathrm{raw}}$; (i) normalized and clipped map $S$; (j) map overlaid on the SAR reference; (k) generated optical image; (l) optical target. Panels (c) and (d) illustrate image-domain responses, not the model-prediction residual used in sampling. The spatial map is a heuristic weighting map, not a calibrated geographic-confidence estimate.}
\label{fig:rirg-mechanism}
\end{figure*}

\subsection{\rev{Joint Multi-task Adaptation}}
\label{app:joint}

\rev{We investigate shared-backbone optimization through a three-task joint adaptation experiment involving seasonal translation and cross-modal generation from SAR and NIR observations. The tasks share backbone parameters while retaining separate task-specific branches. Cumulative sample exposure is matched for each task between joint and independent adaptation.}

\rev{Independent adaptation achieves better performance across all reported metrics. For SAR-to-optical generation, joint adaptation reduces PSNR from 14.76 to 13.80~dB, while NIR-to-optical PSNR decreases from 22.32 to 19.20~dB. Seasonal-translation FID increases from 29.7877 to 32.232.}

\rev{These results reveal the optimization challenges associated with sharing backbone parameters across heterogeneous observation transitions. For the evaluated configuration, independent task adaptation provides more favorable performance while retaining the common EO-pretrained initialization and observation-state conditioning framework. Table~\ref{tab:joint-modal} reports the results for all three tasks.}

\begin{table}[!htbp]
\color{black}\centering
\caption{\color{black}Independent versus joint adaptation with cumulative sample exposure matched for each task.}
\label{tab:joint-modal}
\label{tab:joint-seasonal}
\begingroup\fontsize{8}{9.5}\selectfont
\setlength{\tabcolsep}{1.5pt}
\renewcommand{\arraystretch}{1.04}
\begin{tabular*}{\columnwidth}{@{\extracolsep{\fill}}l r r r r r r@{}}
\toprule
\multicolumn{7}{c}{SAR-to-optical generation}\\
Adaptation & PSNR \up & SSIM \up & LPIPS \dn & FID \dn & KID \dn & MSE \dn\\
\midrule
Independent & 14.76 & 0.3356 & 0.4700 & 25.55 & 0.006485 & 0.03981\\
Joint & 13.80 & 0.3151 & 0.5042 & 27.31 & 0.007850 & 0.05033\\
\bottomrule
\end{tabular*}
\par\vspace{0.35em}
\begin{tabular*}{\columnwidth}{@{\extracolsep{\fill}}l r r r r r r@{}}
\toprule
\multicolumn{7}{c}{NIR-to-optical generation}\\
Adaptation & PSNR \up & SSIM \up & LPIPS \dn & FID \dn & KID \dn & MSE \dn\\
\midrule
Independent & 22.32 & 0.4868 & 0.4615 & 66.30 & 0.012530 & 0.007074\\
Joint & 19.20 & 0.3382 & 0.5994 & 102.79 & 0.040880 & 0.013230\\
\bottomrule
\end{tabular*}
\par\vspace{0.35em}
\begin{tabular*}{\columnwidth}{@{\extracolsep{\fill}}l r r r r r r@{}}
\toprule
Adaptation & FID \dn & LPIPS \dn & KID \dn & A-DISTS \dn & \shortstack{TOPIQ-\\FR \up} & \shortstack{TOPIQ-\\PIPAL \up}\\
\midrule
Independent & 29.7877 & 0.2983 & 0.003441 & 0.3501 & 0.4448 & 0.3807\\
Joint & 32.232 & 0.3312 & 0.006620 & 0.3647 & 0.4129 & 0.3580\\
\bottomrule
\end{tabular*}
\endgroup
\end{table}

\subsection{\rev{Pretraining Modality Schedule}}
\label{app:pretraining-order}

\rev{TerraWorld adopts an optical-first pretraining strategy, using the larger optical corpus in Stage~I to establish an EO scene prior before incorporating SAR and NIR observations in Stage~II. To evaluate this design, we compare it with an alternative schedule, denoted NEW, that introduces SAR and NIR from Stage~I. Cumulative sample exposure is matched for each modality.}

\rev{The original schedule achieves better results across all six metrics on temporal generation and seasonal translation. It also performs better on the evaluated inpainting and NIR-to-optical metrics. For SAR-to-optical generation, NEW reduces FID from 25.55 to 23.06, while PSNR decreases from 14.76 to 14.14~dB. This trade-off reflects differences between distributional generation quality and correspondence to paired targets.}

\rev{The comparison supports the optical-first schedule as an effective pretraining strategy for the evaluated EO generation tasks. Table~\ref{tab:order-optical} reports all evaluated tasks.}

\begin{table}[!htbp]
\color{black}\centering
\caption{\color{black}Pretraining schedules with matched per-modality exposure. NEW introduces SAR/NIR from Stage~I; Original uses optical-first pretraining. Best scores within each task are bold.}
\label{tab:order-optical}
\label{tab:order-modal}
\begingroup\fontsize{8}{9.5}\selectfont
\setlength{\tabcolsep}{1.5pt}
\renewcommand{\arraystretch}{1.04}
\begin{tabular*}{\columnwidth}{@{\extracolsep{\fill}}l r r r r r r@{}}
\toprule
\multicolumn{7}{c}{fMoW temporal generation}\\
Configuration & FID \dn & LPIPS \dn & KID \dn & A-DISTS \dn & \shortstack{TOPIQ-\\FR \up} & \shortstack{TOPIQ-\\PIPAL \up}\\
\midrule
Original & \textbf{32.2943} & \textbf{0.3824} & \textbf{0.004811} & \textbf{0.3674} & \textbf{0.3270} & \textbf{0.3119}\\
NEW & 37.8366 & 0.4411 & 0.007382 & 0.3934 & 0.3007 & 0.2682\\
\bottomrule
\end{tabular*}
\par\vspace{0.35em}
\begin{tabular*}{\columnwidth}{@{\extracolsep{\fill}}l r r r r r r@{}}
\toprule
\multicolumn{7}{c}{Seasonal translation}\\
Configuration & FID \dn & LPIPS \dn & KID \dn & A-DISTS \dn & \shortstack{TOPIQ-\\FR \up} & \shortstack{TOPIQ-\\PIPAL \up}\\
\midrule
Original & \textbf{29.7877} & \textbf{0.2983} & \textbf{0.003441} & \textbf{0.3501} & \textbf{0.4448} & \textbf{0.3807}\\
NEW & 32.6283 & 0.3216 & 0.007304 & 0.3611 & 0.4172 & 0.3609\\
\bottomrule
\end{tabular*}
\par\vspace{0.35em}
\begin{tabular*}{\columnwidth}{@{\extracolsep{\fill}}l r r r r r r@{}}
\toprule
\multicolumn{7}{c}{fMoW image inpainting}\\
Configuration & FID \dn & LPIPS \dn & KID \dn & A-DISTS \dn & \shortstack{TOPIQ-\\FR \up} & \shortstack{TOPIQ-\\PIPAL \up}\\
\midrule
Original & \textbf{2.7836} & \textbf{0.08419} & \textbf{0.00009833} & \textbf{0.1181} & \textbf{0.6073} & \textbf{0.5211}\\
NEW & 2.8530 & 0.08546 & 0.00011910 & 0.1232 & 0.6004 & 0.5207\\
\bottomrule
\end{tabular*}
\par\vspace{0.35em}
\begin{tabular*}{\columnwidth}{@{\extracolsep{\fill}}l r r r r r r@{}}
\toprule
\multicolumn{7}{c}{SAR-to-optical generation}\\
Configuration & PSNR \up & SSIM \up & LPIPS \dn & FID \dn & KID \dn & MSE \dn\\
\midrule
Original & \textbf{14.76} & \textbf{0.3356} & \textbf{0.4700} & 25.55 & 0.006485 & \textbf{0.03981}\\
NEW & 14.14 & 0.3085 & 0.4856 & \textbf{23.06} & \textbf{0.005386} & 0.04674\\
\bottomrule
\end{tabular*}
\par\vspace{0.35em}
\begin{tabular*}{\columnwidth}{@{\extracolsep{\fill}}l r r r r r r@{}}
\toprule
\multicolumn{7}{c}{NIR-to-optical generation}\\
Configuration & PSNR \up & SSIM \up & LPIPS \dn & FID \dn & KID \dn & MSE \dn\\
\midrule
Original & \textbf{22.32} & \textbf{0.4868} & \textbf{0.4615} & \textbf{66.30} & \textbf{0.012530} & \textbf{0.007074}\\
NEW & 21.47 & 0.4730 & 0.4789 & 84.27 & 0.028140 & 0.008428\\
\bottomrule
\end{tabular*}
\endgroup
\end{table}

\subsection{\rev{RIRG Activation Progress}}
\label{app:activation}

\rev{We investigate the activation stage of RIRG using $p_{\mathrm{start}}\in\{0,0.4,0.6,0.8\}$, where $p_{\mathrm{start}}=0$ enables guidance from the beginning of sampling. Delayed activation allows the complete-reference prediction to establish the initial scene structure before introducing reference-sensitive corrections.}

\rev{The setting $p_{\mathrm{start}}=0.6$ achieves the lowest FID and KID on both fMoW temporal generation and SAR-to-optical generation. On fMoW, FID decreases from 35.5558 with immediate activation to 32.2943. On SAR-to-optical generation, the corresponding values are 28.12 and 25.55. Activation at 0.8 produces slightly better results on selected perceptual metrics. We adopt $p_{\mathrm{start}}=0.6$ as a common empirical setting based on its overall performance across the evaluated tasks. Table~\ref{tab:timing} reports the activation comparison.}

\begin{table}[!htbp]
\color{black}\centering
\caption{\color{black}RIRG activation sensitivity with information-map weights $(0.5,0.3,0.2)$. Zero means guidance from the first step.}
\label{tab:timing}
\begingroup\fontsize{8}{9.5}\selectfont
\setlength{\tabcolsep}{1.5pt}
\renewcommand{\arraystretch}{1.04}
\begin{tabular*}{\columnwidth}{@{\extracolsep{\fill}}c r r r r r r@{}}
\toprule
\multicolumn{7}{c}{fMoW temporal generation}\\
$p_{\mathrm{start}}$ & FID \dn & LPIPS \dn & KID \dn & A-DISTS \dn & \shortstack{TOPIQ-\\FR \up} & \shortstack{TOPIQ-\\PIPAL \up}\\
\midrule
0   & 35.5558 & 0.4272 & 0.005996 & 0.3895 & 0.3012 & 0.2811\\
0.4 & 33.3014 & 0.3972 & 0.005397 & 0.3721 & 0.3259 & 0.3081\\
0.6 & \textbf{32.2943} & \textbf{0.3824} & \textbf{0.004811} & 0.3674 & 0.3270 & \textbf{0.3119}\\
0.8 & 32.4951 & 0.3839 & 0.005052 & \textbf{0.3672} & \textbf{0.3272} & 0.3114\\
\bottomrule
\end{tabular*}
\par\vspace{0.35em}
\begin{tabular*}{\columnwidth}{@{\extracolsep{\fill}}c r r r r r r@{}}
\toprule
\multicolumn{7}{c}{SAR-to-optical generation}\\
$p_{\mathrm{start}}$ & PSNR \up & SSIM \up & LPIPS \dn & FID \dn & KID \dn & MSE \dn\\
\midrule
0   & 14.50 & 0.3345 & 0.4836 & 28.12 & 0.008439 & 0.04325\\
0.4 & 14.73 & \textbf{0.3433} & 0.4692 & 26.40 & 0.006663 & 0.04072\\
0.6 & \textbf{14.76} & 0.3356 & 0.4700 & \textbf{25.55} & \textbf{0.006485} & \textbf{0.03981}\\
0.8 & 14.74 & \textbf{0.3433} & \textbf{0.4690} & 26.16 & 0.006494 & 0.04070\\
\bottomrule
\end{tabular*}
\endgroup
\end{table}

\Needspace{12\baselineskip}
\subsection{\rev{Information-map Weights}}
\label{app:map-weights}

\rev{The RIRG information map assigns greater weight to coherence-modulated gradients to emphasize spatially organized structural responses. Smoothed local variance contributes complementary information about local intensity variations, while structure coherence characterizes the organization of nearby responses.}

\rev{We evaluate the default weights $(0.5,0.3,0.2)$ against approximately equal weighting $(0.33,0.33,0.33)$ and two configurations that adjust the gradient-term contribution. The activation threshold is fixed at $p_{\mathrm{start}}=0.6$.}

\rev{On fMoW temporal generation, the default achieves the best results across all six metrics, with performance close to equal weighting. On SAR-to-optical generation, it achieves the highest PSNR and the lowest FID. It also obtains the lowest KID and MSE, while alternative weights yield slightly better results on selected perceptual metrics. These comparisons support the default configuration as a favorable empirical balance across the evaluated tasks. Table~\ref{tab:weights} reports the coefficient comparison.}

\begin{table}[!htbp]
\color{black}\centering
\caption{\color{black}Information-map weight sensitivity with $p_{\mathrm{start}}=0.6$.}
\label{tab:weights}
\begingroup\fontsize{8}{9.5}\selectfont
\setlength{\tabcolsep}{1.25pt}
\renewcommand{\arraystretch}{1.04}
\begin{tabular*}{\columnwidth}{@{\extracolsep{\fill}}l r r r r r r@{}}
\toprule
\multicolumn{7}{c}{fMoW temporal generation}\\
$(w_g,w_v,w_c)$ & FID \dn & LPIPS \dn & KID \dn & A-DISTS \dn & \shortstack{TOPIQ-\\FR \up} & \shortstack{TOPIQ-\\PIPAL \up}\\
\midrule
$(0.5,0.3,0.2)$ & \textbf{32.2943} & \textbf{0.3824} & \textbf{0.004811} & \textbf{0.3674} & \textbf{0.3270} & \textbf{0.3119}\\
$(0.33,0.33,0.33)$ & 32.2951 & 0.3829 & 0.004872 & 0.3675 & 0.3265 & 0.3117\\
$(0.6,0.2,0.2)$ & 33.5441 & 0.4001 & 0.005451 & 0.3793 & 0.3223 & 0.3009\\
$(0.4,0.3,0.3)$ & 32.5768 & 0.3825 & 0.004979 & 0.3693 & 0.3213 & 0.3108\\
\bottomrule
\end{tabular*}
\par\vspace{0.35em}
\begin{tabular*}{\columnwidth}{@{\extracolsep{\fill}}l r r r r r r@{}}
\toprule
\multicolumn{7}{c}{SAR-to-optical generation}\\
$(w_g,w_v,w_c)$ & PSNR \up & SSIM \up & LPIPS \dn & FID \dn & KID \dn & MSE \dn\\
\midrule
$(0.5,0.3,0.2)$ & \textbf{14.76} & 0.3356 & 0.4700 & \textbf{25.55} & \textbf{0.006485} & \textbf{0.03981}\\
$(0.33,0.33,0.33)$ & 14.74 & \textbf{0.3444} & \textbf{0.4691} & 26.35 & 0.006631 & 0.04071\\
$(0.6,0.2,0.2)$ & 14.53 & 0.3353 & 0.4692 & 27.32 & 0.008611 & 0.04070\\
$(0.4,0.3,0.3)$ & 14.64 & 0.3344 & \textbf{0.4691} & 26.45 & 0.007628 & 0.04071\\
\bottomrule
\end{tabular*}
\endgroup
\end{table}

\subsection{\rev{Training-input Translation and Spatial Correspondence}}
\label{app:registration}

\begin{figure}[!htbp]
\centering
\includegraphics[width=\linewidth]{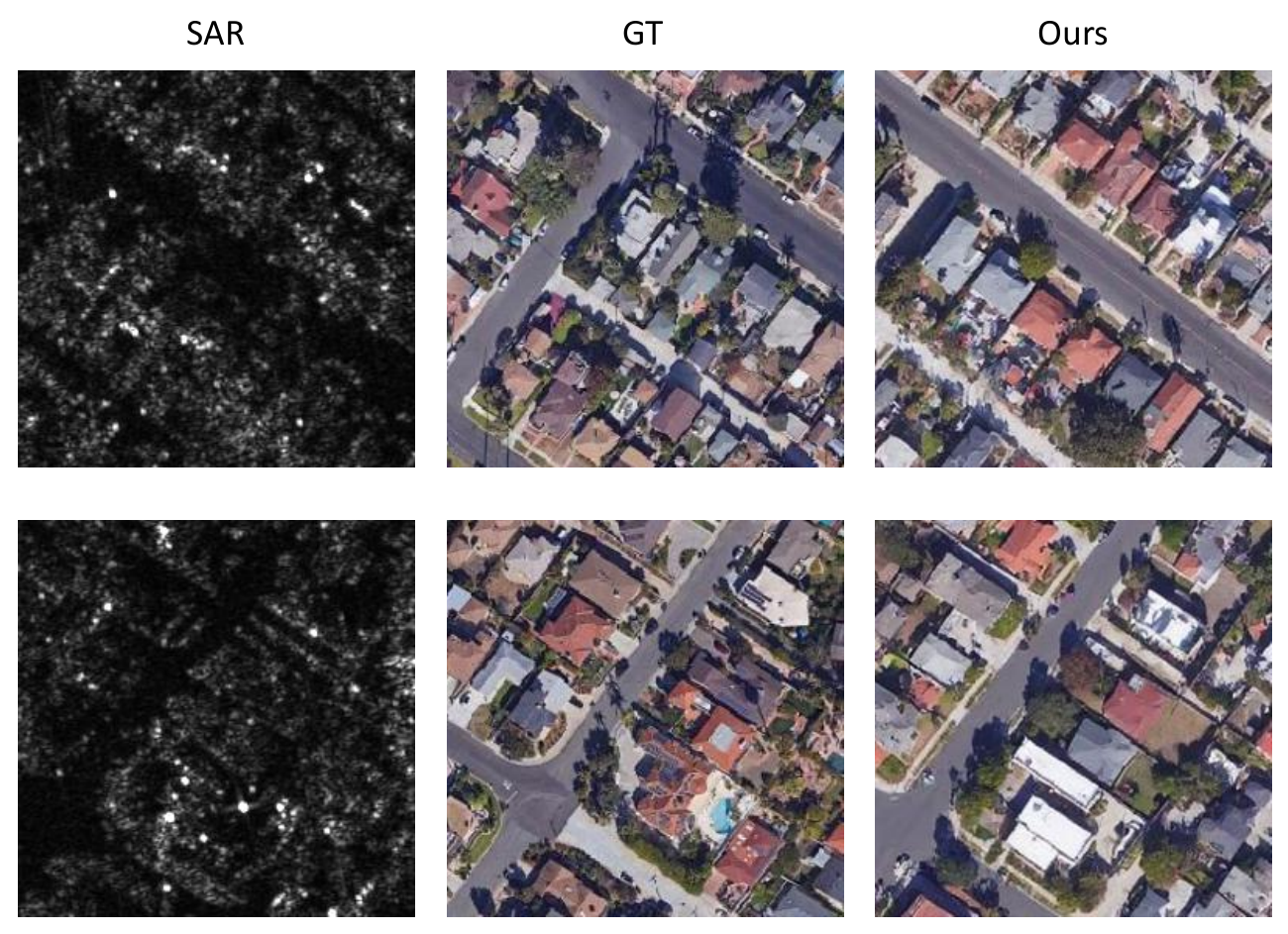}

\caption{\rev{Spatial correspondence in SAR-to-optical
generation. Each row shows the SAR input on the left,
the optical ground truth (GT) in the center, and the
TerraWorld output (Ours) on the right. The generated
images retain recognizable road structures, with
local geometric differences reflecting the approximate
alignment of the paired observations.}}
\label{fig:sar-registration}
\end{figure}

\rev{To examine the influence of spatial correspondence, we introduce random 2--4-pixel translations to the input images during training while keeping the targets fixed. Exposed boundaries are filled using the original input pixels. Under this perturbation, fMoW FID increases from 32.2943 to 34.6736. Seasonal-translation FID increases from 29.7877 to 30.2566, while NIR-to-optical PSNR decreases from 22.32 to 21.57~dB. These results highlight the importance of spatial correspondence for effective reference-conditioned generation. Table~\ref{tab:training-shift} compares the original and Shift configurations. Inpainting and super-resolution inputs are constructed from the target image and require no independent registration. Figure~\ref{fig:sar-registration} illustrates the approximate correspondence in the SAR pairs.}

\begin{table}[!htbp]
\color{black}\centering
\caption{\color{black}Training-time input translations of 2--4 pixels in random directions. Targets remain fixed; exposed boundaries use original input pixels.}
\label{tab:training-shift}
\begingroup\fontsize{8}{9.5}\selectfont
\setlength{\tabcolsep}{1.5pt}
\renewcommand{\arraystretch}{1.04}
\begin{tabular*}{\columnwidth}{@{\extracolsep{\fill}}l r r r r r r@{}}
\toprule
\multicolumn{7}{c}{Temporal generation (fMoW)}\\
Training & FID \dn & LPIPS \dn & KID \dn & A-DISTS \dn & \shortstack{TOPIQ-\\FR \up} & \shortstack{TOPIQ-\\PIPAL \up}\\
\midrule
Original & 32.2943 & 0.3824 & 0.004811 & 0.3674 & 0.3270 & 0.3119\\
Shift & 34.6736 & 0.4348 & 0.006780 & 0.3951 & 0.2980 & 0.2760\\
\bottomrule
\end{tabular*}
\par\vspace{0.35em}
\begin{tabular*}{\columnwidth}{@{\extracolsep{\fill}}l r r r r r r@{}}
\toprule
\multicolumn{7}{c}{Seasonal translation}\\
Training & FID \dn & LPIPS \dn & KID \dn & A-DISTS \dn & \shortstack{TOPIQ-\\FR \up} & \shortstack{TOPIQ-\\PIPAL \up}\\
\midrule
Original & 29.7877 & 0.2983 & 0.003441 & 0.3501 & 0.4448 & 0.3807\\
Shift & 30.2566 & 0.3046 & 0.006113 & 0.3575 & 0.4388 & 0.3797\\
\bottomrule
\end{tabular*}
\par\vspace{0.35em}
\begin{tabular*}{\columnwidth}{@{\extracolsep{\fill}}l r r r r r r@{}}
\toprule
\multicolumn{7}{c}{NIR-to-optical generation}\\
Training & PSNR \up & SSIM \up & LPIPS \dn & FID \dn & KID \dn & MSE \dn\\
\midrule
Original & 22.32 & 0.4868 & 0.4615 & 66.30 & 0.012530 & 0.007074\\
Shift & 21.57 & 0.4790 & 0.4730 & 70.26 & 0.019140 & 0.008429\\
\bottomrule
\end{tabular*}
\endgroup
\end{table}

\subsection{\rev{Interpreting Reference Guidance}}
\label{app:guidance}

\rev{RIRG derives reference-sensitive guidance from the difference between velocity predictions conditioned on complete and weakened observations. The resulting residual reflects the influence of reference information on the generation process. A spatial information map emphasizes locally organized responses through coherence-weighted gradients, with local variance providing complementary spatial information. Quantile normalization and clipping regulate the map, while norm stabilization controls the magnitude of the guidance during late sampling.}

\rev{Figure~\ref{fig:rirg-mechanism} illustrates the spatial weighting mechanism using a SAR example. The image-domain difference between the original and weakened references becomes more spatially concentrated after weighting. This visualization demonstrates how the information map modulates reference responses, including those associated with structural variations and speckle. During generation, the same spatial weighting strategy is applied to the reference-sensitive velocity residual.}

\IEEEtriggeratref{79}
\bibliographystyle{IEEEtran}
\bibliography{ref}

@misc{flux2024,
    author={Black Forest Labs},
    title={FLUX},
    year={2024},
    howpublished={\url{https://github.com/black-forest-labs/flux}},
}

@article{xia2017aid,
  author  = {Xia, Gui-Song and Hu, Jingwen and Hu, Fan and
             Shi, Baoguang and Bai, Xiang and Zhong, Yanfei and
             Zhang, Liangpei and Lu, Xiaoqiang},
  title   = {{AID}: A Benchmark Data Set for Performance Evaluation
             of Aerial Scene Classification},
  journal = {IEEE Transactions on Geoscience and Remote Sensing},
  volume  = {55},
  number  = {7},
  pages   = {3965--3981},
  month   = {July},
  year    = {2017},
  doi     = {10.1109/TGRS.2017.2685945}
}

@inproceedings{wang2025unicombine,
  author    = {Wang, Haoxuan and Peng, Jinlong and He, Qingdong and
               Yang, Hao and Jin, Ying and Wu, Jiafu and Hu, Xiaobin and
               Pan, Yanjie and Gan, Zhenye and Chi, Mingmin and
               Peng, Bo and Wang, Yabiao},
  title     = {{UniCombine}: Unified Multi-Conditional Combination
               with Diffusion Transformer},
  booktitle = {Proceedings of the IEEE/CVF International Conference on Computer Vision (ICCV)},
  pages     = {18325--18334},
  month     = {October},
  year      = {2025}
}

@inproceedings{li2023bbdm,
  author    = {Li, Bo and Xue, Kaitao and Liu, Bin and Lai, Yu-Kun},
  title     = {{BBDM}: Image-to-Image Translation with Brownian Bridge Diffusion Models},
  booktitle = {Proceedings of the IEEE/CVF Conference on Computer Vision and Pattern Recognition (CVPR)},
  year      = {2023},
  pages     = {1952--1961},
  doi       = {10.1109/CVPR52729.2023.00194}
}

@inproceedings{reichlin2025lbm,
  author    = {Chadebec, Cl{\'e}ment and Tasar, Onur and Sreetharan, Sanjeev and Aubin, Benjamin},
  title     = {{LBM}: Latent Bridge Matching for Fast Image-to-Image Translation},
  booktitle = {Proceedings of the IEEE/CVF International Conference on Computer Vision (ICCV)},
  year      = {2025},
  pages     = {29086--29098},
  doi       = {10.1109/ICCV51701.2025.02701}
}

@inproceedings{li2025dbim,
  author    = {Zheng, Kaiwen and He, Guande and Chen, Jianfei and Bao, Fan and Zhu, Jun},
  title     = {Diffusion Bridge Implicit Models},
  booktitle = {Proceedings of the International Conference on Learning Representations (ICLR)},
  year      = {2025},
  url       = {https://openreview.net/forum?id=eghAocvqBk}
}

@inproceedings{zhang2025any2any,
  author    = {Chen, Haoyang and Zhang, Jing and Wang, Hebaixu and Wang, Shiqin and Huang, Pohsun and Li, Jiayuan and Guo, Haonan and Wang, Di and Wang, Zheng and Du, Bo},
  title     = {Any2Any: Unified Arbitrary Modality Translation for Remote Sensing},
  booktitle = {Proceedings of the 43rd International Conference on Machine Learning (ICML)},
  year      = {2026},
  series    = {Proceedings of Machine Learning Research},
  volume    = {306},
  url       = {https://arxiv.org/abs/2603.04114}
}

@article{liu2025metaearth,
  author        = {Yu, Zhiping and Liu, Chenyang and Cao, Jinqi and Yang, Qinzhe and Yu, Siwei and Zou, Zhengxia and Shi, Zhenwei},
  title         = {MetaEarth-MM: Unified Multimodal Remote Sensing Image Generation with Scene-centered Joint Modeling},
  journal       = {arXiv preprint arXiv:2605.20090},
  year          = {2026},
  eprint        = {2605.20090},
  archiveprefix = {arXiv},
  url           = {https://arxiv.org/abs/2605.20090}
}

@inproceedings{goodfellow2014generative,
  author    = {Goodfellow, Ian J. and Pouget-Abadie, Jean and Mirza, Mehdi and Xu, Bing and Warde-Farley, David and Ozair, Sherjil and Courville, Aaron and Bengio, Yoshua},
  title     = {Generative adversarial nets},
  booktitle = {Advances in Neural Information Processing Systems},
  year      = {2014},
  volume    = {27},
  pages     = {2672--2680},
  publisher = {MIT Press}
}

@inproceedings{isola2017image,
  author    = {Isola, Phillip and Zhu, Jun-Yan and Zhou, Tinghui and Efros, Alexei A.},
  title     = {Image-to-Image Translation with Conditional Adversarial Networks},
  booktitle = {Proceedings of the IEEE/CVF Conference on Computer Vision and Pattern Recognition (CVPR)},
  year      = {2017},
  pages     = {5967--5976},
  doi       = {10.1109/CVPR.2017.632}
}

@inproceedings{zhu2017unpaired,
  author    = {Zhu, Jun-Yan and Park, Taesung and Isola, Phillip and Efros, Alexei A.},
  title     = {Unpaired Image-to-Image Translation Using Cycle-Consistent Adversarial Networks},
  booktitle = {Proceedings of the IEEE/CVF International Conference on Computer Vision (ICCV)},
  year      = {2017},
  pages     = {2242--2251},
  doi       = {10.1109/ICCV.2017.244}
}

@inproceedings{liu2017unsupervised,
  author    = {Liu, Ming-Yu and Breuel, Thomas and Kautz, Jan},
  title     = {Unsupervised image-to-image translation networks},
  booktitle = {Advances in Neural Information Processing Systems},
  year      = {2017},
  volume    = {30},
  pages     = {700--708},
  publisher = {Curran Associates Inc.}
}

@inproceedings{voleti2022mcvd,
  title={Mcvd-masked conditional video diffusion for prediction, generation, and interpolation},
  author={Voleti, Vikram and Jolicoeur-Martineau, Alexia and Pal, Chris},
  booktitle={Advances in Neural Information Processing Systems},
  volume={35},
  pages={23371--23385},
  year={2022}
}

@inproceedings{huang2018multimodal,
  author    = {Huang, Xun and Liu, Ming-Yu and Belongie, Serge and Kautz, Jan},
  title     = {Multimodal Unsupervised Image-to-Image Translation},
  booktitle = {Proceedings of the European Conference on Computer Vision (ECCV)},
  year      = {2018},
  pages     = {179--196},
  publisher = {Springer-Verlag},
  doi       = {10.1007/978-3-030-01219-9_11},
  url       = {https://doi.org/10.1007/978-3-030-01219-9_11}
}

@article{li2024seamless,
  author  = {Li, Jingbo and Yang, Hao and Chen, Weinan and Li, Changchun and Yang, Guijun},
  title   = {Generating Spatiotemporal Seamless Data of Clear-Sky Land Surface Temperature Using Synthetic Aperture Radar, Digital Elevation Mode, and Machine Learning over Vegetation Areas},
  journal = {Journal of Remote Sensing},
  volume  = {4},
  pages   = {0071},
  year    = {2024},
  doi     = {10.34133/remotesensing.0071}
}

@inproceedings{choi2018stargan,
  author    = {Choi, Yunjey and Choi, Minje and Kim, Munyoung and Ha, Jung-Woo and Kim, Sunghun and Choo, Jaegul},
  title     = {StarGAN: Unified Generative Adversarial Networks for Multi-domain Image-to-Image Translation},
  booktitle = {Proceedings of the IEEE/CVF Conference on Computer Vision and Pattern Recognition (CVPR)},
  year      = {2018},
  pages     = {8789--8797},
  doi       = {10.1109/CVPR.2018.00916}
}

@article{yang2022icgan,
  author  = {Yang, Xi and Zhao, Jingyi and Wei, Ziyu and Wang, Nannan and Gao, Xinbo},
  title   = {SAR-to-optical image translation based on improved {CGAN}},
  journal = {Pattern Recognition},
  year    = {2022},
  volume  = {121},
  number  = {C},
  doi     = {10.1016/j.patcog.2021.108208},
  url     = {https://doi.org/10.1016/j.patcog.2021.108208}
}

@inproceedings{zhang2022s2onpde,
  author    = {Zhang, Mingjin and He, Chengyu and Zhang, Jing and Yang, Yuxiang and Peng, Xiaoqi and Guo, Jie},
  title     = {{SAR}-to-Optical Image Translation via Neural Partial Differential Equations},
  booktitle = {Proceedings of the International Joint Conference on Artificial Intelligence (IJCAI)},
  year      = {2022},
  editor    = {Lud De Raedt},
  pages     = {1644--1650},
  publisher = {International Joint Conferences on Artificial Intelligence Organization},
  doi       = {10.24963/ijcai.2022/229},
  url       = {https://doi.org/10.24963/ijcai.2022/229}
}

@article{wei2023cfrwdgan,
  author  = {Wei, Juan and Zou, Huanxin and Sun, Li and Cao, Xu and He, Shitian and Liu, Shuo and Zhang, Yuqing},
  title   = {{CFRWD-GAN} for {SAR}-to-Optical Image Translation},
  journal = {Remote Sensing},
  year    = {2023},
  volume  = {15},
  number  = {10},
  doi     = {10.3390/rs15102547},
  url     = {https://www.mdpi.com/2072-4292/15/10/2547}
}

@article{guo2024cmdiffusion,
  author  = {Guo, Zhe and Liu, Jiayi and Cai, Qinglin and Zhang, Zhibo and Mei, Shaohui},
  title   = {Learning {SAR}-to-Optical Image Translation via Diffusion Models With Color Memory},
  journal = {IEEE Journal of Selected Topics in Applied Earth Observations and Remote Sensing},
  year    = {2024},
  volume  = {17},
  pages   = {14454--14470},
  doi     = {10.1109/JSTARS.2024.3439516}
}

@article{babu2020pcsgan,
  author  = {Babu, Kancharagunta Kishan and Dubey, Shiv Ram},
  title   = {{PCSGAN}: Perceptual cyclic-synthesized generative adversarial networks for thermal and NIR to visible image transformation},
  journal = {Neurocomputing},
  year    = {2020},
  volume  = {413},
  pages   = {41--50},
  doi     = {10.1016/j.neucom.2020.06.104},
  url     = {https://www.sciencedirect.com/science/article/pii/S0925231220310936}
}

@article{article,
  author  = {Liang, Wei and Ding, Derui and Wei, Guoliang},
  title   = {An Improved {DualGAN} for Near-Infrared Image Colorization},
  journal = {Infrared Physics \& Technology},
  year    = {2021},
  volume  = {116},
  pages   = {103764},
  doi     = {10.1016/j.infrared.2021.103764}
}

@article{yadav2022mobileargan,
  author  = {Yadav, Nand Kumar and Singh, Satish Kumar and Dubey, Shiv Ram},
  title   = {{MobileAR-GAN}: {MobileNet}-Based Efficient Attentive Recurrent Generative Adversarial Network for Infrared-to-Visual Transformations},
  journal = {IEEE Transactions on Instrumentation and Measurement},
  year    = {2022},
  volume  = {71},
  pages   = {1--9},
  doi     = {10.1109/TIM.2022.3166202}
}

@inproceedings{yang2023mpfnet,
  author    = {Yang, Xingxing and Chen, Jie and Yang, Zaifeng},
  title     = {Multi-scale Progressive Feature Embedding for Accurate NIR-to-RGB Spectral Domain Translation},
  booktitle = {Proceedings of the IEEE International Conference on Visual Communications and Image Processing (VCIP)},
  year      = {2023},
  pages     = {1--5},
  doi       = {10.1109/VCIP59821.2023.10402624}
}

@article{chen2023ddgan,
  author  = {Chen, Yu and Zhan, Weida and Jiang, Yichun and Zhu, Depeng and Guo, Renzhong and Xu, Xiaoyu},
  title   = {{DDGAN}: Dense Residual Module and Dual-stream Attention-Guided Generative Adversarial Network for colorizing near-infrared images},
  journal = {Infrared Physics \& Technology},
  year    = {2023},
  volume  = {133},
  pages   = {104822},
  doi     = {10.1016/j.infrared.2023.104822}
}

@inproceedings{zhu2017bicyclegan,
  author    = {Zhu, Jun-Yan and Zhang, Richard and Pathak, Deepak and Darrell, Trevor and Efros, Alexei A. and Wang, Oliver and Shechtman, Eli},
  title     = {Toward Multimodal Image-to-Image Translation},
  booktitle = {Advances in Neural Information Processing Systems},
  year      = {2017},
  volume    = {30},
  pages     = {465--476},
  publisher = {Curran Associates, Inc.}
}

@inproceedings{chen2020nicegan,
  author    = {Chen, Runfa and Huang, Wenbing and Huang, Binghui and Sun, Fuchun and Fang, Bin},
  title     = {Reusing Discriminators for Encoding: Towards Unsupervised Image-to-Image Translation},
  booktitle = {Proceedings of the IEEE/CVF Conference on Computer Vision and Pattern Recognition (CVPR)},
  year      = {2020},
  pages     = {8165--8174},
  doi       = {10.1109/CVPR42600.2020.00819}
}

@article{MT_GAN_Cloud,
  author  = {Wang, Peng and Chen, Yongkang and Huang, Bo and Zhu, Daiyin and Lu, Tongwei and Dalla Mura, Mauro and Chanussot, Jocelyn},
  title   = {{MT\_GAN}: A {SAR}-to-optical image translation method for cloud removal},
  journal = {ISPRS Journal of Photogrammetry and Remote Sensing},
  year    = {2025},
  volume  = {225},
  pages   = {180--195},
  doi     = {10.1016/j.isprsjprs.2025.04.011}
}

@inproceedings{saharia2022palette,
  author    = {Saharia, Chitwan and Chan, William and Chang, Huiwen and Lee, Chris A. and Ho, Jonathan and Salimans, Tim and Fleet, David J. and Norouzi, Mohammad},
  title     = {Palette: Image-to-Image Diffusion Models},
  booktitle = {ACM SIGGRAPH 2022 Conference Proceedings},
  year      = {2022},
  pages     = {15:1--15:10},
  doi       = {10.1145/3528233.3530757}
}

@inproceedings{zhang2023controlnet,
  author    = {Zhang, Lvmin and Rao, Anyi and Agrawala, Maneesh},
  title     = {Adding Conditional Control to Text-to-Image Diffusion Models},
  booktitle = {Proceedings of the IEEE/CVF International Conference on Computer Vision (ICCV)},
  year      = {2023},
  pages     = {3813--3824},
  doi       = {10.1109/ICCV51070.2023.00355}
}

@inproceedings{wang2018pix2pixhd,
  author    = {Wang, Ting-Chun and Liu, Ming-Yu and Zhu, Jun-Yan and Tao, Andrew and Kautz, Jan and Catanzaro, Bryan},
  title     = {High-Resolution Image Synthesis and Semantic Manipulation with Conditional {GANs}},
  booktitle = {Proceedings of the IEEE/CVF Conference on Computer Vision and Pattern Recognition (CVPR)},
  year      = {2018},
  pages     = {8798--8807},
  doi       = {10.1109/CVPR.2018.00917}
}

@inproceedings{DBLP:conf/acml/ZhaiJ0K24,
  author    = {Zhai, Huiyu and Jin, Guang and Yang, Xingxing and Kang, Guosheng},
  title     = {{ColorMamba}: Towards High-quality {NIR}-to-{RGB} Spectral Translation with Mamba},
  booktitle = {Proceedings of the 16th Asian Conference on Machine Learning},
  year      = {2025},
  editor    = {Nguyen, Vu and Lin, Hsuan-Tien},
  series    = {Proceedings of Machine Learning Research},
  volume    = {260},
  pages     = {765--780},
  publisher = {PMLR},
  url       = {https://proceedings.mlr.press/v260/zhai25a.html}
}

@article{li2022mcanet,
  author  = {Li, Xue and Zhang, Guo and Cui, Hao and Hou, Shasha and
             Wang, Shunyao and Li, Xin and Chen, Yujia and
             Li, Zhijiang and Zhang, Li},
  title   = {{MCANet}: A Joint Semantic Segmentation Framework of
             Optical and {SAR} Images for Land Use Classification},
  journal = {International Journal of Applied Earth Observation and Geoinformation},
  volume  = {106},
  pages   = {102638},
  year    = {2022},
  doi     = {10.1016/j.jag.2021.102638}
}

@inproceedings{luo2024mmmrs,
  author    = {Luo, Jialin and Wang, Yuanzhi and Gu, Ziqi and
               Qiu, Yide and Yao, Shuaizhen and Wang, Fuyun and
               Xu, Chunyan and Zhang, Wenhua and Wang, Dan and Cui, Zhen},
  title     = {{MMM-RS}: A Multi-Modal, Multi-{GSD}, Multi-Scene
               Remote Sensing Dataset and Benchmark for
               Text-to-Image Generation},
  booktitle = {Advances in Neural Information Processing Systems},
  volume    = {37},
  pages     = {12151--12163},
  year      = {2024},
  doi       = {10.52202/079017-0388}
}

@article{dong2015image,
  author  = {Dong, Chao and Loy, Chen Change and He, Kaiming and Tang, Xiaoou},
  title   = {Image Super-Resolution Using Deep Convolutional Networks},
  journal = {IEEE Transactions on Pattern Analysis and Machine Intelligence},
  year    = {2016},
  volume  = {38},
  number  = {2},
  pages   = {295--307}
}

@inproceedings{kim2016accurate,
  author    = {Kim, Jiwon and Lee, Jung Kwon and Lee, Kyoung Mu},
  title     = {Accurate Image Super-Resolution Using Very Deep Convolutional Networks},
  booktitle = {Proceedings of the IEEE/CVF Conference on Computer Vision and Pattern Recognition (CVPR)},
  year      = {2016},
  pages     = {1646--1654}
}

@inproceedings{lim2017enhanced,
  author    = {Lim, Bee and Son, Sanghyun and Kim, Heewon and Nah, Seungjun and Lee, Kyoung Mu},
  title     = {Enhanced Deep Residual Networks for Single Image Super-Resolution},
  booktitle = {Proceedings of the IEEE/CVF Conference on Computer Vision and Pattern Recognition Workshops (CVPRW)},
  year      = {2017},
  pages     = {1132--1140},
  doi       = {10.1109/CVPRW.2017.151}
}

@inproceedings{heusel2017gans,
  title={Gans trained by a two time-scale update rule converge to a local nash equilibrium},
  author={Heusel, Martin and Ramsauer, Hubert and Unterthiner, Thomas and Nessler, Bernhard and Hochreiter, Sepp},
  booktitle={Advances in Neural Information Processing Systems},
  volume={30},
  year={2017}
}

@inproceedings{binkowski2018demystifying,
  author    = {Bi{\'n}kowski, Miko{\l}aj and Sutherland, Danica J. and
               Arbel, Michael and Gretton, Arthur},
  title     = {Demystifying {MMD} {GANs}},
  booktitle = {Proceedings of the International Conference on Learning Representations (ICLR)},
  year      = {2018},
  url       = {https://openreview.net/forum?id=r1lUOzWCW}
}

@inproceedings{zhang2018unreasonable,
  title={The unreasonable effectiveness of deep features as a perceptual metric},
  author={Zhang, Richard and Isola, Phillip and Efros, Alexei A and Shechtman, Eli and Wang, Oliver},
  booktitle={Proceedings of the IEEE/CVF Conference on Computer Vision and Pattern Recognition (CVPR)},
  pages={586--595},
  year={2018},
  organization={IEEE}
}

@inproceedings{ding2021locally,
  title={Locally adaptive structure and texture similarity for image quality assessment},
  author={Ding, Keyan and Liu, Yi and Zou, Xueyi and Wang, Shiqi and Ma, Kede},
  booktitle={Proceedings of the 29th ACM International Conference on Multimedia},
  pages={2483--2491},
  year={2021}
}

@article{chen2024topiq,
  title={Topiq: A top-down approach from semantics to distortions for image quality assessment},
  author={Chen, Chaofeng and Mo, Jiadi and Hou, Jingwen and Wu, Haoning and Liao, Liang and Sun, Wenxiu and Yan, Qiong and Lin, Weisi},
  journal={IEEE Transactions on Image Processing},
  volume={33},
  pages={2404--2418},
  year={2024},
  publisher={IEEE}
}

@inproceedings{tong2017image,
  author    = {Tong, Tong and Li, Gen and Liu, Xiejie and Gao, Qinquan},
  title     = {Image Super-Resolution Using Dense Skip Connections},
  booktitle = {Proceedings of the IEEE/CVF International Conference on Computer Vision (ICCV)},
  year      = {2017},
  pages     = {4809--4817}
}

@inproceedings{zhang2018residual,
  author    = {Zhang, Yulun and Tian, Yapeng and Kong, Yu and Zhong, Bineng and Fu, Yun},
  title     = {Residual Dense Network for Image Super-Resolution},
  booktitle = {Proceedings of the IEEE/CVF Conference on Computer Vision and Pattern Recognition (CVPR)},
  year      = {2018},
  pages     = {2472--2481}
}

@inproceedings{zhang2018image,
  author    = {Zhang, Yulun and Li, Kunpeng and Li, Kai and Wang, Lichen and Zhong, Bineng and Fu, Yun},
  title     = {Image Super-Resolution Using Very Deep Residual Channel Attention Networks},
  booktitle = {Proceedings of the European Conference on Computer Vision (ECCV)},
  year      = {2018},
  pages     = {294--310},
  doi       = {10.1007/978-3-030-01234-2_18}
}

@inproceedings{liang2021swinir,
  author    = {Liang, Jingyun and Cao, Jiezhang and Sun, Guolei and Zhang, Kai and Van Gool, Luc and Timofte, Radu},
  title     = {{SwinIR}: Image Restoration Using Swin Transformer},
  booktitle = {Proceedings of the IEEE/CVF International Conference on Computer Vision Workshops (ICCVW)},
  year      = {2021},
  pages     = {1833--1844}
}

@inproceedings{chen2023activating,
  author    = {Chen, Xiangyu and Wang, Xintao and Zhou, Jiantao and Qiao, Yu and Dong, Chao},
  title     = {Activating More Pixels in Image Super-Resolution Transformer},
  booktitle = {Proceedings of the IEEE/CVF Conference on Computer Vision and Pattern Recognition (CVPR)},
  year      = {2023},
  pages     = {22367--22377}
}

@article{xiao2024ttst,
  author  = {Xiao, Yi and Yuan, Qiangqiang and Jiang, Kui and He, Jiang and Lin, Chia-Wen and Zhang, Liangpei},
  title   = {{TTST}: A Top-$k$ Token Selective Transformer for Remote Sensing Image Super-Resolution},
  journal = {IEEE Transactions on Image Processing},
  year    = {2024},
  volume  = {33},
  pages   = {738--752},
  doi     = {10.1109/TIP.2023.3349004}
}

@article{yao2024single,
  author  = {Yao, Xudong and Zhang, Haopeng and Wen, Sizhe and Shi, Zhenwei and Jiang, Zhiguo},
  title   = {Single-Image Superresolution for {RGB} Remote Sensing Imagery via Multiscale {CNN}-Transformer Feature Fusion},
  journal = {IEEE Journal of Selected Topics in Applied Earth Observations and Remote Sensing},
  year    = {2025},
  volume  = {18},
  pages   = {1302--1316},
  doi     = {10.1109/JSTARS.2024.3504865}
}

@article{yan2025mitigating,
  author  = {Yan, Xinyu and Chen, Jiuchen and Xu, Qizhi and Li, Wei},
  title   = {Mitigating Texture Bias: A Remote Sensing Super-Resolution Method Focusing on High-Frequency Texture Reconstruction},
  journal = {IEEE Transactions on Geoscience and Remote Sensing},
  year    = {2025},
  volume  = {63},
  pages   = {1--18},
  doi     = {10.1109/TGRS.2025.3547903}
}

@inproceedings{zhao2021large,
  author    = {Zhao, Shengyu and Cui, Jonathan and Sheng, Yilun and Dong, Yue and Liang, Xiao and Chang, Eric I and Xu, Yan},
  title     = {Large scale image completion via co-modulated generative adversarial networks},
  booktitle = {Proceedings of the International Conference on Learning Representations (ICLR)},
  year      = {2021},
  url       = {https://openreview.net/forum?id=sSjqmfsk95O}
}

@inproceedings{suvorov2022resolution,
  author    = {Suvorov, Roman and Logacheva, Elizaveta and Mashikhin, Anton and Remizova, Anastasia and Ashukha, Arsenii and Silvestrov, Aleksei and Kong, Naejin and Goka, Harshith and Park, Kiwoong and Lempitsky, Victor},
  title     = {Resolution-Robust Large Mask Inpainting with Fourier Convolutions},
  booktitle = {2022 IEEE/CVF Winter Conference on Applications of Computer Vision},
  year      = {2022},
  pages     = {3172--3182},
  doi       = {10.1109/WACV51458.2022.00323}
}

@article{quan2022image,
  author  = {Quan, Weize and Zhang, Ruisong and Zhang, Yong and Li, Zhifeng and Wang, Jue and Yan, Dong-Ming},
  title   = {Image Inpainting with Local and Global Refinement},
  journal = {IEEE Transactions on Image Processing},
  year    = {2022},
  volume  = {31},
  pages   = {2405--2420},
  doi     = {10.1109/TIP.2022.3152624}
}

@inproceedings{li2022mat,
  author    = {Li, Wenbo and Lin, Zhe and Zhou, Kun and Qi, Lu and Wang, Yi and Jia, Jiaya},
  title     = {{MAT}: Mask-Aware Transformer for Large Hole Image Inpainting},
  booktitle = {Proceedings of the IEEE/CVF Conference on Computer Vision and Pattern Recognition (CVPR)},
  year      = {2022},
  pages     = {10748--10758},
  doi       = {10.1109/CVPR52688.2022.01049}
}

@inproceedings{rombach2022high,
  author    = {Rombach, Robin and Blattmann, Andreas and Lorenz, Dominik and Esser, Patrick and Ommer, Bj{\"o}rn},
  title     = {High-Resolution Image Synthesis with Latent Diffusion Models},
  booktitle = {Proceedings of the IEEE/CVF Conference on Computer Vision and Pattern Recognition (CVPR)},
  year      = {2022},
  pages     = {10674--10685},
  doi       = {10.1109/CVPR52688.2022.01042}
}

@inproceedings{podell2024sdxl,
  author    = {Podell, Dustin and English, Zion and Lacey, Kyle and Blattmann, Andreas and Dockhorn, Tim and M{\"u}ller, Jonas and Penna, Joe and Rombach, Robin},
  title     = {{SDXL}: Improving Latent Diffusion Models for High-Resolution Image Synthesis},
  booktitle = {Proceedings of the International Conference on Learning Representations (ICLR)},
  year      = {2024},
  url       = {https://openreview.net/forum?id=di52zR8xgf}
}

@inproceedings{ju2024brushnet,
  author    = {Ju, Xuan and Liu, Xian and Wang, Xintao and Bian, Yuxuan and Shan, Ying and Xu, Qiang},
  title     = {{BrushNet}: A Plug-and-Play Image Inpainting Model with Decomposed Dual-Branch Diffusion},
  booktitle = {Proceedings of the European Conference on Computer Vision (ECCV)},
  year      = {2024},
  pages     = {150--168},
  doi       = {10.1007/978-3-031-72661-3_9}
}

@article{xu2025pixelhacker,
  author  = {Xu, Ziyang and Duan, Kangsheng and Shen, Xiaolei and Ding, Zhifeng and Liu, Wenyu and Ruan, Xiaohu and Chen, Xiaoxin and Wang, Xinggang},
  title   = {{PixelHacker}: Image Inpainting with Structural and Semantic Consistency},
  journal = {arXiv preprint arXiv:2504.20438},
  year    = {2025}
}

@article{huang2021qxs,
  author  = {Huang, Meiyu and Xu, Yao and Qian, Lixin and
             Shi, Weili and Zhang, Yaqin and Bao, Wei and
             Wang, Nan and Liu, Xuejiao and Xiang, Xueshuang},
  title   = {A Bridge Neural Network-Based Optical-{SAR} Image
             Joint Intelligent Interpretation Framework},
  journal = {Space: Science \& Technology},
  volume  = {2021},
  pages   = {9841456},
  year    = {2021},
  doi     = {10.34133/2021/9841456}
}

@article{wei2026sarlang,
  author  = {Wei, Yimin and Xiao, Aoran and Ren, Yexian and
             Zhu, Yuting and Chen, Hongruixuan and Xia, Junshi and
             Yokoya, Naoto},
  title   = {{SARLANG-1M}: A Benchmark for Vision-Language Modeling
             in {SAR} Image Understanding},
  journal = {IEEE Transactions on Geoscience and Remote Sensing},
  volume  = {64},
  pages   = {1--20},
  note    = {Art. no. 5201320},
  year    = {2026},
  doi     = {10.1109/TGRS.2026.3652099}
}

@article{woodcock2020transitioning,
  author  = {Woodcock, Curtis E and Loveland, Thomas R and Herold, Martin and Bauer, Marvin E},
  title   = {Transitioning from change detection to monitoring with remote sensing: A paradigm shift},
  journal = {Remote Sensing of Environment},
  year    = {2020},
  volume  = {238},
  pages   = {111558}
}

@article{wang2023ssl4eo,
  author  = {Wang, Yi and Ait Ali Braham, Nassim and
             Xiong, Zhitong and Liu, Chenying and
             Albrecht, Conrad M. and Zhu, Xiao Xiang},
  title   = {{SSL4EO-S12}: A Large-Scale Multimodal,
             Multitemporal Dataset for Self-Supervised Learning
             in Earth Observation},
  journal = {IEEE Geoscience and Remote Sensing Magazine},
  volume  = {11},
  number  = {3},
  pages   = {98--106},
  year    = {2023},
  doi     = {10.1109/MGRS.2023.3281651}
}

@inproceedings{huang2022real,
  author    = {Huang, Zhewei and Zhang, Tianyuan and Heng, Wen and Shi, Boxin and Zhou, Shuchang},
  title     = {Real-time intermediate flow estimation for video frame interpolation},
  booktitle = {Proceedings of the European Conference on Computer Vision (ECCV)},
  year      = {2022},
  pages     = {624--642},
  doi       = {10.1007/978-3-031-19781-9_36}
}

@inproceedings{shi2016espcn,
  author    = {Shi, Wenzhe and Caballero, Jos{\'e} and
               Husz{\'a}r, Ferenc and Totz, Johannes and
               Aitken, Andrew P. and Bishop, Rob and
               Rueckert, Daniel and Wang, Zehan},
  title     = {Real-Time Single Image and Video Super-Resolution
               Using an Efficient Sub-Pixel Convolutional Neural Network},
  booktitle = {Proceedings of the IEEE/CVF Conference on Computer
               Vision and Pattern Recognition (CVPR)},
  pages     = {1874--1883},
  year      = {2016},
  doi       = {10.1109/CVPR.2016.207}
}

@inproceedings{li2018msrn,
  author    = {Li, Juncheng and Fang, Faming and
               Mei, Kangfu and Zhang, Guixu},
  title     = {Multi-Scale Residual Network for Image Super-Resolution},
  booktitle = {Proceedings of the European Conference on
               Computer Vision (ECCV)},
  pages     = {527--542},
  year      = {2018},
  doi       = {10.1007/978-3-030-01237-3_32}
}

@article{lei2022hsenet,
  author  = {Lei, Sen and Shi, Zhenwei},
  title   = {Hybrid-Scale Self-Similarity Exploitation for
             Remote Sensing Image Super-Resolution},
  journal = {IEEE Transactions on Geoscience and Remote Sensing},
  volume  = {60},
  pages   = {1--10},
  note    = {Art. no. 5401410},
  year    = {2022},
  doi     = {10.1109/TGRS.2021.3069889}
}

@inproceedings{li2023amt,
  author    = {Li, Zhen and Zhu, Zuo-Liang and Han, Ling-Hao and Hou, Qibin and Guo, Chun-Le and Cheng, Ming-Ming},
  title     = {Amt: All-pairs multi-field transforms for efficient frame interpolation},
  booktitle = {Proceedings of the IEEE/CVF Conference on Computer Vision and Pattern Recognition (CVPR)},
  year      = {2023},
  pages     = {9801--9810}
}

@inproceedings{zhang2023extracting,
  author    = {Zhang, Guozhen and Zhu, Yuhan and Wang, Haonan and Chen, Youxin and Wu, Gangshan and Wang, Limin},
  title     = {Extracting motion and appearance via inter-frame attention for efficient video frame interpolation},
  booktitle = {Proceedings of the IEEE/CVF Conference on Computer Vision and Pattern Recognition (CVPR)},
  year      = {2023},
  pages     = {5682--5692}
}

@inproceedings{danier2024ldmvfi,
  author    = {Danier, Duolikun and Zhang, Fan and Bull, David},
  title     = {Ldmvfi: Video frame interpolation with latent diffusion models},
  booktitle = {Proceedings of the AAAI Conference on Artificial Intelligence},
  year      = {2024},
  volume    = {38},
  number    = {2},
  pages     = {1472--1480},
  doi       = {10.1609/aaai.v38i2.27912}
}

@article{caparros2021land,
  author  = {Caparros-Santiago, Jose A and Rodriguez-Galiano, Victor and Dash, Jadunandan},
  title   = {Land surface phenology as indicator of global terrestrial ecosystem dynamics: A systematic review},
  journal = {ISPRS Journal of Photogrammetry and Remote Sensing},
  year    = {2021},
  volume  = {171},
  pages   = {330--347}
}

@inproceedings{brooks2023instructpix2pix,
  author    = {Brooks, Tim and Holynski, Aleksander and Efros, Alexei A},
  title     = {Instructpix2pix: Learning to follow image editing instructions},
  booktitle = {Proceedings of the IEEE/CVF Conference on Computer Vision and Pattern Recognition (CVPR)},
  year      = {2023},
  pages     = {18392--18402}
}

@article{xia2024diffusion,
  author  = {Xia, Mengfei and Zhou, Yu and Yi, Ran and Liu, Yong-Jin and Wang, Wenping},
  title   = {A diffusion model translator for efficient image-to-image translation},
  journal = {IEEE Transactions on Pattern Analysis and Machine Intelligence},
  year    = {2024},
  volume  = {46},
  number  = {12},
  pages   = {10272--10283}
}

@inproceedings{khanna2024diffusionsat,
  author    = {Khanna, Samar and Liu, Patrick and Zhou, Linqi and Meng, Chenlin and Rombach, Robin and Burke, Marshall and Lobell, David and Ermon, Stefano},
  title     = {Diffusionsat: A generative foundation model for satellite imagery},
  booktitle = {Proceedings of the International Conference on Learning Representations (ICLR)},
  year      = {2024},
  url       = {https://proceedings.iclr.cc/paper_files/paper/2024/hash/16c3c941409d0581286eff49b180930f-Abstract-Conference.html}
}

@article{zhao2021text,
  author  = {Zhao, Rui and Shi, Zhenwei},
  title   = {Text-to-remote-sensing-image generation with structured generative adversarial networks},
  journal = {IEEE Geoscience and Remote Sensing Letters},
  year    = {2022},
  volume  = {19},
  pages   = {1--5},
  doi     = {10.1109/LGRS.2021.3068391}
}

@article{sebaq2024rsdiff,
  author  = {Sebaq, Ahmad and ElHelw, Mohamed},
  title   = {Rsdiff: Remote sensing image generation from text using diffusion model},
  journal = {Neural Computing and Applications},
  year    = {2024},
  volume  = {36},
  number  = {36},
  pages   = {23103--23111},
  doi     = {10.1007/s00521-024-10363-3}
}

@article{tang2024crs,
  author  = {Tang, Datao and Cao, Xiangyong and Hou, Xingsong and Jiang, Zhongyuan and Liu, Junmin and Meng, Deyu},
  title   = {Crs-diff: Controllable remote sensing image generation with diffusion model},
  journal = {IEEE Transactions on Geoscience and Remote Sensing},
  year    = {2024},
  volume  = {62},
  pages   = {1--14},
  doi     = {10.1109/TGRS.2024.3453414}
}

@article{yu2024metaearth,
  author  = {Yu, Zhiping and Liu, Chenyang and Liu, Liqin and Shi, Zhenwei and Zou, Zhengxia},
  title   = {Metaearth: A generative foundation model for global-scale remote sensing image generation},
  journal = {IEEE Transactions on Pattern Analysis and Machine Intelligence},
  year    = {2025},
  volume  = {47},
  number  = {3},
  pages   = {1764--1781},
  doi     = {10.1109/TPAMI.2024.3507010}
}

@article{liu2025text2earth,
  author  = {Liu, Chenyang and Chen, Keyan and Zhao, Rui and Zou, Zhengxia and Shi, Zhenwei},
  title   = {{Text2Earth}: Unlocking text-driven remote sensing image generation with a global-scale dataset and a foundation model},
  journal = {IEEE Geoscience and Remote Sensing Magazine},
  year    = {2025},
  volume  = {13},
  number  = {3},
  pages   = {238--259},
  doi     = {10.1109/MGRS.2025.3560455}
}

@inproceedings{toker2024satsynth,
  author    = {Toker, Aysim and Eisenberger, Marvin and Cremers, Daniel and Leal-Taix{\'e}, Laura},
  title     = {Satsynth: Augmenting image-mask pairs through diffusion models for aerial semantic segmentation},
  booktitle = {Proceedings of the IEEE/CVF Conference on Computer Vision and Pattern Recognition (CVPR)},
  year      = {2024},
  pages     = {27685--27695}
}

@inproceedings{tang2025aerogen,
  author    = {Tang, Datao and Cao, Xiangyong and Wu, Xuan and Li, Jialin and Yao, Jing and Bai, Xueru and Jiang, Dongsheng and Li, Yin and Meng, Deyu},
  title     = {AeroGen: Enhancing remote sensing object detection with diffusion-driven data generation},
  booktitle = {Proceedings of the IEEE/CVF Conference on Computer Vision and Pattern Recognition (CVPR)},
  year      = {2025},
  pages     = {3614--3624}
}

@inproceedings{hou2026plan,
  author    = {Yingyan Hou and Xianchi Dong and Chao Ren and Wanxuan Lu and Zihan Wei and Hongfeng Yu and Yixiao Wang and Xian Sun},
  title     = {Plan, Decouple, Assimilate: Physics-Aware Object Insertion in Remote Sensing Imagery},
  booktitle = {Proceedings of the 43rd International Conference on Machine Learning (ICML)},
  year      = {2026},
  series    = {Proceedings of Machine Learning Research},
  volume    = {306},
  url       = {https://openreview.net/forum?id=ojx0CyGXHJ}
}

@article{xiong2024dofa,
  author        = {Xiong, Zhitong and Wang, Yi and Zhang, Fahong and Stewart, Adam J. and Hanna, Jo{\"e}lle and Borth, Damian and Papoutsis, Ioannis and Le Saux, Bertrand and Camps-Valls, Gustau and Zhu, Xiao Xiang},
  title         = {Neural Plasticity-Inspired Multimodal Foundation Model for Earth Observation},
  journal       = {arXiv preprint arXiv:2403.15356},
  year          = {2024},
  eprint        = {2403.15356},
  archiveprefix = {arXiv},
  url           = {https://arxiv.org/abs/2403.15356}
}

@article{xiong2025dofaclip,
  author        = {Xiong, Zhitong and Wang, Yi and Yu, Weikang and Stewart, Adam J. and Zhao, Jie and Lehmann, Nils and Dujardin, Thomas and Yuan, Zhenghang and Ghamisi, Pedram and Zhu, Xiao Xiang},
  title         = {{DOFA-CLIP}: Multimodal Vision-Language Foundation Models for Earth Observation},
  journal       = {arXiv preprint arXiv:2503.06312},
  year          = {2025},
  eprint        = {2503.06312},
  archiveprefix = {arXiv},
  url           = {https://arxiv.org/abs/2503.06312}
}

@inproceedings{christie2018functional, 
title={Functional map of the world}, 
author={Christie, Gordon and Fendley, Neil and Wilson, James and Mukherjee, Ryan}, 
booktitle={Proceedings of the IEEE/CVF Conference on Computer Vision and Pattern Recognition (CVPR)}, 
pages={6172--6180}, 
year={2018}, 
organization={IEEE} 
}



\vfill

\end{document}